\documentclass{article}

\usepackage{iclr2027_conference,times}

\usepackage[utf8]{inputenc}
\usepackage[T1]{fontenc}
\usepackage{hyperref}
\hypersetup{
    pdftitle={Decision-TabPFN: Ordering Perishables under Unknown Demand Cycles},
    pdfauthor={Xinyu Qiao, Yichen Lin, Xue Wang, Mike Mingcheng Wei, Tao Yao},
    pdfsubject={ICLR 2027 conference paper},
    pdfkeywords={Tabular foundation models, In-context learning, Sequential decision-making, Inventory control, Regret analysis},
    colorlinks=true,
    linkcolor=blue!60!black,
    citecolor=blue!60!black,
    urlcolor=blue!60!black
}
\usepackage{url}
\usepackage{booktabs}
\usepackage{amsfonts}
\usepackage{nicefrac}
\usepackage{microtype}
\usepackage{xcolor}
\newcommand{\meanCI}[2]{\ensuremath{#1\,{\pm}\,#2}}
\newcommand{\inlineCI}[2]{\meanCI{#1}{#2}}
\usepackage{graphicx}
\usepackage{tikz}
\usetikzlibrary{arrows.meta,positioning}
\usepackage{placeins}
\usepackage{wrapfig}
\usepackage{subcaption}
\usepackage{amsmath}
\usepackage{amssymb}
\usepackage{mathtools}
\usepackage{amsthm}
\usepackage{multirow, multicol}
\usepackage[compatibility=false]{caption}
\usepackage{tcolorbox}
\usepackage{etoc}
\usepackage{algorithm}
\usepackage{algorithmic}

\usepackage[capitalize,noabbrev]{cleveref}

\theoremstyle{plain}
\newtheorem{theorem}{Theorem}[section]
\newtheorem{proposition}[theorem]{Proposition}
\newtheorem{lemma}[theorem]{Lemma}
\newtheorem{corollary}[theorem]{Corollary}
\theoremstyle{definition}

\theoremstyle{remark}

\newcommand{\rowlabel}[1]{\makebox[1.5em]{\rotatebox{90}{\scriptsize{#1}}}}
\title{Decision-TabPFN: Ordering Perishables\\under Unknown Demand Cycles}
\author{%
  Xinyu Qiao\textsuperscript{1}\quad
  Yichen Lin\textsuperscript{1}\quad
  Xue Wang\textsuperscript{2}\quad
  Mike Mingcheng Wei\textsuperscript{3}\quad
  Tao Yao\textsuperscript{1}\thanks{Corresponding author (\href{mailto:taoyao@sjtu.edu.cn}{\texttt{taoyao@sjtu.edu.cn}}).}\\[2pt]
  \textsuperscript{1}Shanghai Jiao Tong University, Shanghai, China\\
  \textsuperscript{2}Independent Researcher\\
  \textsuperscript{3}State University of New York at Buffalo, NY, USA
}
\iclrfinalcopy
\begin{document}
\maketitle
\begingroup
\begin{abstract}
A retailer ordering perishable goods must anticipate demand before its stock expires, even when sales are censored by stockouts and the demand cycle is unknown. Decision-TabPFN scores candidate orders from the retailer's own inventory, order and profit records using a frozen tabular predictor. Across eight settings with a three-day shelf life, its mean daily profit over 10,000 days exceeds that of Thompson sampling, XGBoost forecasting and the noncyclic stock rule tested in each setting. Its mean also exceeds Meta-HQL in all eight settings, with significant gains in the four lost-sales settings after Holm correction. When known costs and a model of possible demand recurrence are available, a one-day controller earns more in all eight. In simulations driven by held-out store sales, safety-stock forecasting leads under the conditions used to select both policies, while direct scoring leads after both configurations transfer to backlogging, newest-first issuance and a fixed order fee. To explain what one-day decisions can miss, we bound the effect of starting inventory on future value under lost sales, independently of the remaining horizon. The bound identifies conditions for low regret under direct scoring and yields a sublinear regret guarantee for explicit demand learning with full-horizon planning.
\end{abstract}
\endgroup

\section{Introduction}
Two stores expect the same surge in demand and have the same amount of stock. One store's stock expires tomorrow, whereas the other's can last until the surge. A rule based only on total inventory gives them the same advice. Unknown demand cycles make the timing of replenishment harder still, and on a stockout day sales record only the units available to sell. We study a retailer that observes inventory by age, orders, sales and realized costs but receives neither the length of the cycle nor its current phase. Can its own operating records support profitable ordering without training a policy for this task?\looseness=-1\relax

\textbf{Ordering from operating records.} Decision-TabPFN pairs the inventory and operating record available before an order with the quantity actually chosen and its realized profit. A frozen tabular regressor uses these examples to score each feasible order, and the direct action-scoring policy (AC) samples among the ten highest scores. Zero-shot refers to the fixed pretrained weights. The policy specifies its sampling and initialization rules and needs neither expert orders nor a demand model. We evaluate it across eight perishable settings and on held-out store sales traces (Section~\ref{sec:experiments}).

\textbf{How information changes the order.} At the same inventory, removing historical records from the current position in the demand cycle hurts order selection more than removing as many records at random, even though AC sees no cycle labels. A retailer that can recover demand can instead use the same frozen model to forecast it and then order (FO). We compare orders based on the forecast median, the forecast mean with safety stock, and expected profit under forecast demand quantiles. A separate controller tests how much is gained by explicitly modelling possible demand recurrence when costs are known (Table~\ref{tab:planning_steps}).

\textbf{What one-day scoring leaves out.} At inventories visited by AC, we measure how much future profit even an exact one-day decision can forgo (Table~\ref{tab:dynamic_ac_diagnostic}). Under lost sales, finite shelf life bounds the effect of starting stock on future value independently of the remaining horizon. Demand observations remain informative after the goods expire. Centering values at empty stock after the same demand history lets us separate forecast error from planning error, and connects the conditional analysis of AC to a regret guarantee for an explicit demand learner that plans over the full horizon (Section~\ref{sec:thm}).

\section{Related Work}\label{sec:related_work}
\textbf{Frozen models for decisions.} Prior-data fitted networks learn from simulated tasks during pretraining and make predictions from examples supplied at inference time \citep{muller2021transformers,hollmann2022tabpfn,hollmann2025accurate}. BC-ICL uses a frozen tabular model and bootstrap randomization to choose actions in contextual bandits \citep{gupta2026bootstrapconditioned}, while ICGPS learns to impute censored demand in a repeated newsvendor problem \citep{mukherjee2026censoredinventory}. In our setting, today's order changes the quantity and age of tomorrow's stock, and shortage charges reveal unmet demand. We can therefore compare profit scoring and demand forecasting under the same feedback and measure what each order leaves for later. REGENT learns a retrieval-augmented policy \citep{sridhar2025regent}. Here we hold the predictor fixed and vary which records it sees.\looseness=-1\relax

\textbf{Inventory and exogenous control.} Classical policies exploit cost and demand structure \citep{scarf1960optimality,porteus2002foundations,huh2009adaptive}. In perishable systems, the best order also depends on the age of the stock \citep{nahmias1982perishable,karaesmen2010managing,chao2015approximation,zhang2018perishable}. Learning approaches include deep reinforcement learning and policies that combine gradient and bandit methods \citep{gijsbrechts2022can,yuan2021marrying}. \citet{gong2024bandits} establish square-root-order regret for cyclic inventory demand. We evaluate ordering in their nonperishable benchmark and study the value of the age profile when stock expires. \citet{chen2023learningorder} use coupling under censored demand and uncertain supply. Exogenous-MDP methods exploit known dynamics and external inputs \citep{sinclair2023hindsight,wan2026exogenous}. Our analysis uses a bound on the value of the initial stock by age and cancels the error term that depends only on their common demand history. Section~\ref{sec:theory_position} and Appendix~\ref{app:theory_comparison} compare the assumptions and mechanisms.\looseness=-1\relax

\textbf{Prediction under inventory feedback.} A policy changes the distribution of the states it encounters \citep{ross2011reduction}. We therefore evaluate orders both at identical inventories and along the trajectories that competing policies generate. General in-context learning constructions \citep{vonoswald2023gradient} do not supply error rates for a deployed checkpoint. For the retail comparison we separate stores used to calibrate the order rules from the stores used for evaluation, consistent with validation practice in tabular prediction \citep{erickson2025tabarena}.

\section{Problem Formulation}\label{sec:system}
A retailer manages one product with a shelf life of $m$ periods and zero replenishment lead time. At the end of period $t-1$, the vector $\mathbf v_{t-1}\in\mathbb Z_+^m$ records the units remaining in each age group, from oldest to youngest. Any outstanding backlog is $b_{t-1}$, with $b_{t-1}=0$ under lost sales. Before observing demand in period $t$, the retailer chooses an order $a_t$ from the finite set $\mathcal A$.

At the start of period $t$, the oldest cohort expires, the surviving cohorts age by one period and the new order enters as the youngest cohort. The retailer then fills demand from the oldest stock first (FIFO) or the newest stock first (LIFO). Writing $y_t$ for units sold, $u_t$ for units left unfilled and $e_t$ for units that expire, daily profit is
\begin{align}
 P_t=r y_t-K\mathbf1\{a_t>0\}-c a_t-h\|\mathbf v_t\|_1-pu_t-e\,e_t. \label{eq:profit}
\end{align}
The retailer earns $r$ per unit sold. The indicator $\mathbf1\{a_t>0\}$ charges the fixed fee $K$ only on a positive order, and $\|\mathbf v_t\|_1$ is the stock left after sales. The unit costs $c$, $h$, $p$ and $e$ apply to purchases, end-of-period stock, unmet demand and expired units, respectively, so $e\,e_t$ is the day's expiration charge. Demand to be served includes both new demand $D_t$ and any prior backlog $b_{t-1}$. Under backlogging the unfilled quantity carries over as $b_t=u_t$, while under lost sales it leaves the system (Appendix~\ref{appendix:sec:system_details}).

The simulator draws independent demands from distributions that repeat every $H$ days: on day $t$, the cycle position is $\phi_t=1+((t-1)\bmod H)$ and $D_t\sim F_{\phi_t}$. The retailer receives neither the cycle nor its demand laws. Sales stop at the available inventory. After an order has been served, its recorded shortage charge and the known positive unit penalty reveal how many units went unfilled. AC observes the profit after executing its order and receives \mbox{no demand-law input when scoring candidates.}

We maximize expected daily profit, $T^{-1}\mathbb E[\sum_{t=1}^T P_t]$, over $T$ periods. The benchmark includes base-stock policies and $(s,S)$ policies, which order toward $S$ when the inventory position falls below $s$. Their fixed or phase-specific parameters are tuned in hindsight. Their profits provide reference~values~for~these~policy~families.

In the paired comparison of direct scoring and forecast-based optimization, each policy uses every completed record through the preceding day. Table~\ref{tab:full_history_orders} evaluates the resulting orders on paired demand paths over 10,000 days.

\section{Decision-TabPFN}\label{sec:decision-tabpfn}
At each decision the policy sees the stock in each age group and the record of completed orders. It compares candidate quantities through their predicted profit for the coming day. The realized profit and the stock that survives become part of the next decision, without \mbox{estimating the cycle or updating model weights.}

\subsection{From operational history to regression rows}
For the main short-lifetime setting, a completed observation has the ordered features
\begin{align}
 \mathbf h_t=(a_t,c_t^o,\mathbf v_t,c_t^h,e_t,c_t^e,b_t,c_t^u,y_t,C_t,R_t,P_t), \label{eq:features}
\end{align}
where $c_t^o,c_t^h,c_t^e,c_t^u$ are the ordering, holding, expiration, and shortage costs. Total cost is $C_t$ and sales revenue is $R_t$. With $m=3$, the observation contains 14 scalar features, plus the candidate order at prediction time. The long-lifetime implementation uses total \mbox{inventory and omits expiration features (Appendix~\ref{app:implementation}).}

Suppose the retailer is placing Tuesday's order. Monday's closing stock by age, sales, backlog, costs and profit are all known, so it can append each proposed Tuesday order to the same Monday record. Once Tuesday's demand has been served, only the quantity actually ordered can be paired with the profit realized that day and added to the history.

At the beginning of period $t$, the in-context data and candidate queries are
\begin{align}
 \mathcal D_{t-1}&=\{(\operatorname{Cat}(\mathbf h_{k-1},a_k),P_k):2\leq k<t\},\nonumber\\
 X_t^a&=\operatorname{Cat}(\mathbf h_{t-1},a),\qquad
 \widehat\mu_t(a)=q_\theta(X_t^a\mid\mathcal D_{t-1}). \label{eq:context}
\end{align}
Here $\operatorname{Cat}$ appends a candidate quantity $a\in\mathcal A$ to the previous day's record, and $\widehat\mu_t(a)$ is the profit that regressor $q_\theta$ predicts for that order. Its parameters $\theta$ stay fixed as the history grows. The eight-regime benchmark uses every completed row in $\mathcal D_{t-1}$ throughout the 10,000 days.

\subsection{From action scores to an order}
We score all candidate orders in one batch and retain the $B$ highest-scoring orders in $\mathcal A_t^B$, resolving ties deterministically. Let $\bar\mu_t$ and $s_t$ be the mean and standard deviation of their scores. For each retained order $a$, we compute its standardized score $z_t(a)$ and selection probability $p_t(a)$ as follows.
\begin{align}
 z_t(a)&=\frac{\widehat\mu_t(a)-\bar\mu_t}{s_t+\epsilon},\qquad
 p_t(a)=\frac{\exp(z_t(a)/\tau_t)}{\sum_{a'\in\mathcal A_t^B}\exp(z_t(a')/\tau_t)}, \label{eq:p_t}\\
 \tau_t&=\max\{\tau_{\min},\tau_0/(1+\eta j_t)\}, \label{eq:temperature}
\end{align}
where $j_t$ counts model-based decisions, $\epsilon$ stabilizes the denominator, and $\tau_t$ sets the sampling temperature. The temperature starts at $\tau_0$, decays at a rate set by $\eta$, and has a floor of $\tau_{\min}$. Orders outside the top $B$ receive zero probability. All candidates must therefore be scored before sampling.

The default configuration uses $B=10$, $\epsilon=10^{-6}$, $\tau_0=2$, $\eta=0.1$, and $\tau_{\min}=0.1$. Four initial orders, rounded from independent uniform draws on $[200,400]$, provide three completed transition rows for the first prediction. The temperature decreases to a positive floor, retaining stochastic choice among the highest-scoring orders. Appendix~\ref{app:implementation} provides implementation details.

\subsection{Forecast-based orders for comparison}\label{sec:interfaces}
All three forecast-to-order (FO) rules use frozen TabPFN. After sales, new demand can be recovered as $D_t=y_t+c_t^u/p-b_{t-1}$ when $p>0$, with $b_{t-1}=0$ under lost sales. Cost-optimizing FO forecasts 129 demand quantiles and selects the order with the highest average one-day profit across them under known costs (Table~\ref{tab:full_history_orders}). Median FO sets its stock target to the forecast median (Table~\ref{tab:median_fo}). Safety-stock FO adds a multiple of the historical forecast-error standard deviation to the forecast mean (Tables~\ref{tab:new_validation} and~\ref{tab:rossmann_perishable}). The latter two rules add any backlog to their target, deduct all saleable stock and order the shortfall within the feasible range.
\section{Ordering Perishables Without a Demand Calendar}\label{sec:experiments}

Goods last three days and demand cycles through ten distributions. Decision-TabPFN receives neither the period nor the current cycle position. We vary how shortages are handled (lost sales, LS, or backlogging, BL), how stock is issued (oldest first, FIFO, or newest first, LIFO), and whether a nonzero order incurs a fixed fee of 20. All orders from 0 to 600 units are feasible. The benchmark averages profit over ten independent 10,000-day runs per setting, including initialization.

\begin{figure}[!htbp]
\centering
    \hspace{1.5em}%
    \begin{subfigure}{0.23\textwidth}\centering\scriptsize{Lost Sales, FIFO}\end{subfigure}\hfill
    \begin{subfigure}{0.23\textwidth}\centering\scriptsize{Lost Sales, LIFO}\end{subfigure}\hfill
    \begin{subfigure}{0.23\textwidth}\centering\scriptsize{Backlog, FIFO}\end{subfigure}\hfill
    \begin{subfigure}{0.23\textwidth}\centering\scriptsize{Backlog, LIFO}\end{subfigure}
    \\[2pt]
    \rowlabel{\qquad$K=0$}%
    \begin{subfigure}[b]{0.23\textwidth}\centering
        \includegraphics[width=\textwidth]{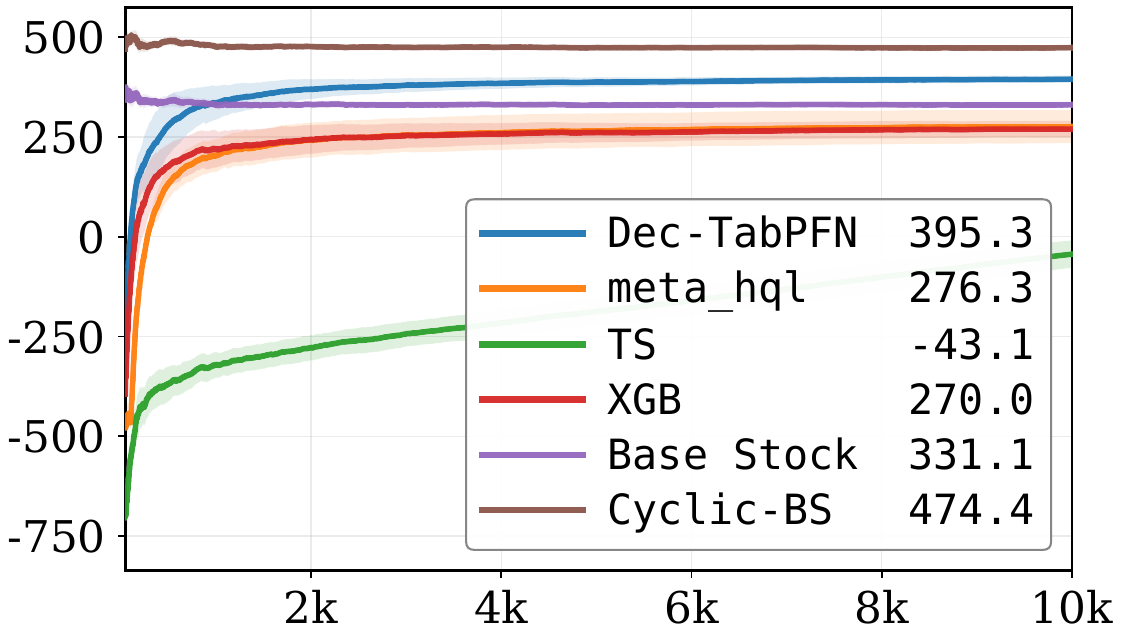}
    \end{subfigure}\hfill
    \begin{subfigure}[b]{0.23\textwidth}\centering
        \includegraphics[width=\textwidth]{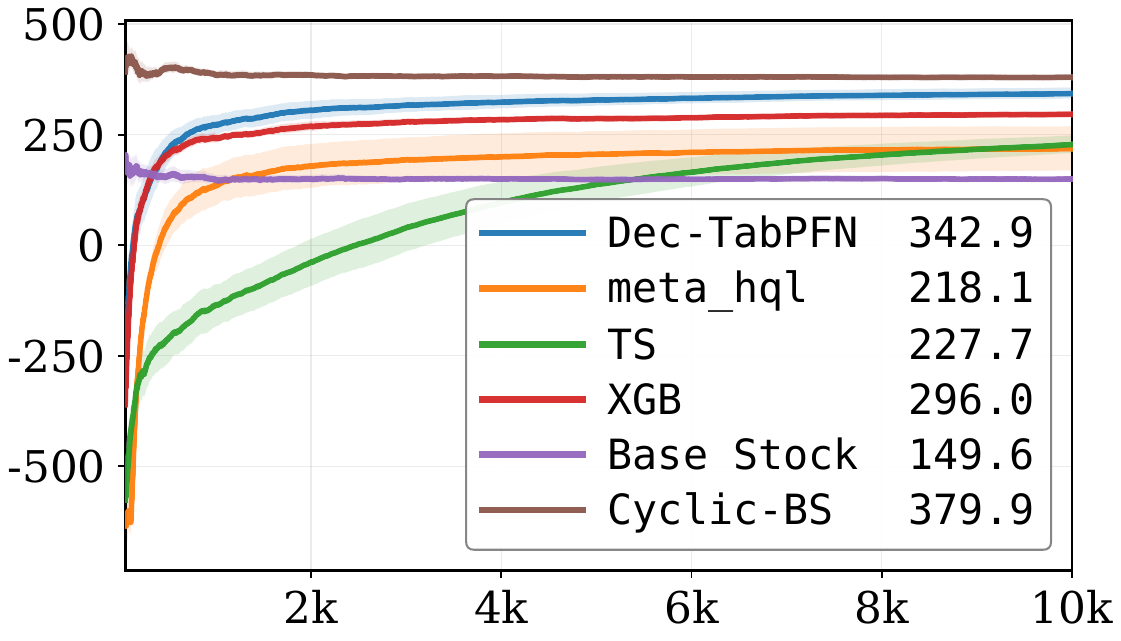}
    \end{subfigure}\hfill
    \begin{subfigure}[b]{0.23\textwidth}\centering
        \includegraphics[width=\textwidth]{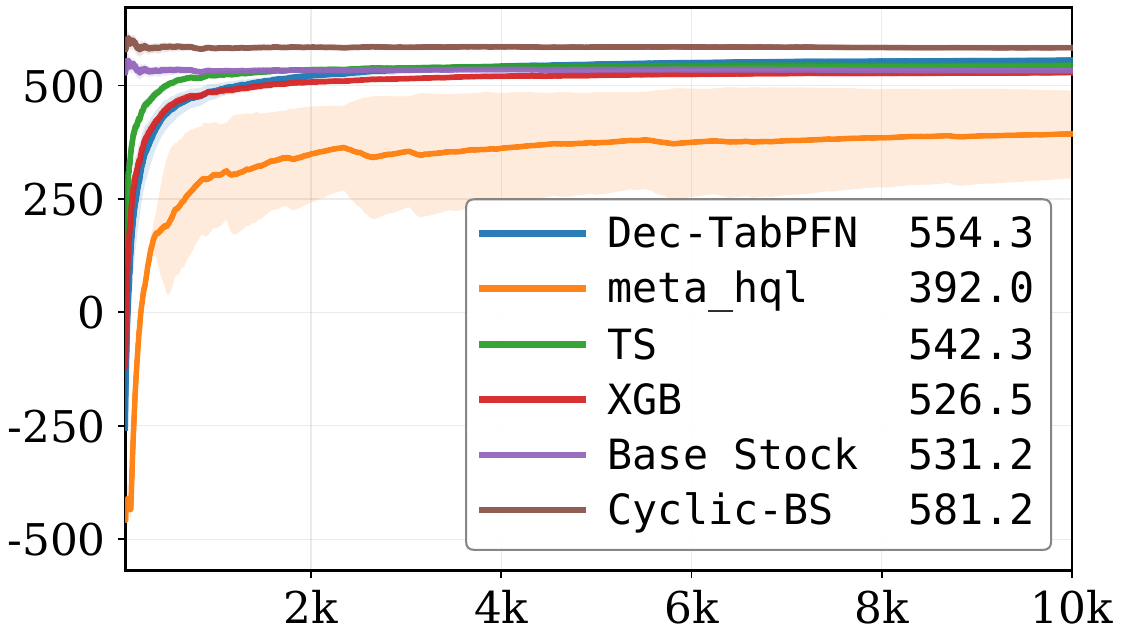}
    \end{subfigure}\hfill
    \begin{subfigure}[b]{0.23\textwidth}\centering
        \includegraphics[width=\textwidth]{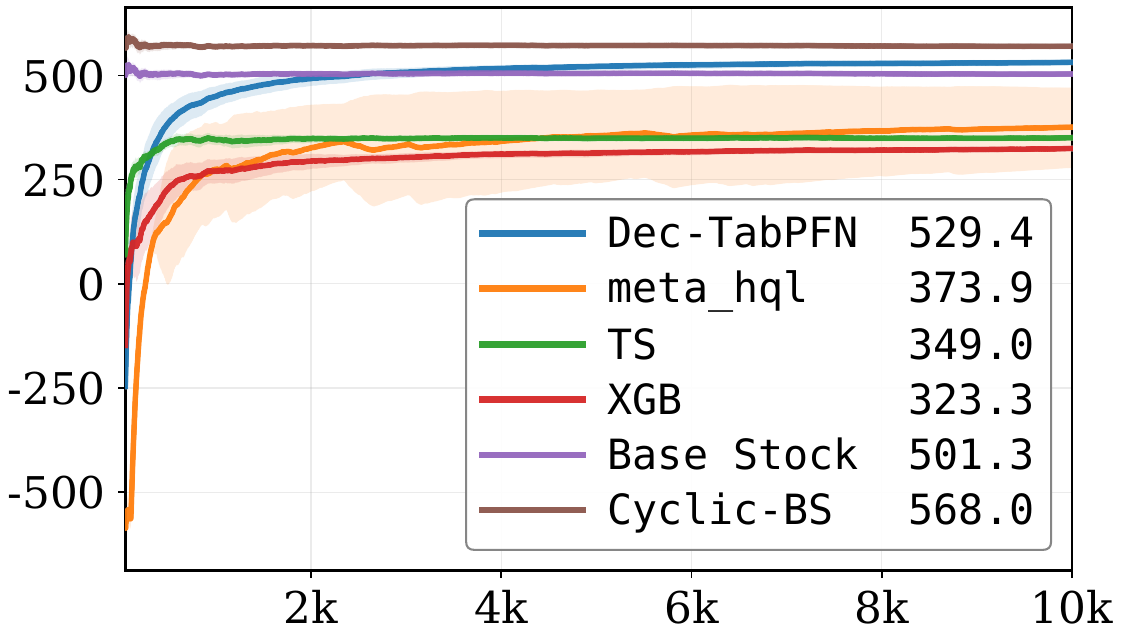}
    \end{subfigure}
    \\[2pt]
    \rowlabel{\qquad\quad$K=20$}%
    \begin{subfigure}[b]{0.23\textwidth}\centering
        \includegraphics[width=\textwidth]{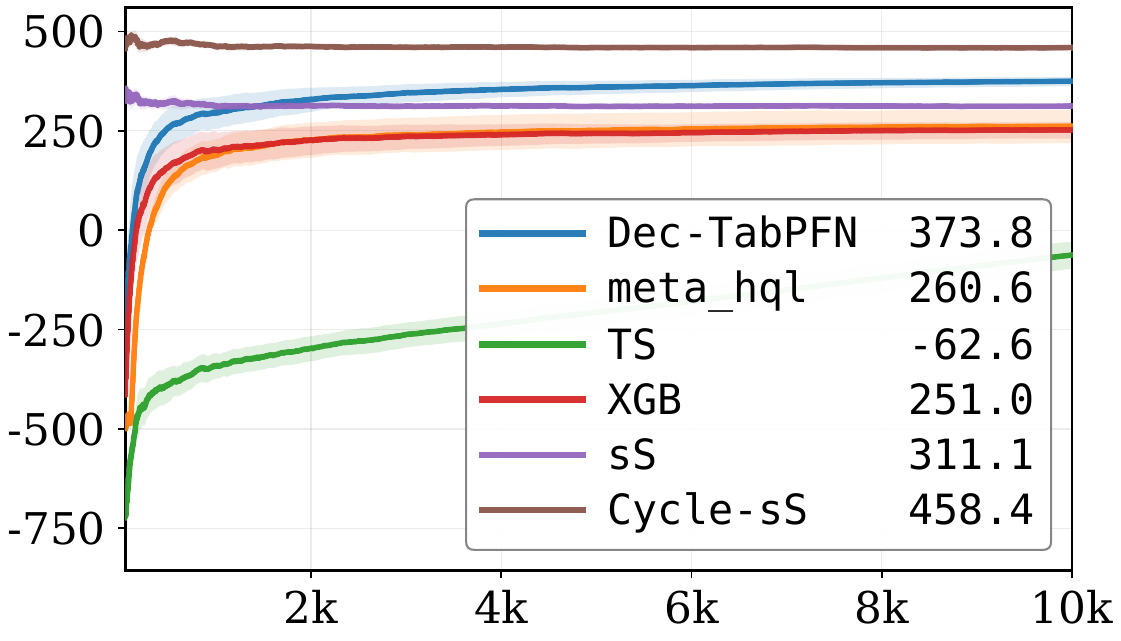}
    \end{subfigure}\hfill
    \begin{subfigure}[b]{0.23\textwidth}\centering
        \includegraphics[width=\textwidth]{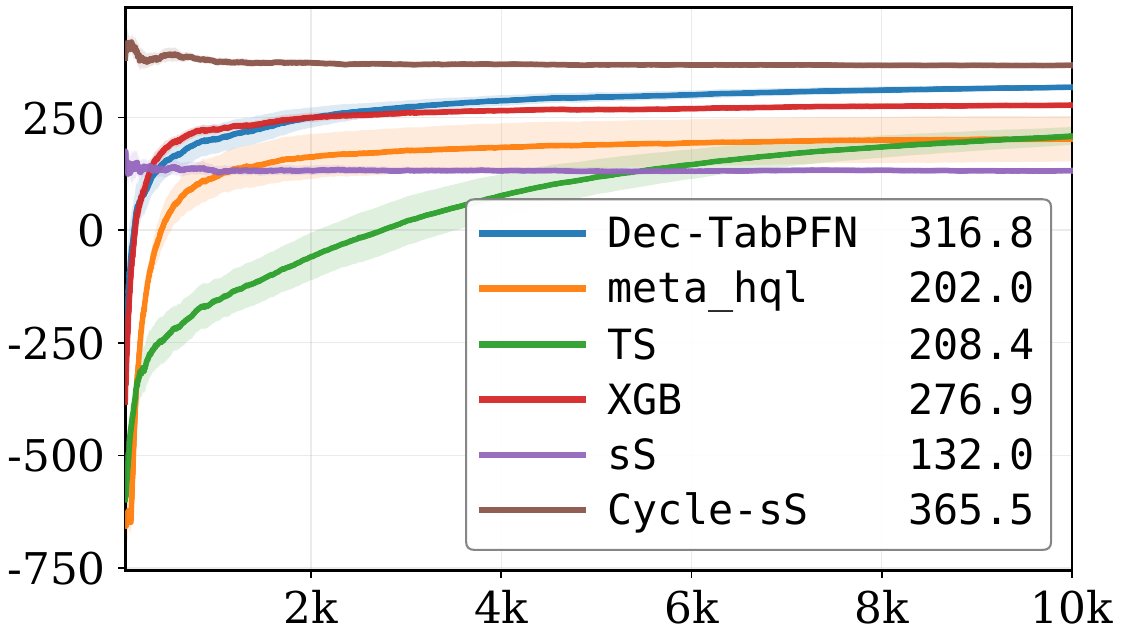}
    \end{subfigure}\hfill
    \begin{subfigure}[b]{0.23\textwidth}\centering
        \includegraphics[width=\textwidth]{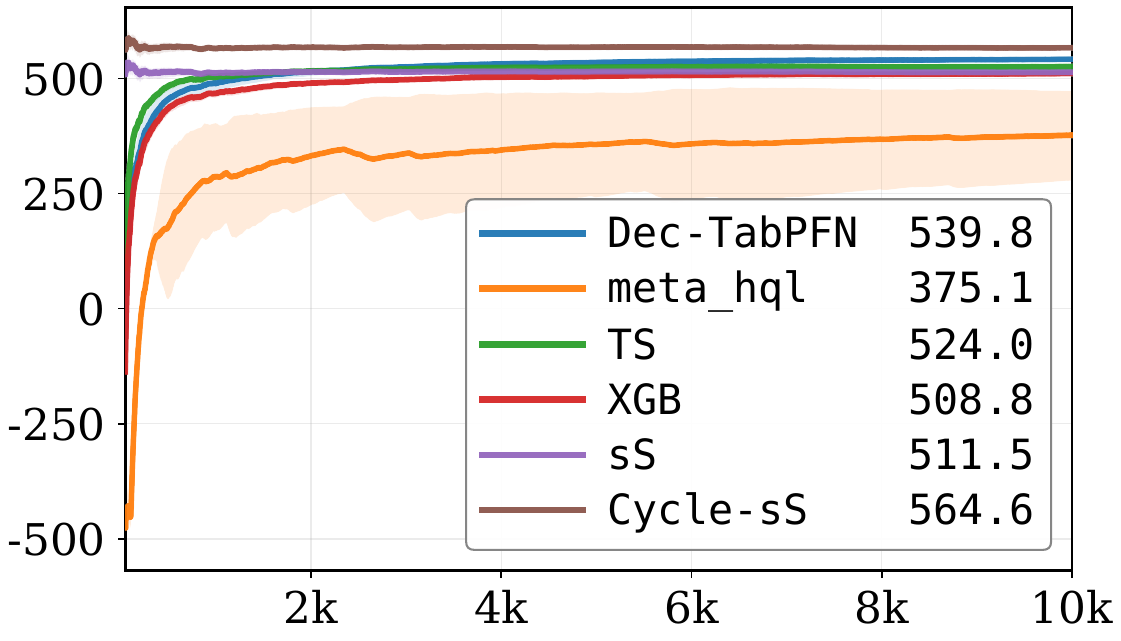}
    \end{subfigure}\hfill
    \begin{subfigure}[b]{0.23\textwidth}\centering
        \includegraphics[width=\textwidth]{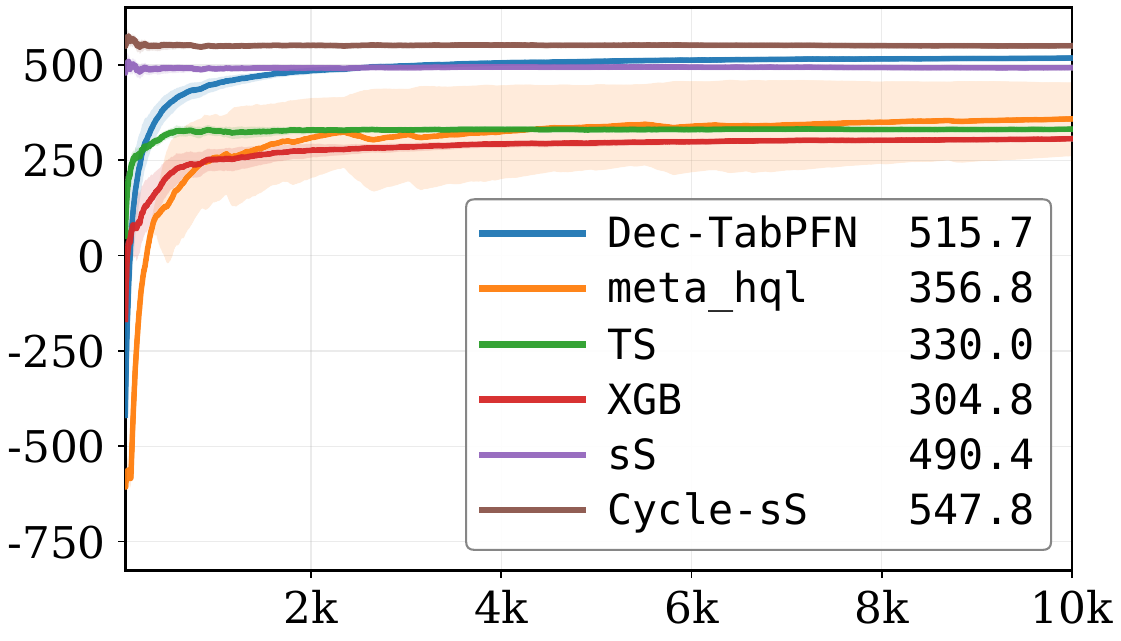}
    \end{subfigure}
    \vskip -0.05in
    \begin{subfigure}{0.238\textwidth}
        \centering
        \quad \scriptsize{\qquad Period}
    \end{subfigure}
    \begin{subfigure}{0.238\textwidth}
        \centering
        \quad \scriptsize{\qquad Period}
    \end{subfigure}
    \begin{subfigure}{0.238\textwidth}
        \centering
        \setlength{\parindent}{0.5em}
        \quad \scriptsize{\qquad Period}
    \end{subfigure}
    \begin{subfigure}{0.238\textwidth}
        \centering
        \setlength{\parindent}{1em}
        \quad \scriptsize{\quad Period}
    \end{subfigure}
    \vskip -0.05in
    \caption{Running mean daily profit over 10,000 days with a three-day shelf life and a ten-day demand cycle unknown to Decision-TabPFN. The rows show fixed ordering fees of 0 (top) and 20 (bottom), with shading for approximate pointwise 95\% confidence intervals across ten runs.}
    \label{fig:trajectories_main}
\end{figure}

\begin{table}[!htbp]
\centering\small
\setlength{\tabcolsep}{2pt}
\setlength{\arrayrulewidth}{0.35pt}
\setlength{\doublerulesep}{1.2pt}
\renewcommand{\arraystretch}{1.15}
\caption{Mean daily profit over 10,000 days, with $\pm$ giving the approximate 95\% confidence interval half-width across ten runs. Red and blue mark the highest and second-highest means in each row. TS denotes Thompson sampling, XGB orders from XGBoost forecasts, and BS denotes base stock. Cyclic rules use the known period. A dash marks an inapplicable policy.}
\label{tab:benchmark_main}
\resizebox{\linewidth}{!}{%
\begin{tabular}{ccc|cccc|cc|cc}
\hline\hline
\multicolumn{3}{c|}{Inventory setting} & \multirow{2}{*}{Decision-TabPFN} & \multirow{2}{*}{Meta-HQL} & \multirow{2}{*}{TS} & \multirow{2}{*}{XGB} & \multirow{2}{*}{Base stock} & \multirow{2}{*}{Cyclic BS} & \multirow{2}{*}{$(s,S)$} & \multirow{2}{*}{Cyclic $(s,S)$} \\
\cline{1-3}
Setup & Shortage & Issue & & & & & & & & \\
\hline\hline
\multirow{4}{*}{$K=0$} & \multirow{2}{*}{Lost sales} & FIFO & {\color{blue!75!black}\meanCI{395.29}{9.76}} & \meanCI{276.30}{44.13} & \meanCI{-43.08}{36.52} & \meanCI{269.99}{21.78} & \meanCI{331.08}{2.68} & {\color{red!80!black}\meanCI{474.36}{3.74}} & \textendash{} & \textendash{} \\
\cline{3-11}
 &  & LIFO & {\color{blue!75!black}\meanCI{342.87}{13.40}} & \meanCI{218.13}{53.13} & \meanCI{227.71}{21.01} & \meanCI{295.97}{6.25} & \meanCI{149.60}{2.50} & {\color{red!80!black}\meanCI{379.85}{4.04}} & \textendash{} & \textendash{} \\
\cline{2-11}
 & \multirow{2}{*}{Backlog} & FIFO & {\color{blue!75!black}\meanCI{554.26}{4.02}} & \meanCI{391.98}{102.24} & \meanCI{542.26}{1.62} & \meanCI{526.50}{2.22} & \meanCI{531.22}{1.48} & {\color{red!80!black}\meanCI{581.25}{1.50}} & \textendash{} & \textendash{} \\
\cline{3-11}
 &  & LIFO & {\color{blue!75!black}\meanCI{529.35}{6.21}} & \meanCI{373.92}{101.96} & \meanCI{349.00}{3.99} & \meanCI{323.28}{5.78} & \meanCI{501.32}{1.42} & {\color{red!80!black}\meanCI{567.99}{1.51}} & \textendash{} & \textendash{} \\
\hline\hline
\multirow{4}{*}{$K=20$} & \multirow{2}{*}{Lost sales} & FIFO & {\color{blue!75!black}\meanCI{373.80}{12.85}} & \meanCI{260.60}{44.65} & \meanCI{-62.63}{36.57} & \meanCI{250.96}{21.88} & \textendash{} & \textendash{} & \meanCI{311.09}{2.66} & {\color{red!80!black}\meanCI{458.38}{3.66}} \\
\cline{3-11}
 &  & LIFO & {\color{blue!75!black}\meanCI{316.82}{6.80}} & \meanCI{202.03}{53.59} & \meanCI{208.44}{21.04} & \meanCI{276.90}{6.27} & \textendash{} & \textendash{} & \meanCI{132.04}{5.24} & {\color{red!80!black}\meanCI{365.46}{3.96}} \\
\cline{2-11}
 & \multirow{2}{*}{Backlog} & FIFO & {\color{blue!75!black}\meanCI{539.79}{3.09}} & \meanCI{375.08}{102.78} & \meanCI{524.02}{1.61} & \meanCI{508.81}{2.20} & \textendash{} & \textendash{} & \meanCI{511.53}{1.47} & {\color{red!80!black}\meanCI{564.57}{1.52}} \\
\cline{3-11}
 &  & LIFO & {\color{blue!75!black}\meanCI{515.74}{2.12}} & \meanCI{356.77}{102.46} & \meanCI{330.02}{4.00} & \meanCI{304.79}{5.76} & \textendash{} & \textendash{} & \meanCI{490.42}{1.83} & {\color{red!80!black}\meanCI{547.81}{1.54}} \\
\hline\hline
\end{tabular}%
}
\end{table}

Across all eight settings, direct action scoring (AC) earns higher mean daily profit than Thompson sampling, the XGBoost forecasting policy, Meta-HQL and the conventional stock rule (Figure~\ref{fig:trajectories_main} and Table~\ref{tab:benchmark_main}). The paired advantage over Meta-HQL passes Holm correction in all four lost-sales settings. Under backlogging, the four mean differences also favor AC, although none passes the correction (adjusted $p=0.0516$ for each). The full-horizon averages include a difficult start for AC. During the first 100 days it earned negative mean profit in five settings, and the conventional stock rule earned more in all eight (Appendices~\ref{app:original_paired} and~\ref{app:startup}).

\begin{figure}[htbp]
\centering
\setlength{\tabcolsep}{0pt}
\begin{tabular}{@{}ccccc@{}}
 & {\scriptsize Lost sales, FIFO} & {\scriptsize Lost sales, LIFO} & {\scriptsize Backlog, FIFO} & {\scriptsize Backlog, LIFO} \\
\rotatebox{90}{\scriptsize $K=0$} & \includegraphics[width=0.237\linewidth]{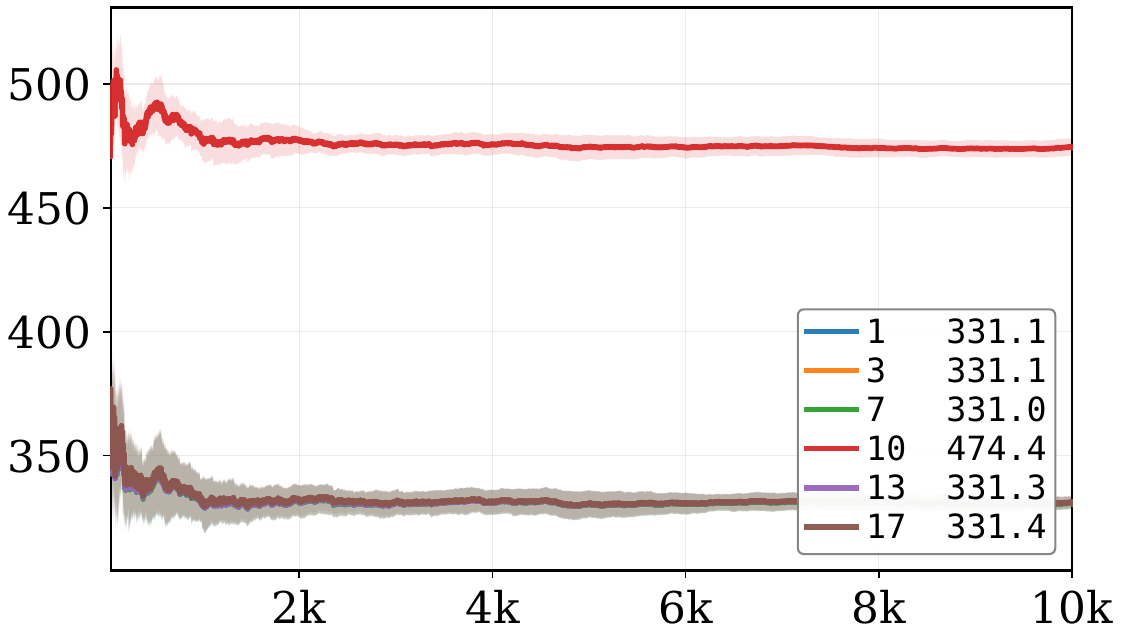} & \includegraphics[width=0.237\linewidth]{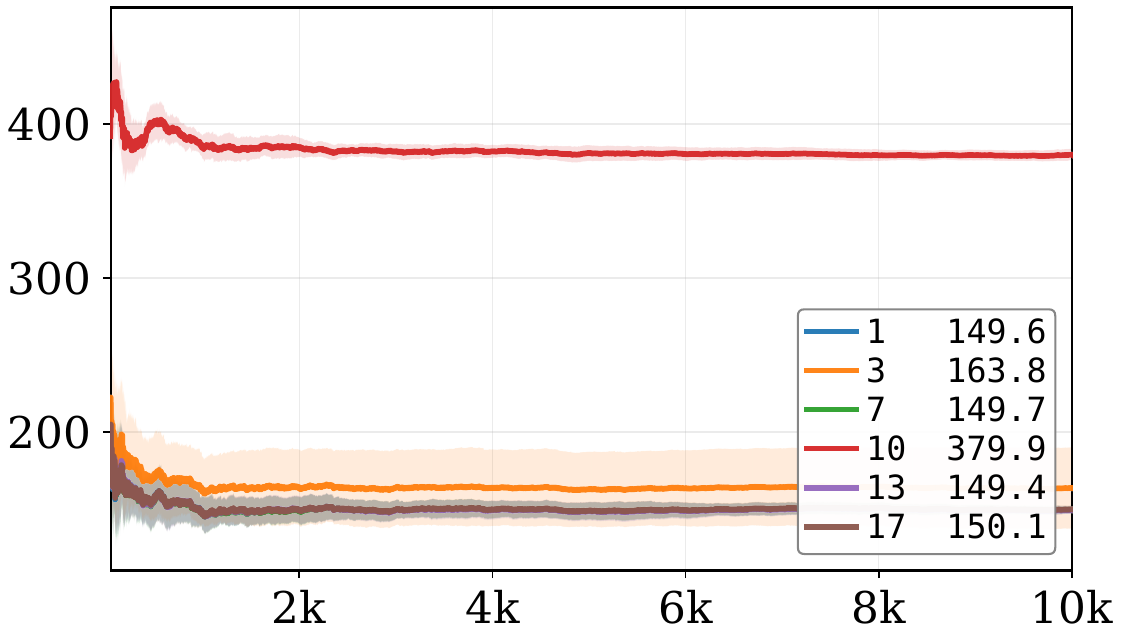} & \includegraphics[width=0.237\linewidth]{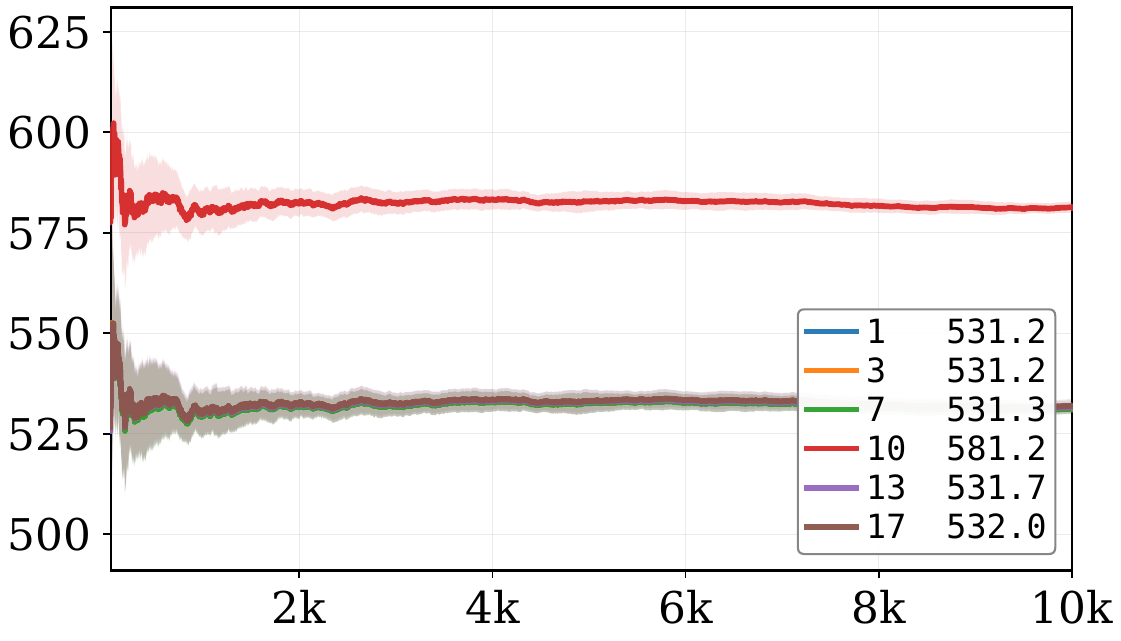} & \includegraphics[width=0.237\linewidth]{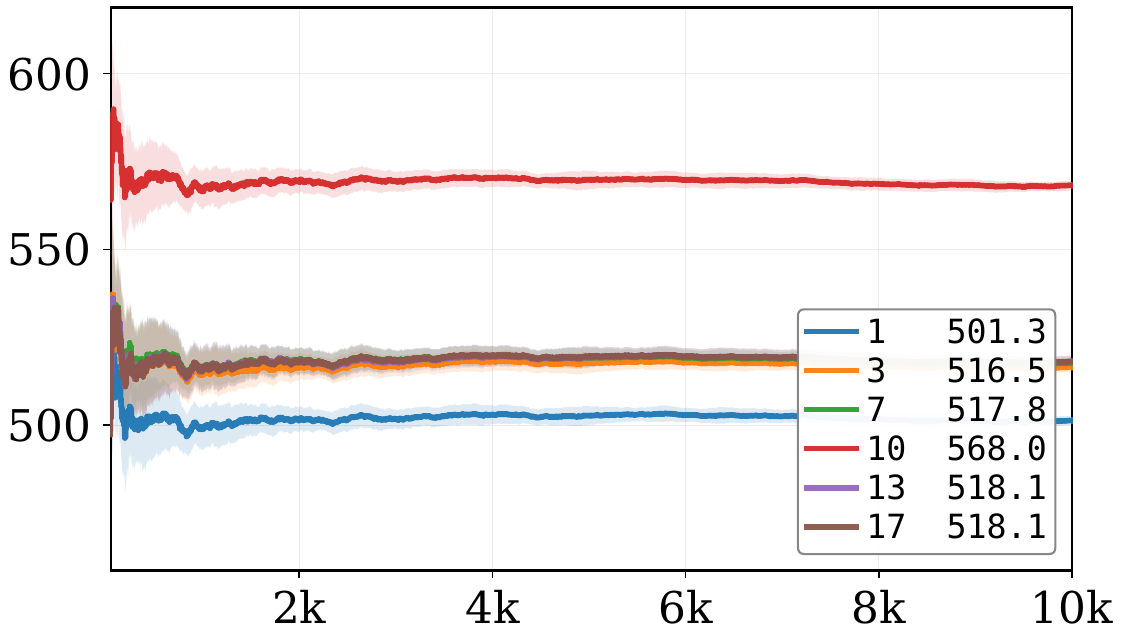} \\
\rotatebox{90}{\scriptsize $K=20$} & \includegraphics[width=0.237\linewidth]{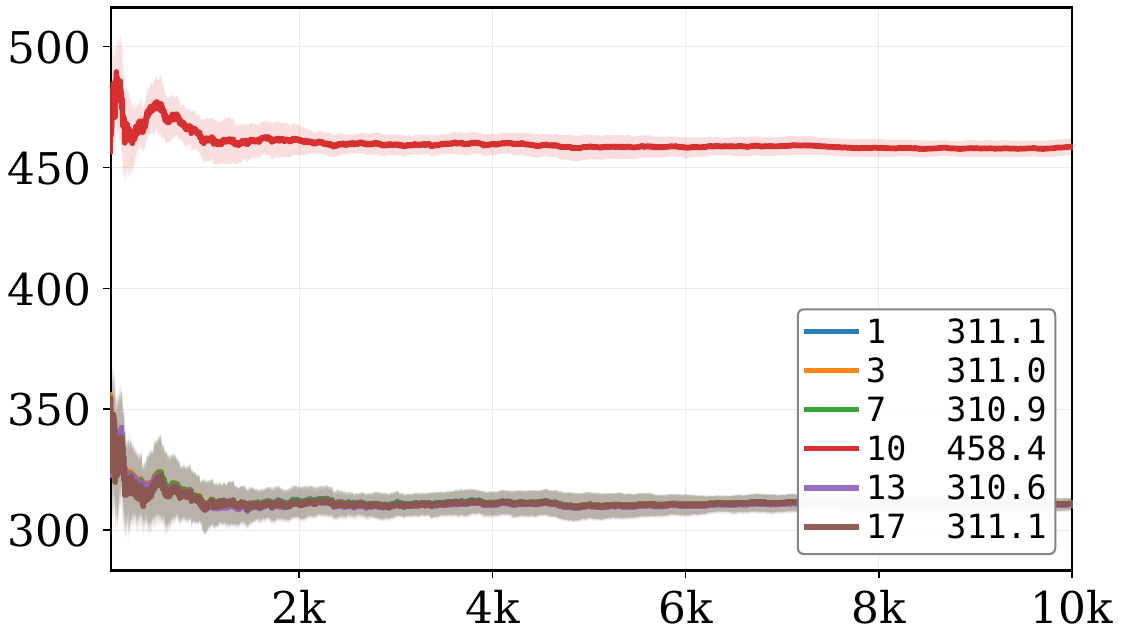} & \includegraphics[width=0.237\linewidth]{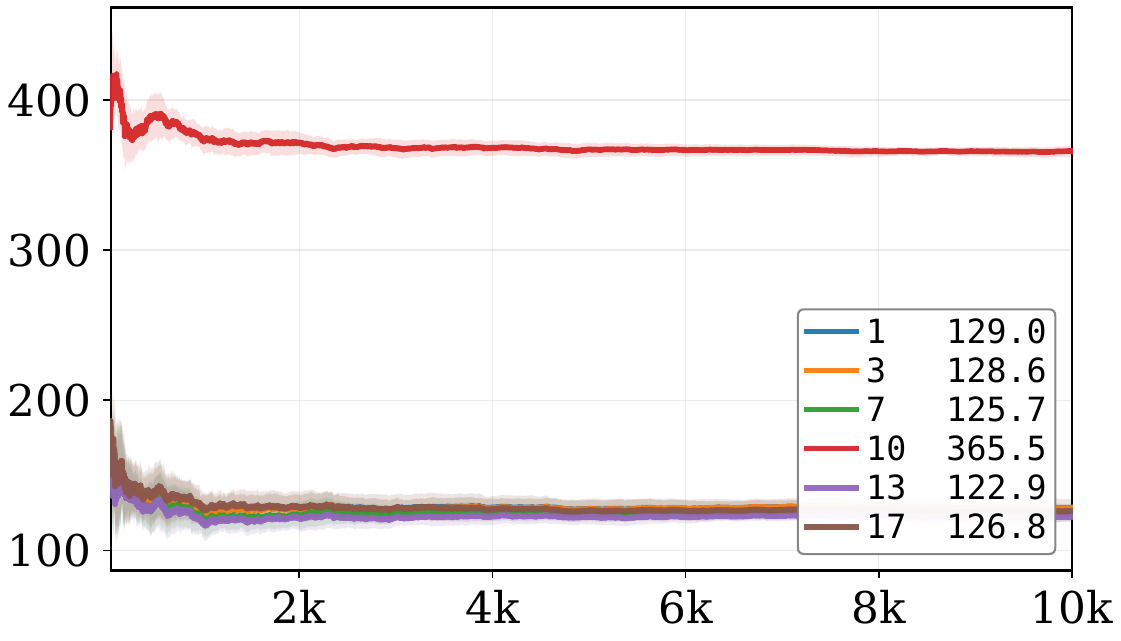} & \includegraphics[width=0.237\linewidth]{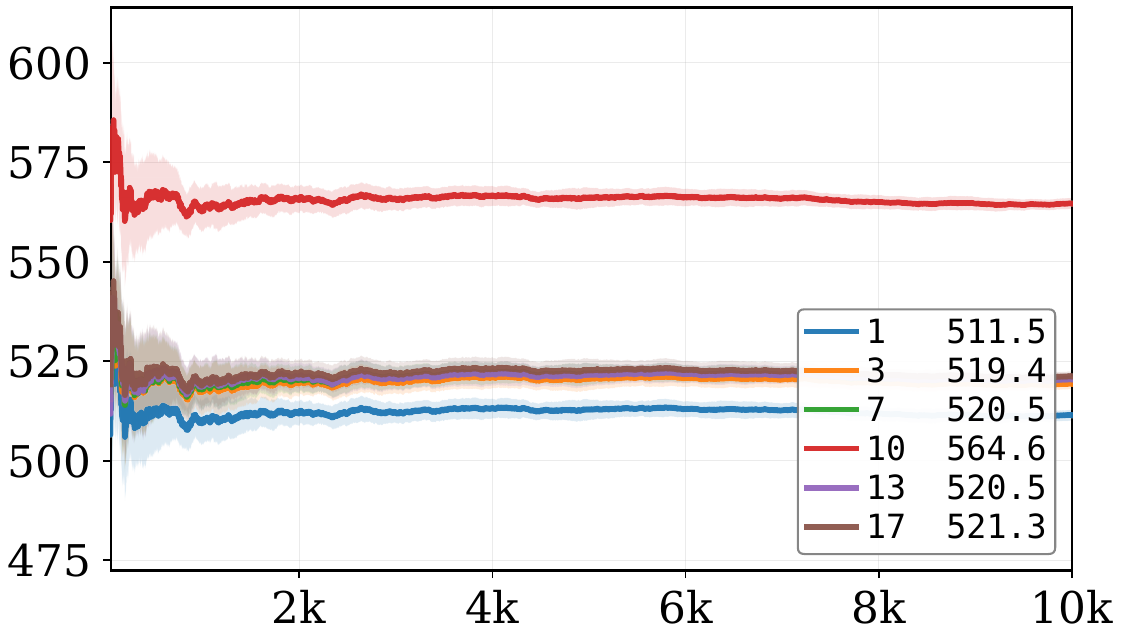} & \includegraphics[width=0.237\linewidth]{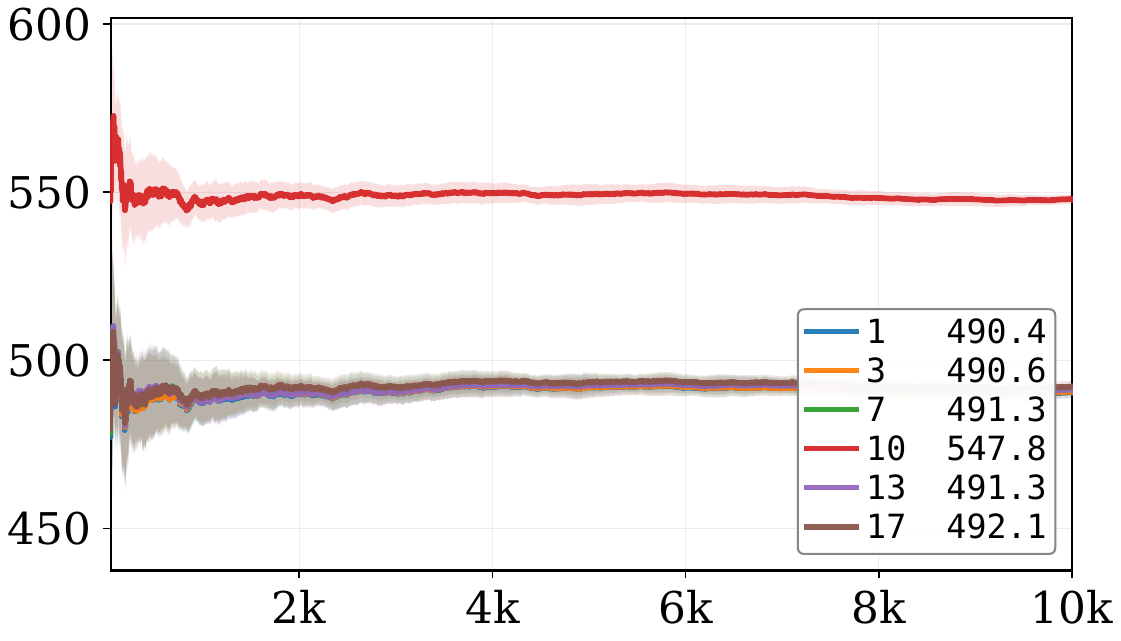} \\
\end{tabular}

{\scriptsize Operating day}
\caption{Running mean daily profit for cyclic base stock (top) and cyclic $(s,S)$ (bottom) under a ten-day demand cycle. Each legend lists the assumed period in days and the corresponding 10,000-day mean profit. Shading gives pointwise 95\% confidence intervals across ten runs.}\label{fig:assumed_period}
\end{figure}

The cyclic stock rule earns more than AC in all eight settings when given the true cycle position and targets tuned in hindsight. Its profit depends on the assumed period. The true ten-day period gave the cyclic rules their highest mean profit in every setting. For example, under lost sales/FIFO with no fixed fee, the cyclic stock rule earned 474.4 per day with the correct period and 331.0 to 331.4 with the five alternatives (Figure~\ref{fig:assumed_period}).

\subsection{Which records help choose an order?}\label{sec:matched_predictors}

When only past order quantities and profits are retained, mean daily profit over all 10,000 days falls from 395.29 to 291.75 under lost sales/FIFO without a fixed fee, and from 515.74 to 347.76 under backlogging/LIFO with a fee of 20. Dropping only the inventory features or only the cost features lowers the mean by less in both settings. Appendix~\ref{app:policy_inputs}, Table~\ref{tab:policy_inputs}, also reports how profit changes when only the most recent 100 to 5,000 records are available. Across the eight settings, replacing TabPFN with XGBoost inside the same profit-scoring and sampling rule also lowered mean daily profit (Table~\ref{tab:backbone_online}).

We asked both predictors to score the same 601 quantities using the same complete operating history. For each order we estimated its expected one-day profit using 2,048 common demand draws. Table~\ref{tab:query_source} compares the profits of the orders the predictors ranked first, at 100 prespecified decision times \mbox{along each of the 10,000-day trajectories.}

\begin{table}[htbp]
\centering\small
\setlength{\tabcolsep}{5pt}
\caption{Difference in expected one-day profit between the orders ranked first by TabPFN and XGBoost (TabPFN minus XGBoost). Columns identify the policy that generated the inventory states. The margin after $\pm$ gives the pointwise 95\% paired $t$ interval half-width across ten runs. Stars mark $p<0.05$ after Holm correction over three regimes, three source policies and six history specifications (54 tests). The nine full-history comparisons are shown.}\label{tab:query_source}
\begin{tabular}{lrrr}
\toprule
Regime & Direct scoring & Cost-optimizing FO & XGBoost scoring\\
\midrule
LS/FIFO, $K=0$ & \meanCI{113.5}{27.6}\textsuperscript{*} & \meanCI{129.3}{22.1}\textsuperscript{*} & \meanCI{47.6}{150.8} \\
LS/LIFO, $K=0$ & \meanCI{148.0}{21.3}\textsuperscript{*} & \meanCI{96.8}{42.5}\textsuperscript{*} & \meanCI{138.7}{188.9} \\
BL/LIFO, $K=20$ & \meanCI{110.3}{25.8}\textsuperscript{*} & \meanCI{-107.8}{169.1} & \meanCI{2{,}301.2}{1{,}279.7} \\
\bottomrule
\end{tabular}
\end{table}

On histories generated by AC, the order ranked first by TabPFN had higher expected one-day profit in all three settings. For backlogging/LIFO the mean difference on FO histories favored XGBoost, but its interval included zero. The largest mean difference in TabPFN's favor occurred on XGBoost histories in this setting, where seven runs repeatedly ordered nothing after initialization. Variation across these runs left the difference unresolved after correction for multiple comparisons.

In the last third of the lost-sales/FIFO runs without a fixed fee, the correlation between mean orders and mean demand across cycle positions was 0.97 for AC and $-0.94$ for base stock (Figure~\ref{fig:cycle_heatmaps}). Thus AC placed larger orders at positions with higher demand even without calendar inputs. To test whether recurring operating conditions help, we removed orders from the same position in the demand cycle as the day being evaluated. At fixed inventories under lost sales/FIFO, this increased the expected profit forgone that day by 27.6\% relative to using the full context. Removing the same number of randomly selected records increased it by 3.9\%. Only the evaluator used cycle labels to choose which examples to remove.

\subsection{How a demand forecast becomes an order}\label{sec:factorial}

Default AC samples from its ten highest profit scores. Cost-optimizing FO evaluates the same orders under the 129 demand quantiles from its forecast and chooses the order with the highest expected one-day profit. The policies share the initial orders and demand paths within Table~\ref{tab:full_history_orders}. Only the backlogging/LIFO comparison with a fixed fee showed a significant gain for cost-optimizing FO over default AC. When AC also chose greedily, FO retained a mean advantage of 17.98 per day in that setting.

\begin{table}[htbp]\centering\small
\caption{Mean daily profit on ten 10,000-day demand paths per setting. This table and Table~\ref{tab:benchmark_main} use different demand paths. Policies are paired within each table. Each difference is AC minus cost-optimizing FO, with $\pm$ giving the pointwise 95\% paired $t$ interval half-width. Asterisks mark Holm-adjusted $p<0.05$ across the three settings for each AC rule.}\label{tab:full_history_orders}
\setlength{\tabcolsep}{3.5pt}\begin{tabular}{lrrrrr}\toprule
 & \multicolumn{3}{c}{Default policy} & \multicolumn{2}{c}{Greedy ablation}\\\cmidrule(lr){2-4}\cmidrule(lr){5-6}
Regime & Top-ten AC & FO & AC$-$FO & Greedy AC & AC$-$FO\\\midrule
LS/FIFO, $K=0$ & 381.95 & 374.30 & \meanCI{7.65}{20.92} & 387.96 & \meanCI{13.66}{18.70} \\
LS/LIFO, $K=0$ & 340.77 & 351.49 & \meanCI{-10.72}{10.74} & 352.50 & \meanCI{1.01}{4.56} \\
BL/LIFO, $K=20$ & 513.05 & 534.59 & \meanCI{-21.54}{4.43}\textsuperscript{*} & 516.61 & \meanCI{-17.98}{3.40}\textsuperscript{*} \\
\bottomrule\end{tabular}\end{table}

When median FO orders up to its forecast, default AC earns more in all four lost-sales settings, by 209.15 to 259.34 per day (Tables~\ref{tab:benchmark_main} and~\ref{tab:median_fo}). Under backlogging, median FO led in both LIFO settings. With FIFO, AC led with a fixed fee of 20 and the comparison without a fee was inconclusive. Safety-stock FO instead augments the mean forecast with a buffer calibrated to past forecast errors.

The choice of multiplier changed which policy earned more on ten paired 10,000-day validation paths per setting (Table~\ref{tab:new_validation}). Under lost sales and FIFO with no fixed fee, raising the multiplier from 0.2 to 1.0 increased FO's mean daily profit from 316.04 to 424.35, compared with 380.43 for AC. Under backlogging and LIFO with a fixed fee of 20, the same change reduced FO's profit from 532.62 to 442.47, compared with 515.32 for AC. Of these two multipliers, carrying the better one from either setting into the other would have put FO below AC.

\subsection{From simulated demand to store sales}\label{sec:store}

\begin{figure}[!htb]
    \centering
    
    \begin{subfigure}{0.46\textwidth}
        \centering
        \quad \small{Synthetic Data}
    \end{subfigure}
    \begin{subfigure}{0.46\textwidth}
        \centering
        \quad \small{\quad Real Rossmann Sales Data}
    \end{subfigure}
    \\
    \rotatebox{90}{\small{\qquad\quad Cum. Cost}}
    \begin{subfigure}[b]{0.46\textwidth}
        \centering
        \includegraphics[width=\textwidth]{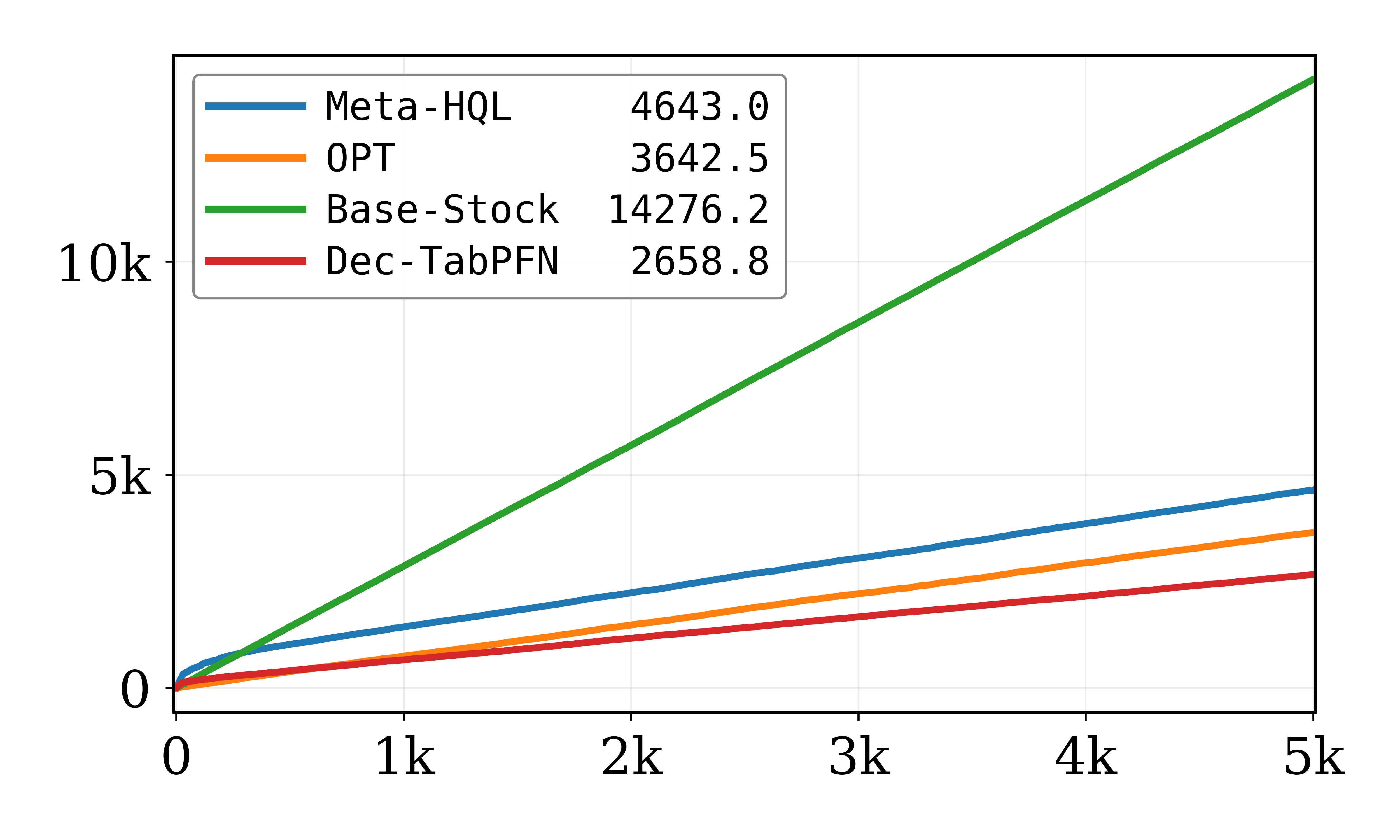}
    \end{subfigure}
    \begin{subfigure}[b]{0.46\textwidth}
        \centering
        \includegraphics[width=\textwidth]{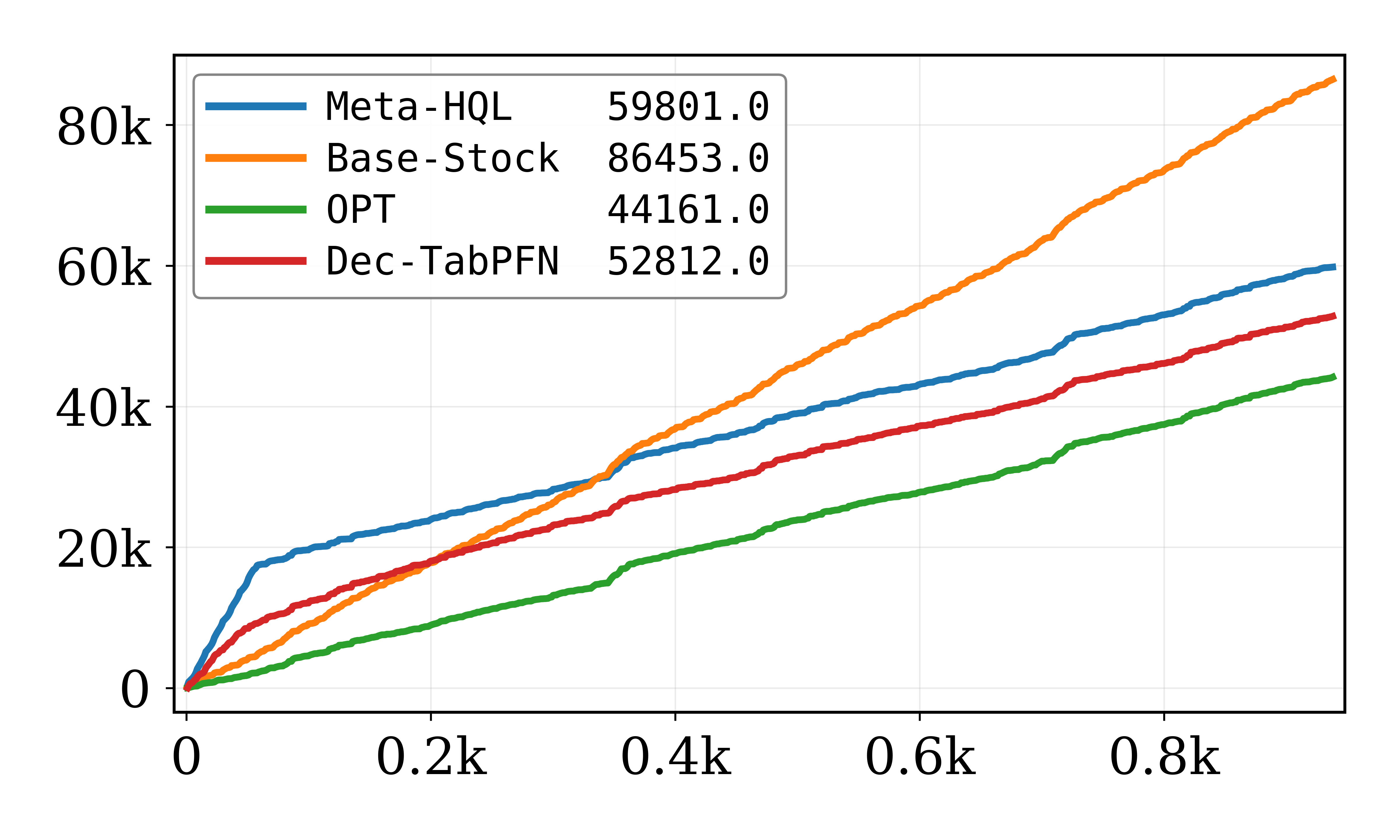}
    \end{subfigure}
    \\ 
    \rotatebox{90}{\small{\qquad\qquad Avg. Cost}}
    \begin{subfigure}[b]{0.46\textwidth}
        \centering
        \includegraphics[width=\textwidth]{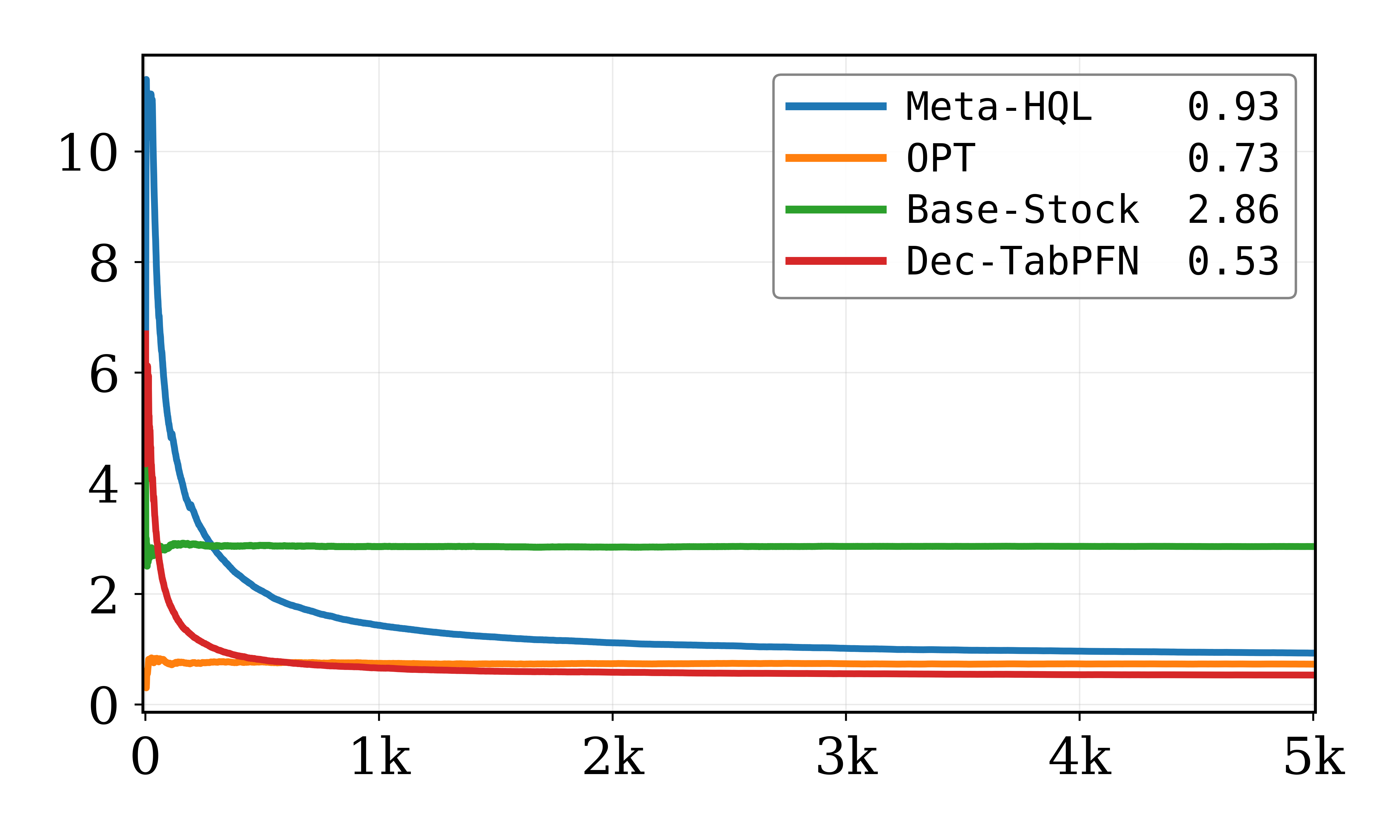}
    \end{subfigure}
    \begin{subfigure}[b]{0.46\textwidth}
        \centering
        \includegraphics[width=\textwidth]{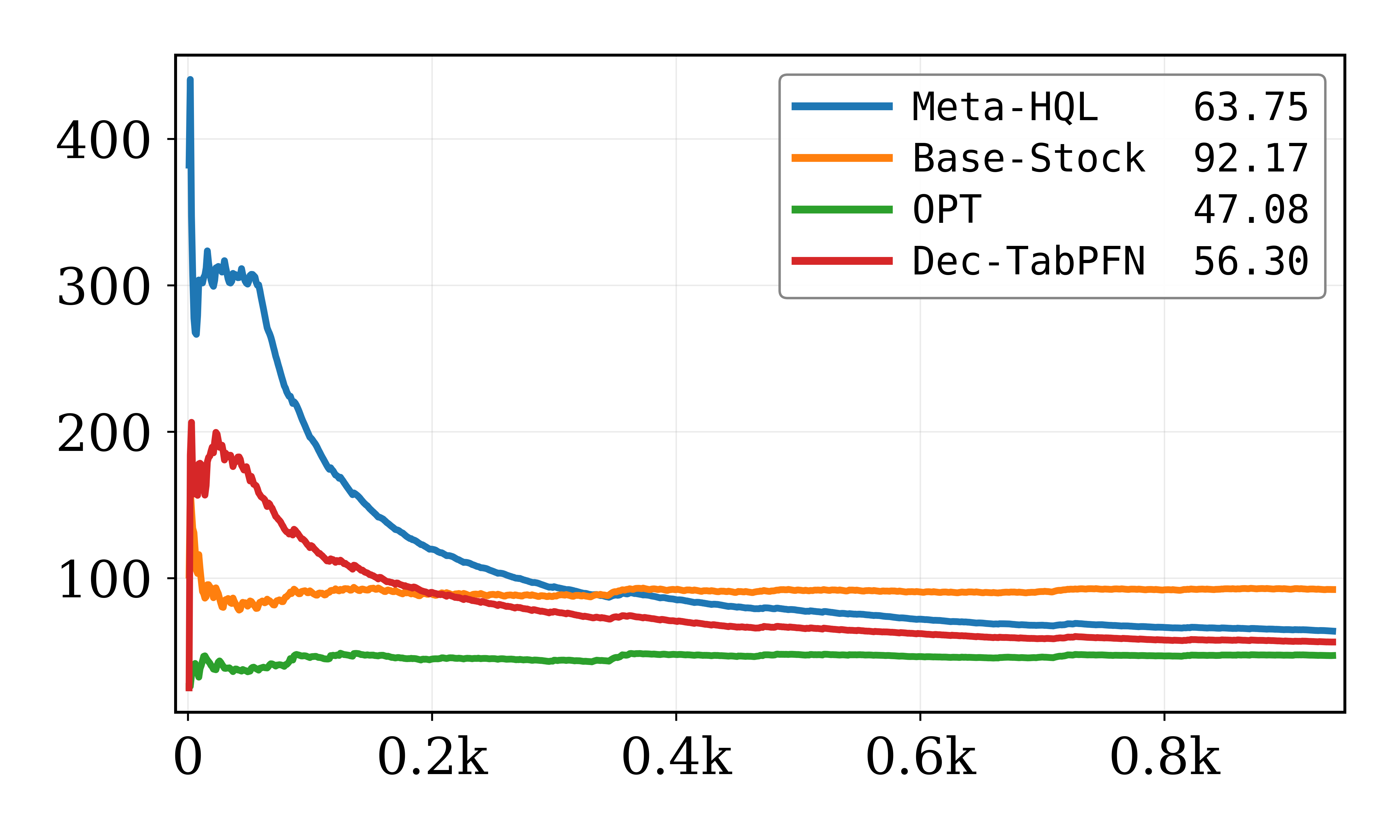}
    \end{subfigure}
    
    \begin{subfigure}{0.46\textwidth}
        \centering
        \quad \small{\quad Period}
    \end{subfigure}
    \begin{subfigure}{0.46\textwidth}
        \centering
        \quad \small{\qquad Period}
    \end{subfigure}
    
    \caption{Cumulative and average costs on synthetic demand (left) and Rossmann sales (right) in the nonperishable benchmark of \citet{gong2024bandits}. OPT denotes the benchmark reference policy.}
    \label{fig:meta_hql_origin}
\end{figure}

Figure~\ref{fig:meta_hql_origin} reports lower cumulative and average costs for Decision-TabPFN than for Meta-HQL on the synthetic and Rossmann traces under the implementations used for the nonperishable benchmark of \citet{gong2024bandits}. On the 938-day Rossmann trace, mean daily cost was 56.30 for Decision-TabPFN and 63.75 for Meta-HQL. Appendix~\ref{app:full_benchmark} describes how the benchmark code handles order targets.

Table~\ref{tab:rossmann_perishable} uses 942 days of sales at each of ten held-out Rossmann stores to simulate inventory with a three-day shelf life. We selected both configurations on five other stores under lost sales, FIFO and no fixed order fee. Under these conditions, safety-stock FO earned 80.31 more per day on the held-out stores. With both configurations fixed, AC earned 122.13 more per day and led at all ten stores when shortages carried over, the newest stock sold first and the order fee was 20. FO deducted all saleable stock in both settings. This comparison measures transfer across the three changes taken together (Appendix~\ref{app:rossmann_perishable}).

\begin{table}[!htb]\centering\small
\caption{Simulated daily profit on sales traces from ten held-out Rossmann stores. The margin after $\pm$ gives the pointwise 95\% paired $t$ interval half-width. Two-sided $p$-values are Holm-adjusted over the two settings.}\label{tab:rossmann_perishable}
\begin{tabular}{lrrrr}\toprule
Regime & AC & Safety-stock FO & AC$-$FO & $p$\\\midrule
LS/FIFO, $K=0$ & 1088.89 & 1169.20 & \meanCI{-80.31}{52.78} & 0.007\\
BL/LIFO, $K=20$ & 1159.45 & 1037.31 & \meanCI{122.13}{34.67} & $<0.001$\\
\bottomrule\end{tabular}
\end{table}

\subsection{What today's order leaves for tomorrow}\label{sec:planning}

\label{sec:checked_results}

In eight lost-sales instances with at most eight units per order, we can compute both the best one-day order and the full-horizon optimum at every inventory. Table~\ref{tab:toy_main} follows each policy along the stock trajectory created by its own orders. With three-day shelf life, FIFO and a fixed fee of 20, AC earned 2.84 per day, the exact best one-day policy earned 4.01 and the dynamic optimum earned 7.81 along their respective trajectories. At the states AC visited, its orders gave up 1.866 in expected immediate profit on average. Even the best order for today still gave up 3.752 relative to the best full-horizon choice when both were followed by optimal decisions. This latter loss also had the larger mean under three-day LIFO with the same fee. The other six instances had the opposite ordering (Table~\ref{tab:dynamic_ac_diagnostic}).

\begin{table}[!htb]
\centering\small
\setlength{\tabcolsep}{4pt}
\caption{Mean daily profit on ten paired 10,000-day paths, by shelf life $m$ and fixed fee $K$. The myopic and dynamic oracles know the demand law and phase, while AC observes only operating history. The margin after $\pm$ gives the paired 95\% interval half-width for the profit difference.}
\label{tab:toy_main}
\begin{tabular}{rrlrrrr}
\toprule
$m$ & $K$ & Issue & AC & Myopic & Dynamic & Dynamic $-$ myopic\\
\midrule
2 & 0 & FIFO & 14.75 & 16.40 & 17.51 & \meanCI{1.11}{0.06}\\
2 & 0 & LIFO & 13.05 & 15.53 & 15.71 & \meanCI{0.18}{0.03}\\
2 & 20 & FIFO & 0.70 & 2.16 & 2.91 & \meanCI{0.75}{0.07}\\
2 & 20 & LIFO & -0.15 & 0.98 & 2.91 & \meanCI{1.92}{0.08}\\
3 & 0 & FIFO & 17.40 & 18.30 & 19.37 & \meanCI{1.07}{0.06}\\
3 & 0 & LIFO & 15.12 & 16.94 & 17.39 & \meanCI{0.46}{0.03}\\
3 & 20 & FIFO & 2.84 & 4.01 & 7.81 & \meanCI{3.80}{0.09}\\
3 & 20 & LIFO & 0.44 & 2.16 & 5.20 & \meanCI{3.03}{0.07}\\
\bottomrule\end{tabular}
\end{table}

\subsection{When should a retailer model demand recurrence?}\label{sec:recurrence}

The two controllers in Table~\ref{tab:planning_steps} use the same past demands and known costs to maximize expected one-day profit. One pools observations across days. The other assumes that demand distributions may repeat at fixed intervals and uses the observed sequence to weight candidate cycle lengths. It receives no period, phase or upper bound on the period. AC scores orders from its operating records without specifying any cyclic demand model.
 
\begin{table}[htbp]
\centering\small
\caption{AC minus each one-day controller in mean daily profit. Only the periodic demand model assumes that a distribution can recur at fixed intervals. The margin after $\pm$ gives the pointwise 95\% paired $t$ interval half-width over ten 10,000-day runs.}\label{tab:planning_steps}
\begin{tabular}{llrrrr}\toprule
 & & \multicolumn{2}{c}{Pooled demand} & \multicolumn{2}{c}{Periodic demand model}\\
\cmidrule(lr){3-4}\cmidrule(lr){5-6}
Shortage & Issuance & $K=0$ & $K=20$ & $K=0$ & $K=20$\\\midrule
Lost sales & FIFO & \meanCI{57.47}{10.57} & \meanCI{58.82}{14.10} & \meanCI{-32.48}{10.24} & \meanCI{-39.03}{13.42}\\
Lost sales & LIFO & \meanCI{84.01}{14.54} & \meanCI{78.35}{9.77} & \meanCI{-32.05}{14.27} & \meanCI{-42.67}{10.45}\\
Backlogging & FIFO & \meanCI{22.83}{4.18} & \meanCI{28.69}{2.34} & \meanCI{-20.00}{4.39} & \meanCI{-18.12}{2.14}\\
Backlogging & LIFO & \meanCI{37.77}{7.24} & \meanCI{42.48}{2.86} & \meanCI{-22.00}{7.52} & \meanCI{-19.34}{3.09}\\
\bottomrule
\end{tabular}
\end{table}

Across the eight settings, AC earned 22.83 to 84.01 more per day than the pooled controller. When the retailer could model recurring demand and evaluate orders using known costs, the cycle-learning controller earned 18.12 to 42.67 more than AC on the same demand paths. Each difference passed Holm correction within its eight comparisons ($p<0.001$).
\section{From Prediction Error to Inventory Regret}\label{sec:thm}

Even an order that maximizes today's expected profit can leave too little or too much stock for tomorrow. We first bound how much the stock left by an order can matter, then apply that bound to Decision-TabPFN and to a planner that explicitly learns demand. Write $J_T(\pi)=\mathbb E_\pi[\sum_{t=1}^T P_t]$ for expected cumulative profit. Dynamic regret is the difference $J_T(\pi^\star)-J_T(\pi)$ relative to a policy that knows the true demand laws and phase and orders optimally over all $T$ periods.

\subsection{How long can starting inventory affect value?}

Consider lost sales with initially empty stock, zero lead time, shelf life $m\geq1$, integer orders from $0$ to $A$ ($A\geq1$), and FIFO or LIFO issuance. Revenue and cost coefficients are known and nonnegative. No more than $\bar d=mA$ units can be sold in one period. With $Z_t=\min\{D_t,\bar d\}$ and $d=\bar d+1$ possible clipped demands, define
\begin{align}
 W_t=P_t+pD_t+c_0\in[0,\mathcal R],\;
 c_0=cA+K+h\bar d+eA,\quad
 \mathcal R=(r+p+h)\bar d+(c+e)A+K\label{eq:main_bounded_reward}
\end{align}
Adding $pD_t+c_0$ leaves expected regret unchanged because orders do not affect demand. Both $W_t$ and the inventory transition depend only on $Z_t$, even when demand is unbounded. To isolate the value of starting stock, compare two systems after the same demand history. With common orders and demands, a system with more stock at every age can sell at most its initial excess in additional units. Conversely, ordering zero for $m$ days lets all initial stock sell or expire. Together these comparisons bound the difference in optimal remaining value between any two admissible inventories by a constant $\mathcal S$ independent of the remaining horizon (Lemma~\ref{lem:optimal_span}). Without expiration or disposal, a single nonperishable unit under zero demand costs $hL$ to hold over $L$ remaining days (Appendix~\ref{app:lifetime_mechanism}).

\subsection{What the bound implies for direct action scoring}

At an inventory visited by AC, two distinct decisions can forgo profit. AC may select an order below the best one-day profit, and that best one-day order may itself sacrifice future inventory value. Table~\ref{tab:dynamic_ac_diagnostic} measures both losses at the same inventories and reports the signed difference in continuation value needed to recover AC's total loss. Proposition~\ref{prop:direct_bridge} bounds the expected immediate loss by $\Gamma_t+\lambda_t\log B$, where $\Gamma_t$ is the range of immediate-profit prediction errors across orders, $B$ is the number of retained orders, and $\lambda_t=\tau_t(s_t+\epsilon)$ is the sampling temperature in profit units. Even an exact order score leaves the second loss possible. Lemma~\ref{lem:optimal_span} bounds how far orders can differ in continuation value.

If the best immediate order has a uniform positive gap over its competitors, Corollary~\ref{cor:conditional_ac} gives sublinear regret when the expected sums of the score-error range, the sampling bound and the dynamic loss of the best one-day order are each sublinear. For default top-ten sampling, $\lambda_t\log B\geq10^{-7}\log 10$ after warm-up. Summing this upper bound on sampling loss cannot certify sublinear regret, although actual regret may grow more slowly. Proposition~\ref{prop:ac_certificate} gives a separate sufficient test using score margins, a bound on score error and the chance that two orders leave different inventories.

\subsection{Learning demand and planning over the remaining horizon}

A planner can account for the future stock that one-day scoring overlooks. For this extension, suppose daily demands are independent nonnegative integers with finite means and their laws repeat with unknown period $H\leq H_{\max}$, with $H_{\max}$ known. Demand is observed or recovered from shortage costs when $p>0$. For each candidate period, the planner learns a categorical distribution at each cycle position with one Dirichlet pseudocount per clipped demand value. Each observation updates these distributions and the candidate weights. Their mixture $\widehat\nu_t$ predicts the true law $\nu_t$ of $Z_t$ without observing the period or phase.
\begin{proposition}[Prediction without period identification]\label{prop:period_learning}
Writing $\operatorname{KL}$ for Kullback--Leibler divergence and $\mathcal C_T(H)$ for the demand-model complexity defined in Appendix~\ref{app:period_mixture}, the mixture satisfies
\begin{align}
 \sum_{t=1}^T\mathbb E\!\left[\operatorname{KL}(\nu_t\|\widehat\nu_t)\right]
 \leq\mathcal C_T(H)\leq\log H_{\max}+H(d-1)\log(T+d).\label{eq:main_prediction_bound}
\end{align}
\end{proposition}
The prediction bound follows from Bayesian mixture dominance and Dirichlet sequence probabilities \citep{hutter2003convergence,watanabe2015achievability}. To use it for ordering, let $U_t(\mathbf v,Z_{<t})$ be the optimal expected remaining adjusted reward from inventory $\mathbf v$ after demand history $Z_{<t}=(Z_1,\ldots,Z_{t-1})$, with zero terminal value. Under the mixture's joint demand law, the planner updates its forecast after each hypothetical demand. The stock bound applies even though those joint predictions can be dependent.
\begin{lemma}[Inventory value sensitivity]\label{lem:optimal_span}
Put $\mathcal G=(r+p)mA$ and $\mathcal S=m\mathcal R+2\mathcal G$. For any action-independent future demand law, including the mixture, and every remaining horizon,
\begin{align}
 -m\mathcal R-\mathcal G\leq U_t(\mathbf v,Z_{<t})-U_t(\mathbf0,Z_{<t})\leq\mathcal G.\label{eq:main_optimal_span}
\end{align}
\end{lemma}
Stock conservation further sharpens $\mathcal S$ to a constant independent of the fixed fee $K$, although $\mathcal R$ still depends on $K$ (Appendix~\ref{app:refined_span}).

\paragraph{From forecast error to control loss.}

Fix a joint demand model $\mathbb Q$ that predicts $Z_t$ from past demands independently of orders, with conditional forecast $\widehat\nu_t$. For a policy $\pi$ using only information available at decision time, $g_t^{\mathbb Q}$ is the model's expected loss from using its current order and then acting optimally. Appendix~\ref{app:common_cancellation} bounds dynamic regret using total variation distance $\operatorname{TV}$.
\begin{align}
 J_T(\pi^\star)-J_T(\pi)
 \leq \underbrace{2(\mathcal R+\mathcal S)\sum_{t=1}^T
 \mathbb E[\operatorname{TV}(\nu_t,\widehat\nu_t)]}_{\text{demand-prediction error}}
 +\underbrace{\sum_{t=1}^T\mathbb E[g_t^{\mathbb Q}]}_{\text{model-planning error}}.
 \label{eq:prediction_control_transfer}
\end{align}
Past demand can still inform forecasts after the starting stock expires. At each policy's next state, subtract the model value of empty stock after the same demand history. Because orders do not affect demand, the forecast error of this history-only term cancels in expectation between policies. Lemma~\ref{lem:optimal_span} bounds the remaining stock effect, so the coefficient $2(\mathcal R+\mathcal S)$ is independent of the days remaining.

\paragraph{Checking a proposed order.}

Let $Q_t^{\mathrm{mix}}(a)$ be the expected adjusted reward from ordering $a$ and acting optimally thereafter under the learned model. After $N_0$ warm-up periods, the planner accepts the proposed order $\widetilde a_t$ if its loss is within tolerance $\epsilon_t\geq0$,
\begin{align}
 \max_a Q_t^{\mathrm{mix}}(a)-Q_t^{\mathrm{mix}}(\widetilde a_t)\leq\epsilon_t.\label{eq:main_check}
\end{align}
and takes a maximizing order otherwise. The resulting policy $\pi^{\mathrm C}$ can use TabPFN or any other proposer (Algorithm~\ref{alg:checked_planning}).
\begin{theorem}[Unknown demand to optimal-policy regret]\label{thm:end_to_end}
Under the preceding model, exact planning and the checked rule give, for $T\geq N_0$,
\begin{align}
 J_T(\pi^\star)-J_T(\pi^{\mathrm C})
 \leq(\mathcal R+\mathcal S)\left[N_0+\sqrt{2T\mathcal C_T(H)}\right]
 +\sum_{t=N_0+1}^{T}\epsilon_t,\label{eq:end_to_end_regret}
\end{align}
where $\pi^\star$ knows the true laws and phase and is dynamically optimal over $T$ periods. With fixed problem parameters and $\epsilon_t=\epsilon_0/t$, expected regret is $O(\sqrt{T\log T})$.
\end{theorem}
Proposition~\ref{prop:period_learning} and Pinsker's inequality control the prediction term in Eq.~\eqref{eq:prediction_control_transfer}. Planning contributes at most $N_0(\mathcal R+\mathcal S)$ during warm-up and at most $\epsilon_t$ per day thereafter. A two-point example gives an $\Omega(\sqrt T)$ lower bound (Appendix~\ref{app:e2e_lower}).

\paragraph{Computational scope.}

Partitioning the horizon into $K_T$ predetermined blocks adds at most $(K_T-1)\mathcal S$ to the bound. For two-period blocks this allowance grows linearly. Certifying a proposed order therefore requires planning to the end or bounding the omitted continuation value. In the small exact instances, all 3,040 checks passed across 160 trajectories (Appendix~\ref{app:planning_execution}). Appendix~\ref{app:count_dp} gives the cost of exact planning on a larger grid.

\paragraph{Relation to exogenous demand models.}\label{sec:theory_position}

\citet{gong2024bandits} derive square-root-order regret for a known cycle length and discuss an unknown length with a known upper bound in Remark~2. Our planner likewise assumes such a bound. For age-structured inventory, finite shelf life bounds the effect of changing the starting stock, while centering at empty inventory removes the shared history term from the policy comparison. Appendix~\ref{app:theory_comparison} also compares the episodic guarantees of \citet{wan2026exogenous}.
\section{Discussion and Conclusion}\label{sec:conclusion}
Decision-TabPFN provides a way to order from stock by age, realized profits and the rest of the operating record without training a policy or specifying a demand cycle. If demand can be recovered and costs are known, the choice also depends on which structure the retailer is willing to use. Cost-optimizing FO combines the frozen demand forecaster with the one-day profit formula (Table~\ref{tab:full_history_orders}). When recurrence is a credible assumption, the explicit cycle controller earned more than AC in all eight synthetic settings (Table~\ref{tab:planning_steps}). A safety-stock buffer needs separate validation. In the Rossmann simulations the ranking changed when both selected configurations transferred together to a new inventory regime (Table~\ref{tab:rossmann_perishable}).

Even with exact one-day profits, the best order for today may leave less valuable inventory for later. Table~\ref{tab:dynamic_ac_diagnostic} measures that loss at AC's own inventories and gives a practical reason to evaluate longer lookahead when a small action space permits it. Under lost sales, finite shelf life bounds the effect of initial stock on future value, while past demand still informs forecasts. This distinction explains both the conditions that direct scoring would need for low regret and the guarantee obtained by explicitly learning demand and planning through the remaining horizon.
\clearpage
\subsection*{AI use statement}
AI helps us polish our articles and correct grammatical errors. The authors take responsibility for all content and results.
\subsection*{Ethics statement}
This work uses synthetic demand and simulated inventories, with no human participants or personal customer data. Deployment requires validation of service and waste \mbox{outcomes beyond the profit objective.}
\subsection*{Reproducibility statement}
Appendix~\ref{app:end_to_end} gives the proofs and mathematical checks. Appendices~\ref{appendix:sec:system_details} and~\ref{app:new_protocol} describe the inventory dynamics, policy inputs and evaluation protocols. The remaining appendices report the experimental settings and statistical comparisons.
\bibliographystyle{iclr2027_conference}
\bibliography{references}

@article{chao2015approximation,
  author = {Chao, Xiuli and Gong, Xiting and Shi, Cong and Zhang, Huanan},
  title = {Approximation algorithms for perishable inventory systems},
  journal = {Operations Research},
  volume = {63},
  number = {3},
  pages = {585--601},
  year = {2015},
  publisher = {INFORMS},
  doi = {10.1287/opre.2015.1386}
}

@article{chen2023learningorder,
  title={Learning to Order for Inventory Systems with Lost Sales and Uncertain Supplies},
  author={Chen, Boxiao and Jiang, Jiashuo and Zhang, Jiawei and Zhou, Zhengyuan},
  journal={Management Science},
  volume={70}, number={12}, pages={8631--8646}, year={2024},
  doi={10.1287/mnsc.2022.02476},
  url={https://doi.org/10.1287/mnsc.2022.02476}
}

@inproceedings{erickson2025tabarena,
  title = {{TabArena}: A Living Benchmark for Machine Learning on Tabular Data},
  author = {Erickson, Nick and Purucker, Lennart and Tschalzev, Andrej and Holzm{\"u}ller, David and Desai, Prateek Mutalik and Salinas, David and Hutter, Frank},
  booktitle = {Advances in Neural Information Processing Systems},
  volume = {38},
  pages = {17285--17350},
  doi = {10.52202/085713-0519},
  year = {2025},
  url = {https://doi.org/10.52202/085713-0519}
}

@article{gijsbrechts2022can,
  author = {Gijsbrechts, Joren and Boute, Robert N. and Van Mieghem, Jan A. and Zhang, Dennis J.},
  title = {Can deep reinforcement learning improve inventory management? Performance on lost sales, dual-sourcing, and multi-echelon problems},
  journal = {Manufacturing \& Service Operations Management},
  volume = {24},
  number = {3},
  pages = {1349--1368},
  year = {2022},
  publisher = {INFORMS},
  doi = {10.1287/msom.2021.1064}
}

@article{gong2024bandits,
  author = {Gong, Xiao-Yue and Simchi-Levi, David},
  title = {Bandits atop reinforcement learning: Tackling online inventory models with cyclic demands},
  journal = {Management Science},
  volume = {70},
  number = {9},
  pages = {6139--6157},
  year = {2024},
  publisher = {INFORMS},
  doi = {10.1287/mnsc.2023.4947}
}

@inproceedings{guez2012efficient,
 author={Guez, Arthur and Silver, David and Dayan, Peter},
 title={Efficient {Bayes-Adaptive} Reinforcement Learning using Sample-Based Search},
 booktitle={Advances in Neural Information Processing Systems},
 volume={25},
 year={2012},
 url={https://proceedings.neurips.cc/paper_files/paper/2012/file/35051070e572e47d2c26c241ab88307f-Paper.pdf}
}

@misc{gupta2026bootstrapconditioned,
  title = {{Bootstrap-Conditioned Action Selection with Tabular Foundation Models}},
  author = {Gupta, Devansh and Tavker, Shiv and Efimov, Dmitry and Sathyanarayana, Suchitra and Bhutani, Gitanjali and Oreshkin, Boris N.},
  year = {2026},
  eprint = {2608.06559},
  note = {arXiv preprint},
  doi = {10.48550/arXiv.2608.06559},
  archivePrefix = {arXiv},
  primaryClass = {cs.LG},
  url = {https://arxiv.org/abs/2608.06559}
}

@inproceedings{hollmann2022tabpfn,
  title={{TabPFN}: A Transformer That Solves Small Tabular Classification Problems in a Second},
  author={Hollmann, Noah and M{\"u}ller, Samuel and Eggensperger, Katharina and Hutter, Frank},
  booktitle={The Eleventh International Conference on Learning Representations},
  year={2023},
  url={https://openreview.net/forum?id=cp5PvcI6w8_}
}

@article{hollmann2025accurate,
  title={Accurate predictions on small data with a tabular foundation model},
  author={Hollmann, Noah and M{\"u}ller, Samuel and Purucker, Lennart and Krishnakumar, Arjun and K{\"o}rfer, Max and Hoo, Shi Bin and Schirrmeister, Robin Tibor and Hutter, Frank},
  doi={10.1038/s41586-024-08328-6},
  journal={Nature},
  volume={637},
  number={8045},
  pages={319--326},
  year={2025},
  publisher={Nature Publishing Group UK London}
}

@article{huh2009adaptive,
  author = {Huh, Woonghee Tim and Janakiraman, Ganesh and Muckstadt, John A. and Rusmevichientong, Paat},
  title = {An adaptive algorithm for finding the optimal base-stock policy in lost sales inventory systems with censored demand},
  journal = {Mathematics of Operations Research},
  volume = {34},
  number = {2},
  pages = {397--416},
  year = {2009},
  publisher = {INFORMS},
  doi = {10.1287/moor.1080.0367}
}

@article{hutter2003convergence,
  title={Convergence and Loss Bounds for {Bayesian} Sequence Prediction},
  author={Hutter, Marcus},
  doi={10.1109/TIT.2003.814488},
  journal={IEEE Transactions on Information Theory},
  volume={49}, number={8}, pages={2061--2067}, year={2003},
  url={https://www.hutter1.net/ai/spupper.htm}
}

@incollection{karaesmen2010managing,
  author = {Karaesmen, Itir Z. and Scheller--Wolf, Alan and Deniz, Borga},
  title = {Managing perishable and aging inventories: Review and future research directions},
  booktitle = {Planning Production and Inventories in the Extended Enterprise: A State of the Art Handbook, Volume 1},
  editor = {Kempf, Karl G. and Keskinocak, P{\i}nar and Uzsoy, Reha},
  series = {International Series in Operations Research \& Management Science},
  volume = {151},
  pages = {393--436},
  year = {2011},
  publisher = {Springer},
  address = {New York, NY},
  doi = {10.1007/978-1-4419-6485-4_15}
}

@misc{mukherjee2026censoredinventory,
  title = {{In-Context Learning for Data-Driven Censored Inventory Control}},
  author = {Mukherjee, Sohom and Pham, Anh-Duy and Pibernik, Richard and Xu, Yunbei},
  year = {2026},
  eprint = {2605.14840},
  note = {arXiv preprint},
  doi = {10.48550/arXiv.2605.14840},
  archivePrefix = {arXiv},
  primaryClass = {cs.LG},
  url = {https://arxiv.org/abs/2605.14840}
}

@inproceedings{muller2021transformers,
  title={Transformers Can Do {Bayesian} Inference},
  author={M{\"u}ller, Samuel and Hollmann, Noah and Pineda Arango, Sebastian and Grabocka, Josif and Hutter, Frank},
  booktitle={International Conference on Learning Representations},
  year={2022},
  url={https://openreview.net/forum?id=KSugKcbNf9}
}

@article{nahmias1982perishable,
  author = {Nahmias, Steven},
  title = {Perishable inventory theory: A review},
  journal = {Operations Research},
  volume = {30},
  number = {4},
  pages = {680--708},
  year = {1982},
  publisher = {INFORMS},
  doi = {10.1287/opre.30.4.680}
}

@book{porteus2002foundations,
  author = {Porteus, Evan L.},
  title = {Foundations of Stochastic Inventory Theory},
  year = {2002},
  publisher = {Stanford University Press},
  doi = {10.1515/9781503619883}
}

@inproceedings{ross2011reduction,
  title={A Reduction of Imitation Learning and Structured Prediction to No-Regret Online Learning},
  author={Ross, Stephane and Gordon, Geoffrey and Bagnell, Drew},
  booktitle={Proceedings of the Fourteenth International Conference on Artificial Intelligence and Statistics},
  series={Proceedings of Machine Learning Research},
  volume={15}, pages={627--635}, year={2011},
  url={https://proceedings.mlr.press/v15/ross11a.html}
}

@incollection{scarf1960optimality,
  author = {Scarf, Herbert},
  title = {The optimality of {(S, s)} policies in the dynamic inventory problem},
  booktitle = {Mathematical Methods in the Social Sciences, 1959},
  editor = {Arrow, Kenneth J. and Karlin, Samuel and Suppes, Patrick},
  pages = {196--202},
  year = {1960},
  publisher = {Stanford University Press},
  address = {Stanford, CA}
}

@inproceedings{sinclair2023hindsight,
  title={Hindsight Learning for {MDP}s with Exogenous Inputs},
  author={Sinclair, Sean R. and Vieira Frujeri, Felipe and Cheng, Ching-An and Marshall, Luke and Barbalho, Hugo De Oliveira and Li, Jingling and Neville, Jennifer and Menache, Ishai and Swaminathan, Adith},
  booktitle={Proceedings of the 40th International Conference on Machine Learning},
  series={Proceedings of Machine Learning Research},
  volume={202},
  pages={31877--31914},
  year={2023},
  url={https://proceedings.mlr.press/v202/sinclair23a.html}
}

@inproceedings{sridhar2025regent,
  title = {{REGENT}: A Retrieval-Augmented Generalist Agent That Can Act In-Context in New Environments},
  author = {Sridhar, Kaustubh and Dutta, Souradeep and Jayaraman, Dinesh and Lee, Insup},
  booktitle = {International Conference on Learning Representations},
  year = {2025},
  url = {https://arxiv.org/abs/2412.04759}
}

@inproceedings{vonoswald2023gradient,
  title = {Transformers Learn In-Context by Gradient Descent},
  author = {von Oswald, Johannes and Niklasson, Eyvind and Randazzo, Ettore and Sacramento, Jo{\~a}o and Mordvintsev, Alexander and Zhmoginov, Andrey and Vladymyrov, Max},
  booktitle = {Proceedings of the 40th International Conference on Machine Learning},
  series = {Proceedings of Machine Learning Research},
  volume = {202},
  pages = {35151--35174},
  year = {2023},
  url = {https://proceedings.mlr.press/v202/von-oswald23a.html}
}

@misc{wan2026exogenous,
  title={Exploiting Exogenous Structure for Sample-Efficient Reinforcement Learning},
  author={Wan, Jia and Sinclair, Sean R. and Shah, Devavrat and Wainwright, Martin J.},
  year={2026}, eprint={2409.14557}, archivePrefix={arXiv},
  doi={10.48550/arXiv.2409.14557},
  note={arXiv preprint, version 4, revised July 2026}, url={https://arxiv.org/abs/2409.14557v4}
}

@article{watanabe2015achievability,
  title={Achievability of Asymptotic Minimax Regret by Horizon-Dependent and Horizon-Independent Strategies},
  author={Watanabe, Kazuho and Roos, Teemu},
  journal={Journal of Machine Learning Research},
  volume={16}, number={71}, pages={2357--2375}, year={2015},
  url={https://jmlr.org/papers/v16/watanabe15a.html}
}

@article{yuan2021marrying,
  author = {Yuan, Hao and Luo, Qi and Shi, Cong},
  title = {Marrying stochastic gradient descent with bandits: Learning algorithms for inventory systems with fixed costs},
  journal = {Management Science},
  volume = {67},
  number = {10},
  pages = {6089--6115},
  year = {2021},
  publisher = {INFORMS},
  doi = {10.1287/mnsc.2020.3799}
}

@article{zhang2018perishable,
  author = {Zhang, Huanan and Chao, Xiuli and Shi, Cong},
  title = {Technical Note---Perishable inventory systems: Convexity results for base-stock policies and learning algorithms under censored demand},
  journal = {Operations Research},
  volume = {66},
  number = {5},
  pages = {1276--1286},
  year = {2018},
  publisher = {INFORMS},
  doi = {10.1287/opre.2018.1724}
}
\clearpage
\appendix
\setcounter{topnumber}{4}
\setcounter{bottomnumber}{3}
\setcounter{totalnumber}{6}
\renewcommand{\topfraction}{0.93}
\renewcommand{\bottomfraction}{0.85}
\renewcommand{\textfraction}{0.07}
\renewcommand{\floatpagefraction}{0.72}
\setlength{\textfloatsep}{10pt plus 2pt minus 2pt}
\setlength{\floatsep}{8pt plus 2pt minus 2pt}
\setlength{\intextsep}{9pt plus 2pt minus 2pt}
\makeatletter
\setlength{\@fptop}{0pt}
\setlength{\@fpsep}{12pt}
\setlength{\@fpbot}{0pt plus 1fil}
\makeatother
\renewcommand{\theequation}{A.\arabic{equation}}
\renewcommand{\theHequation}{appendix.\arabic{equation}}
\setcounter{equation}{0}
\section{End-to-End Guarantee for the Planning Extension}\label{app:end_to_end}
\begin{algorithm}[htbp]
\caption{Planning extension with checked TabPFN proposals}
\label{alg:checked_planning}
\begin{algorithmic}[1]
\REQUIRE Candidate-period bound $H_{\max}$, horizon $T$, warm-up length $N_0$, deterministic tolerances $\epsilon_t\geq0$, order proposer
\STATE Initialize the demand counts to zero and the weight of each candidate period $h$ to $w_{h,1}=1/H_{\max}$
\FOR{$t=1$ to $T$}
\STATE Obtain proposal $\widetilde a_t$ from the warm-up or TabPFN rule
\IF{$t>N_0$}
\STATE Compute $Q_t^{\mathrm{mix}}$ by Bellman planning with future posterior updates
\STATE If Eq.~\eqref{eq:main_check} fails, replace $\widetilde a_t$ by a maximizing action
\ENDIF
\STATE Execute $\widetilde a_t$, observe feedback and recover $Z_t=\min\{D_t,mA\}$
\STATE For each candidate period $h$, update $w_{h,t+1}\propto w_{h,t}q_{h,t}(Z_t)$ using its forecast $q_{h,t}$ from before the observation, then normalize the weights
\STATE Increment all candidate-period counts and append the executed transition to the context
\ENDFOR
\end{algorithmic}
\end{algorithm}
This appendix analyzes the full-horizon planning rule in Algorithm~\ref{alg:checked_planning}. Appendix~\ref{app:planning_execution} reports its execution on small instances. Algorithm~\ref{alg:decision_tabpfn} specifies the direct-scoring policy evaluated in Section~\ref{sec:experiments}.

\subsection{Information and exact bounded reduction}\label{app:bounded_reduction}
Assume lost sales, zero lead time, lifetime $m\geq1$, integer orders $\{0,\ldots,A\}$ with $A\geq1$, and fixed FIFO or LIFO issuance. Revenue and cost coefficients are known and nonnegative. Demands are independent, nonnegative integers with finite means and unknown period $H\leq H_{\max}$. The algorithm knows an upper bound $H_{\max}$, the physical transitions, and the cost coefficients, but not $H$, the phase laws, or their parameters. Full demand is observed after each action: under the paper's feedback model, $D_t=y_t+c_t^u/p$ when $p>0$. Alternatively, direct demand observation suffices.~Sales~alone~do~not~suffice.

Starting empty, every residual cohort is at most $A$. Put $\bar d=mA$, $d=\bar d+1$, and $Z_t=\min\{D_t,\bar d\}$. Write $F(\mathbf v,a,z)$ for the deterministic age transition. Define
\begin{align}
 c_0&=cA+K+h\bar d+eA,&
 W(\mathbf v,a,Z_t)&=P_t+pD_t+c_0,\label{eq:bounded_transform}\\
 \mathcal R&=(r+p+h)\bar d+(c+e)A+K,&
 \mathcal G&=(r+p)\bar d,\qquad \mathcal S=m\mathcal R+2\mathcal G.\label{eq:span_constants}
\end{align}
With $I=\sum_{i=2}^m v_i$, the adjusted reward is computable from $Z_t$ alone:
\begin{align}
 W(\mathbf v,a,z)=(r+p)\min\{I+a,z\}-ca-K\mathbf1\{a>0\}
 -h(I+a-z)^+-ev_1+c_0.
\end{align}
Thus $0\leq W\leq\mathcal R$. If $D_t\geq\bar d$, all available stock is sold and the next state is empty, so clipping changes neither the transition nor $W$. This is an exact sufficient reduction for control, not an approximation to the demand tail. Since $\sum_t(pD_t+c_0)$ has the same expectation under every policy, expected regrets for $P_t$ and $W_t$ agree exactly. Finite demand means ensure that \mbox{expected profits exist before the adjustment.}

\subsection{A physical value bound for any predictive law}\label{app:optimal_span}
The following argument applies to any action-independent law of future clipped demands, including a posterior predictive law whose successive draws are dependent. Let $U_t(\mathbf v,z_{<t})$ be its optimal remaining expected adjusted reward, with zero terminal value.

\begin{proof}[Proof of Lemma~\ref{lem:optimal_span}]
First compare a system starting from $\mathbf v\geq\mathbf0$ with an empty system. Use identical demands and identical orders. Let $w_i$ be the units in age group $i$ after expiration and replenishment, with groups indexed from oldest to youngest. After demand $z$ is served under FIFO, the units remaining in group $i$ equal
\begin{align}
 \min\left\{w_i,\left(\sum_{j\leq i}w_j-z\right)^+\right\}.
\end{align}
For LIFO the sum is over $j\geq i$. Both expressions are nondecreasing in every input coordinate. Expiration and the insertion of a common new order also preserve order.

Let $E_t$ be the excess stock before expiration on day $t$. Superscripts $+$ and $0$ distinguish the initially stocked and empty systems. Writing $y_t$ for sales and $e_t$ for units expiring, conservation under a common order gives
\begin{align}
 E_t=E_{t+1}+(y_t^{+}-y_t^{0})+(e_t^{+}-e_t^{0}),
\end{align}
where both differences on the right are nonnegative. Summed additional sales are therefore at most initial excess stock, which is at most $\bar d$. Identical orders incur identical unit and setup costs, while excess holding and expiration costs are nonnegative. Hence the larger system's cumulative adjusted-reward advantage is at most $(r+p)\bar d=\mathcal G$.

Apply this comparison to a policy optimal in the larger system. The empty system can implement its orders by maintaining a virtual larger state using observed demands. Those orders remain feasible because the action set is the same at every state. The future demand law is unchanged by this construction. Taking expectations and optimizing in the empty system proves
\begin{align}
 U_t(\mathbf v,z_{<t})-U_t(\mathbf0,z_{<t})\leq\mathcal G.\label{eq:one_sided_stock}
\end{align}

For the other direction, the system starting at $\mathbf v$ may order zero for $m$ periods. By then every initial unit has either sold or expired, and the adjusted rewards earned during the wait are nonnegative. Starting empty, any policy earns at most $m\mathcal R$ over the same prefix. Its terminal inventory contributes at most $\mathcal G$ above the empty-state continuation by Eq.~\eqref{eq:one_sided_stock}. Crucially, both policies induce the same distribution of the demand history at the end of the prefix. Comparing their continuations therefore gives
\begin{align}
 U_t(\mathbf0,z_{<t})-U_t(\mathbf v,z_{<t})\leq m\mathcal R+\mathcal G.
\end{align}
If fewer than $m$ periods remain, the bound follows directly from $0\leq W\leq\mathcal R$. Combining the two inequalities proves the lemma. No clearing event, mixing condition, or action gap is needed. The argument bounds optimal values, not the profit difference between arbitrary policies that~keep~using~identical~orders~forever.
\end{proof}

\subsection{Learning unknown cyclic demand}\label{app:period_mixture}
For each candidate period $h\in\{1,\ldots,H_{\max}\}$, place independent $\operatorname{Dirichlet}(1,\ldots,1)$ priors on the $d$-category distribution of each residue. Assign prior mass $1/H_{\max}$ to each candidate. The phase assigned by candidate $h$ is $1+((t-1)\bmod h)$. This assignment uses only the observation date. Let $N_{h,j,z}(t)$ count clipped observations $z$ before $t$ in residue $j$ under candidate $h$, and $N_{h,j}(t)=\sum_zN_{h,j,z}(t)$. Its next prediction is
\begin{align}
 q_{h,t}(z)=\frac{N_{h,j,z}(t)+1}{N_{h,j}(t)+d},\qquad j=1+((t-1)\bmod h).
\end{align}
With $Q_h(z_{<t})$ its integrated sequence likelihood, update the mixture weights and prediction by
\begin{align}
 w_{h,t}=\frac{Q_h(z_{<t})}{\sum_{h'}Q_{h'}(z_{<t})},\qquad
 \widehat\nu_t(z\mid z_{<t})=\sum_{h=1}^{H_{\max}}w_{h,t}q_{h,t}(z).\label{eq:period_mixture}
\end{align}
Every observed demand is included, regardless of which action was proposed or executed. A shifted time origin is absorbed by the candidate's freely estimated residue laws. The construction controls predictions without asserting recovery of a unique fundamental period.

\begin{proof}[Proof of Proposition~\ref{prop:period_learning}]
For a residue containing $n$ observations with category counts $n_0,\ldots,n_{d-1}$, integration under the uniform Dirichlet prior gives
\begin{align}
 Q_j(z_{1:n})=\frac{(d-1)!\prod_z n_z!}{(n+d-1)!}
 =\binom{n+d-1}{d-1}^{-1}\binom{n}{n_0,\ldots,n_{d-1}}^{-1}.
\end{align}
The true probability of this count vector is at most one. Thus the probability of any one sequence with those counts under any categorical law is at most the reciprocal of the multinomial coefficient. For the true period $H$, multiplication over residues yields
\begin{align}
 \log\frac{\mathbb P(Z_{1:T})}{Q_H(Z_{1:T})}
 \leq\sum_{j=1}^{H}\log\binom{n_j(T)+d-1}{d-1}.
\end{align}
Since $\mathbb Q\geq Q_H/H_{\max}$ pointwise, the full mixture satisfies the pathwise sequence bound
\begin{align}
 \log\frac{\mathbb P(Z_{1:T})}{\mathbb Q(Z_{1:T})}
 \leq\mathcal C_T(H)
 :=\log H_{\max}+\sum_{j=1}^{H}\log\binom{n_j(T)+d-1}{d-1}\nonumber\\
 \leq\log H_{\max}+H(d-1)\log(T+d).\label{eq:mixture_complexity}
\end{align}
Here $n_j(T)$ counts times, not visits to a policy-dependent state. Taking expectations and applying the KL chain rule gives the stated cumulative prediction bound. With total variation defined as half the $\ell_1$ distance, Pinsker's inequality and Cauchy--Schwarz imply
\begin{align}
 \sum_{t=1}^{T}\mathbb E\!\left[\operatorname{TV}(\nu_t,\widehat\nu_t)\right]
 \leq\sqrt{\frac{T\mathcal C_T(H)}{2}}.\label{eq:predictive_tv}
\end{align}
The proof combines mixture dominance and the KL chain rule \citep{hutter2003convergence} with Dirichlet sequence probabilities \citep{watanabe2015achievability}. The period-wise combination above is specific to our predictor. Their application here is valid despite adaptive inventory decisions because the complete demand sequence is observed and unaffected by those decisions. No approximation property of~the~frozen~checkpoint~is~assumed.
\end{proof}

\subsection{The planning and action-checking algorithm}\label{app:planning_algorithm}
Let $(z_{<t},z)$ denote the demand history after appending observation $z$. With terminal value $U_{T+1}=0$, the Bellman recursion under the joint predictive law $\mathbb Q$ is
\begingroup
\begin{align}
 Q_t^{\mathrm{mix}}(\mathbf v,z_{<t},a)
 &=\sum_{z=0}^{\bar d}\widehat\nu_t(z\mid z_{<t})
 \left[W(\mathbf v,a,z)+U_{t+1}(F(\mathbf v,a,z),(z_{<t},z))\right],\label{eq:mixture_bellman}\\
 U_t(\mathbf v,z_{<t})&=\max_{a\in\mathcal A}Q_t^{\mathrm{mix}}(\mathbf v,z_{<t},a).
\end{align}
\endgroup
Every hypothetical next observation updates all candidate-period counts and their posterior weights before the next prediction. Replacing this law by independent samples from a frozen point forecast~would~define~a~different~planner.

The direct TabPFN scorer and its sampling rule may propose $\widetilde a_t$. Fix a warm-up length $N_0$ and deterministic tolerances $\epsilon_t\geq0$. For $t>N_0$, accept this proposal only if
\begin{align}
 U_t(\mathbf v_{t-1},Z_{<t})-
 Q_t^{\mathrm{mix}}(\mathbf v_{t-1},Z_{<t},\widetilde a_t)\leq\epsilon_t.\label{eq:certified_acceptance}
\end{align}
Otherwise execute a maximizing action in Eq.~\eqref{eq:mixture_bellman}. This permits the positive-temperature proposer, but does not permit an unchecked random action after certification. The proposal may depend on the complete operational history, and the theorem requires no accuracy guarantee for the proposal. The bound includes the cost of any feasible initialization, including the \mbox{four warm-up orders in the main experiment.}

The reference implementation enumerates the finite decision tree, including posterior updates, and supports rational arithmetic for small verification cases. A finite tree specifies how to execute the rule, although its computational cost can be prohibitive. Inexact planning is admissible only with valid bounds $\underline Q_t(a)\leq Q_t^{\mathrm{mix}}(a)\leq\overline Q_t(a)$: the check
\begin{align}
 \max_a\overline Q_t(a)-\underline Q_t(\widetilde a_t)\leq\epsilon_t
\end{align}
then suffices. If it fails, refinement must continue or the actual certified gap must be charged. An arbitrary finite-depth rollout with an unverified value model does not inherit the theorem.

\subsection{Cancellation of the common forecasting error}\label{app:common_cancellation}
The pivotal step is to center continuation values at empty inventory. Denote the true clipped-demand law at time $t$ by $\nu_t$. The gap $g_t^{\mathbb Q}$ in Eq.~\eqref{eq:prediction_control_transfer}, evaluated for the period mixture at a particular inventory, history and order, is
\begin{align}
 A_t^{\mathrm{mix}}(\mathbf v,z_{<t},a)=U_t(\mathbf v,z_{<t})-Q_t^{\mathrm{mix}}(\mathbf v,z_{<t},a).
\end{align}
The Bellman residual when the model value is evaluated under the true law is
\begingroup
\begin{align}
 \delta_t(\mathbf v,a,z_{<t})
 &=(\nu_t-\widehat\nu_t)
 \left[W(\mathbf v,a,Z)+U_{t+1}(F(\mathbf v,a,Z),(z_{<t},Z))\right]\nonumber\\
 &=\delta_t^{0}(z_{<t})+\delta_t^{\mathrm{inv}}(\mathbf v,a,z_{<t}),\label{eq:centered_residual}
\end{align}
\endgroup
where $(\nu-\widehat\nu)[f]$ denotes the difference of expectations. The two terms below separate the error at empty stock from the residual due to the current inventory and order.
\begingroup
\begin{align}
 \delta_t^{0}(z_{<t})&=(\nu_t-\widehat\nu_t)[U_{t+1}(\mathbf0,(z_{<t},Z))],\nonumber\\
 \delta_t^{\mathrm{inv}}(\mathbf v,a,z_{<t})&=(\nu_t-\widehat\nu_t)
 [W(\mathbf v,a,Z)+U_{t+1}(F(\mathbf v,a,Z),(z_{<t},Z))
 -U_{t+1}(\mathbf0,(z_{<t},Z))].
\end{align}
\endgroup
Although $\delta_t^{0}$ may be large, it depends only on the exogenous history and has the same expectation under all policies. By Lemma~\ref{lem:optimal_span}, the integrand defining $\delta_t^{\mathrm{inv}}$ lies in
$[-m\mathcal R-\mathcal G,\mathcal R+\mathcal G]$, an interval of width $\mathcal R+\mathcal S$. Consequently,
\begingroup
\begin{align}
 |\delta_t^{\mathrm{inv}}(\mathbf v,a,z_{<t})|
 \leq(\mathcal R+\mathcal S)\operatorname{TV}(\nu_t,\widehat\nu_t).\label{eq:bounded_centered_residual}
\end{align}
\endgroup
The bound is uniform over states and actions, including those selected from adaptive contexts. Bounding the uncentered continuation by $T\mathcal R$ would lose this horizon-independent control.

\begin{proof}[Proof of Theorem~\ref{thm:end_to_end}]
Write $J_T^W(\sigma)=\mathbb E_\sigma[\sum_{t=1}^T W_t]$. For any non-anticipating policy $\sigma$, telescope $U_t$ along its trajectory under the true demand law:
\begingroup
\begin{align}
 J_T^W(\sigma)-U_1(\mathbf0,\emptyset)
 =\sum_t\mathbb E_\sigma[-A_t^{\mathrm{mix}}+\delta_t^{0}(Z_{<t})+\delta_t^{\mathrm{inv}}].\label{eq:mixture_telescope}
\end{align}
\endgroup
Apply this identity to the informed optimal policy $\pi^\star$ and the checked policy $\pi^{\mathrm C}$. Their demand histories have exactly the same distribution, so the expected sums of $\delta_t^{0}$ cancel. The oracle's model action gaps are nonnegative, and each post-warm-up gap of $\pi^{\mathrm C}$ is at most $\epsilon_t$. At a warm-up decision, any action gap is at most $\mathcal R+\mathcal S$: for each possible demand, immediate rewards differ by at most $\mathcal R$, and continuation values at the common updated history differ by at most $\mathcal S$. Thus
\begin{align}
 J_T^W(\pi^\star)-J_T^W(\pi^{\mathrm C})
 \leq N_0(\mathcal R+\mathcal S)+\sum_{t=N_0+1}^{T}\epsilon_t
 +2(\mathcal R+\mathcal S)\sum_t\mathbb E[\operatorname{TV}(\nu_t,\widehat\nu_t)].
\end{align}
Equation~\eqref{eq:predictive_tv} proves the stated bound. Expected regret is identical for the profit and its adjusted reward. For $T<N_0$, replace $N_0$ by $T$. The proof retains the planning-gap term throughout. Its comparator is the globally optimal finite-horizon policy, which knows the demand laws and current phase and \mbox{chooses each order before demand is observed.}\looseness=-1\relax
\end{proof}

\subsection{Anytime blocks and computational scope}\label{app:anytime_planning}
Write $R_T(\pi)=J_T(\pi^\star)-J_T(\pi)$. For predetermined blocks, use the same globally updated mixture but plan to the end of the current block, with zero terminal value. Within each block, the preceding cancellation proof compares with its true-law optimal policy from the learner's actual starting state. Comparing this block optimum with the global optimum costs at most $\mathcal S$ at each nonfinal boundary, since the omitted true optimal continuation has physical value span at most $\mathcal S$. Telescoping across blocks gives
\begin{align}
 R_T(\pi^{\mathrm C})\leq(\mathcal R+\mathcal S)
 \left[N_0+\sqrt{2T\mathcal C_T(H)}\right]
 +\sum_{t=N_0+1}^{T}\epsilon_t+(K_T-1)\mathcal S,\label{eq:block_extension}
\end{align}
when $T$ is a block endpoint and $K_T$ is the number of blocks. At a time inside a planned block, comparing the truncated prefix adds at most one further $\mathcal S$: the continuation at the truncation has that state span. Equivalently, bound the prefix action gaps using the same model potential and retain its terminal state-dependent value. The history-only terminal baseline cancels. Block lengths $1,2,4,\ldots$ give $K_T=O(\log T)$ and an anytime $\widetilde O(\sqrt T)$ expected-regret guarantee for fixed inventory and period-class parameters. Fixed short blocks instead retain a potentially linear boundary term and are not an asymptotically optimal substitute.\looseness=-1\relax

The statistical result does not imply a practical planning runtime. There are up to $(A+1)^m$ physical states, and a direct belief tree has $d^\ell$ demand prefixes over a block of length $\ell$. Appendix~\ref{app:count_dp} bounds the number of sufficient-count states, but its dimension-dependent exponent is prohibitive at the benchmark scale. In particular, the 601-action, 10,000-period benchmark has not been run with this exact planner. The proposal check can use any scorer, so neither the regret theorem nor its numerical verification establishes a TabPFN-specific advantage.\looseness=-1\relax

\subsection{Finite budgets, failed checks, and sequence-prior robustness}\label{app:budgeted_certificate}
When a planning budget expires before the best order has been identified, valid action-value bounds still limit the profit the chosen order can forgo. This bound applies to any proposal network.

For each feasible order $a$, including those it has yet to examine, the planner bounds its value $Q_t^{\mathbb Q}(a)$ under the demand model for the current block. If the bounds $\underline Q_t(a)\leq Q_t^{\mathbb Q}(a)\leq\overline Q_t(a)$ hold simultaneously, the following quantity bounds the loss from executing $a_t$.
\begingroup
\begingroup
\begin{align}
 \chi_t=\min\!\left\{\mathcal R+\mathcal S,
 \max\!\left\{0,\max_a\overline Q_t(a)-\underline Q_t(a_t)\right\}\right\}.
 \label{eq:reported_computational_gap}
\end{align}
\endgroup
\endgroup
The cap uses the physical action-value span, rather than an empirical estimate. At each common next demand, the immediate-reward difference is at most $\mathcal R$ and the continuation difference is at most $\mathcal S$, so every true model action gap is at most $\mathcal R+\mathcal S$.

\begingroup
\begin{corollary}[Budgeted planning with an explicit failure charge]\label{cor:budgeted_planning}
Let the demand sequence model be
$\mathbb Q=w_0\mathbb Q_{\mathrm{safe}}+(1-w_0)\mathbb Q_{\mathrm{alt}}$,
where $0<w_0\leq1$, $\mathbb Q_{\mathrm{safe}}$ is the period mixture in Proposition~\ref{prop:period_learning}, and $\mathbb Q_{\mathrm{alt}}$ is any proper action-independent sequence law. Assume all the planner's action bounds at time $t$ hold simultaneously except on an event of conditional probability at most $\delta_t$. At a block endpoint,
\begin{align}
 R_T\leq {}&(\mathcal R+\mathcal S)
 \left[N_0+\sqrt{2T\{\mathcal C_T(H)+\log(1/w_0)\}}\right]
 +(K_T-1)\mathcal S\nonumber\\
 &+\sum_{t=N_0+1}^{T}\mathbb E[\chi_t]
 +(\mathcal R+\mathcal S)\sum_{t=N_0+1}^{T}\mathbb E[\delta_t].
 \label{eq:finite_budget_regret}
\end{align}
Here the reported gap is retained also at a timeout. Deterministic valid intervals have $\delta_t=0$. Inside a planned block, add at most one further $\mathcal S$ as in Appendix~\ref{app:anytime_planning}.
\end{corollary}
\endgroup
\begingroup
\begin{proof}
On the simultaneous-coverage event, the model action gap is no larger than $\chi_t$. On its complement it is no larger than $\mathcal R+\mathcal S$. Conditioning on the decision history therefore bounds its expectation by $\mathbb E[\chi_t]+(\mathcal R+\mathcal S)\mathbb E[\delta_t]$. Substitute this into the centered telescoping proof and the block comparison. Finally, the pointwise sequence inequality $\mathbb Q(z_{1:T})\geq w_0\mathbb Q_{\mathrm{safe}}(z_{1:T})$ increases the sequence log-loss bound by at most $\log(1/w_0)$. The KL chain rule and Pinsker's inequality then give Eq.~\eqref{eq:finite_budget_regret}.\looseness=-1\relax
\end{proof}
\endgroup

For estimated values with a valid uniform error bound $|\widetilde Q_t(a)-Q_t^{\mathbb Q}(a)|\leq \xi_t$, selecting an action within $\eta_t$ of the largest estimate gives a gap at most $\eta_t+2\xi_t$. This is useful only when $\xi_t$ is justified simultaneously over actions and over adaptive stopping. At a budget stop, the order with the largest lower bound minimizes the certified gap. The planner may also stop early and execute a proposal once its gap meets the tolerance.

Equation~\eqref{eq:finite_budget_regret} is an accounting result, not a claim that a fixed computing budget makes the computational terms small. A sublinear conclusion additionally requires sublinear cumulative gaps and failure charges, and a sublinear number of block boundaries. For fixed block length, the displayed boundary charge may be linear even when every within-block computation is exact.

\paragraph{Reducing prior mass without discarding the safe component.}
The uniform Dirichlet prior contributes $d$ pseudo-observations to each candidate residue. An alternative uses $\operatorname{Dirichlet}(1/d,\ldots,1/d)$, with total mass one. We compare these individually and their equal-weight \emph{sequence} mixture. In the last case, the candidate index is the pair consisting of period and prior type. Its posterior weight is updated by the likelihood of every observation, including hypothetical observations in the planning tree. The corollary applies with $w_0=1/2$ and an additional complexity of $\log2$. It does not assert that the low-mass prior always predicts better. Nor does it justify blending the two one-step forecasts with a fixed weight at every date: that operation defines a different sequence law and can accumulate a different complexity penalty.

\subsection{An exact two-period block calculation}\label{app:two_step_computation}
A small fixed block provides a tractable implementation for measuring proposal cost and action certificates, while retaining its boundary penalty. We give the two-period calculation explicitly so that a short-block experiment cannot be mistaken for solving the full-horizon Bellman problem.

For a next-demand distribution $q$, define, for total available stock $s$,
\begin{align}
 f_q(s)=(r+p)s-(r+p+h)\mathbb E_q[(s-Z)^+]+c_0.
\end{align}
At the last step, an inventory with oldest cohort $v_1$ and usable stock $I=\sum_{i=2}^m v_i$ has optimal value
\begin{align}
 V_q(\mathbf v)&=M_q(I)-ev_1,\nonumber\\
 M_q(I)&=\max\!\left\{f_q(I),\;cI-K+
 \max_{s\in\{I+1,\ldots,I+A\}}[f_q(s)-cs]\right\}.
 \label{eq:last_step_envelope}
\end{align}
The separate zero-order term is necessary when $K>0$. Two cumulative sums compute all expected excess-stock values, and a sliding maximum computes all positive-order terms in Eq.~\eqref{eq:last_step_envelope} in $O(d)$~arithmetic~operations~for~one~distribution.

For each possible first demand $z$, update the posterior to obtain $q_z$, the law of the second demand. Compute the envelope $M_{q_z}$ once, independently of the root order. If $\mathbf v'(a,z)=F(\mathbf v,a,z)$, then the first-step values are
\begin{align}
 Q^{(2)}(a)=\sum_{z=0}^{\bar d}\widehat\nu_t(z)
 \left[W(\mathbf v,a,z)+M_{q_z}\!\left(\sum_{i=2}^m v'_i(a,z)\right)-ev'_1(a,z)\right].
 \label{eq:two_step_exact}
\end{align}
For FIFO, $v'_1=(v_2-z)^+$, and for LIFO, $v'_1=\min\{v_2,(I+a-z)^+\}$, when $m\geq2$. These formulas and total residual stock determine the second-step envelope index without enumerating physical states.\looseness=-1\relax

With $C$ mixture components, constructing the conditional prediction matrix costs $O(Cd^2)$ by direct mixture arithmetic, the envelopes cost $O(d^2)$, and evaluating every root action costs $O(Ad)$. The conditional matrix and envelopes require $O(d^2)$ working storage, in addition to period counts. This polynomial calculation applies to a block of length two and need not \mbox{remain polynomial as the block grows.}

\paragraph{Certificates and the role of a proposal.}
Outward enclosures of the probabilities and arithmetic in Eqs.~\eqref{eq:last_step_envelope} to~\eqref{eq:two_step_exact} provide action intervals. Before evaluating a root action, its expected immediate adjusted reward is a lower bound, because future adjusted rewards are nonnegative. Adding the expected maximum last-step envelope over feasible usable stock, with expiration cost omitted, supplies an upper bound. Thus all root actions have bounds even before search. A proposal determines the order of refinement. The bounds and posterior are the same for every proposer. The solver checks its gap and otherwise refines or returns the actual budget-limited gap. The total decision time includes proposal inference, common envelope construction, and refinement. If common work dominates, or all root actions require refinement, a learned proposal may confer no speed advantage.

\subsection{A lower bound on the time exponent}\label{app:e2e_lower}
An elementary two-point argument shows that the square-root time dependence cannot generally be improved. Set $m=A=1$, $r=p=c=1$, and $K=h=e=0$, with fully observed independent Bernoulli demands of unknown mean $1/2+\theta\alpha$, where $\theta\in\{-1,1\}$ and $\alpha=1/(8\sqrt T)$. The informed optimal action is one under $\theta=1$ and zero under $\theta=-1$. A wrong action loses $2\alpha$ in expectation. All actions reveal the same demand sample.

For $\alpha\leq1/4$, the one-observation KL divergence between these two Bernoulli laws is at most $16\alpha^2$. Thus, before any decision $t\leq T$, the total variation between the two possible demand-history laws is at most $\sqrt{8T\alpha^2}<1/2$. A learner's state, actions, and private randomization provide no additional information beyond this history, so data processing gives the same bound for any randomized decision rule. Consequently,
\begin{align}
 \Pr_{+}(a_t=0)+\Pr_{-}(a_t=1)\geq\tfrac12,
 \qquad \max\{R_T^{+},R_T^{-}\}\geq\tfrac12\alpha T=\frac{\sqrt T}{16}.
\end{align}
This lower bound concerns the time exponent for the full-feedback model. It does not establish optimal dependence on lifetime, action range, costs, or period complexity, or any computational lower bound.\looseness=-1\relax

\subsection{Verification and limits of the result}\label{app:e2e_verification}
The accompanying deterministic script checks 28,404 transition, clipping, conservation, and flushing statements for shelf lives of one to three periods, FIFO/LIFO, and zero or positive setup costs. Twenty small models check the mixture likelihood bound, KL chain rule, optimal-value inequalities, action certificates, common-baseline cancellation, and the regret decomposition. Two use rational arithmetic for the Bellman identities. Bounded-support cases deliberately lack a demand large enough to clear every admissible stock. The largest floating-point telescoping residual is below $5\times10^{-14}$. In the known-demand batching counterexample, the checked planner orders $2,0,2,0,\ldots$ and earns 48 over eight periods, versus 32 for immediate maximization. The gain in this example comes from avoiding a future setup cost when demand is known.

These finite checks can reveal implementation and algebraic errors, but do not prove the general theorem. No checkpoint was trained or evaluated in these checks. The theory covers full-feedback lost sales with known dynamics, a true period in the candidate class, and exact or validly certified planning. Unbounded backlog, censored sales-only feedback, action-dependent demand, and unchecked approximate planning need additional analysis. The main numerical constants are conservative, so the asymptotic rate is not a tight certificate for the empirical 10,000-period profits.

\subsection{A sharper inventory span from stock conservation}\label{app:refined_span}
The earlier bound suffices for the regret rate but counts several sources of potential sales separately. Combining prefix sales with terminal stock gives a smaller constant and removes setup costs from the inventory-value span. Define
\begin{align}
 \mathcal G_\sharp&=(r+p)(m-1)A,\nonumber\\
 \mathcal L_\sharp&=(m-1)A(r+p-c)^+
       +\frac{hAm(m-1)}2+emA,\qquad
 \mathcal S_\sharp=\mathcal G_\sharp+\mathcal L_\sharp.
 \label{eq:refined_span_constants}
\end{align}
\begin{lemma}[Stock-conservation refinement]\label{lem:refined_span}
Under the physical assumptions of Lemma~\ref{lem:optimal_span}, for any action-independent future demand law and any remaining horizon,
\begin{align}
 -\mathcal L_\sharp\leq U_t(\mathbf v,z_{<t})-U_t(\mathbf0,z_{<t})\leq\mathcal G_\sharp.
 \label{eq:refined_stock_span}
\end{align}
The regret, finite-budget, and block-boundary bounds therefore all hold with $\mathcal S_\sharp$ in place of $\mathcal S$.
\end{lemma}
\begin{proof}
Write $w=r+p$. With at least one period remaining, the oldest initial cohort expires before the first sale. The common-order coupling in Appendix~\ref{app:optimal_span} therefore yields the stronger, state-dependent upper bound
\begin{align}
 U_t(\mathbf v,z_{<t})-U_t(\mathbf0,z_{<t})
 \leq w\sum_{i=2}^m v_i-ev_1\leq\mathcal G_\sharp.
 \label{eq:statewise_upper}
\end{align}
At zero remaining horizon both values are zero. In particular, the weaker upper bound $w\sum_i v_i$ applies also at that terminal horizon.

For the reverse comparison, let $k$ be the smaller of $m-1$ and the remaining horizon. Starting from $\mathbf v$, order zero for $k$ periods. If a continuation remains, every surviving initial unit is now in the oldest cohort and expires before the next sale. From that point the value equals the empty-state value minus the cost of this last expiration. Total holding charges on all initial units are at most $h\sum_i(i-1)v_i$. All expiration charges, including that possible continuation correction, are at most $e\sum_i v_i$. Ignoring nonnegative sales revenues gives a feasible value at least the common expected empty-state continuation, plus the $kc_0$ reward offsets, minus these two charges.

Compare this policy with an optimal policy starting empty. Over the same prefix, denote its total orders, sales, and expirations by $O,Y,E$, and its terminal stock by $\mathbf u$. Conservation gives
\begin{align}
 Y+\sum_i u_i+E=O,\qquad O\leq kA.
\end{align}
Its continuation advantage over empty stock is at most $w\sum_i u_i$. Combining that advantage with its prefix adjusted rewards, and subtracting the common $kc_0$ offsets, gives at most
\begin{align}
 wY-cO+w\sum_i u_i\leq (w-c)O\leq kA(w-c)^+.
\end{align}
Omitted setup, holding, and expiration charges are nonnegative. Both policies see the same exogenous-history distribution at the comparison time, so their empty-state continuation expectations cancel. Hence
\begin{align}
 U_t(\mathbf0,z_{<t})-U_t(\mathbf v,z_{<t})
 \leq (m-1)A(w-c)^++h\sum_i(i-1)v_i+e\sum_i v_i
 \leq\mathcal L_\sharp.
\end{align}
When $m=1$, the prefix has length zero and the comparison is just the first expiration charge. When the horizon ends during the prefix, both terminal values are zero and the same bound holds. The centered forecasting integrand consequently has width at most $\mathcal R+\mathcal S_\sharp$, and the other uses of the value span in the proofs above are unchanged.
\end{proof}

For the benchmark's $m=3$, $A=600$, and costs, $\mathcal G_\sharp=30{,}000$, $\mathcal L_\sharp=35{,}400$, and $\mathcal S_\sharp=65{,}400$, for both $K=0$ and $K=20$. Even with these smaller constants, the bound is too large to certify a useful numerical profit at 10,000 periods. A fixed two-period block still contributes a potentially linear boundary term. The accompanying exact checks cover 2,592 finite models and 22,896 initial-state comparisons, including correlated demand, no demand capable of clearing every admissible stock, setup cost 1,000, and unit ordering cost exceeding $r+p$. Such checks support implementation consistency and do not substitute for the proof.

\subsection{Exact dynamic programming over period-count states}\label{app:count_dp}
The raw history tree is not the only exact representation. Replacing histories by sufficient counts is standard in Bayes-adaptive planning \citep{guez2012efficient}. For our specified Dirichlet period models, retain the physical inventory, the number $s$ of observed demands, and \emph{all} counts $N_{h,j,z}$ for $1\leq h\leq H_{\max}$. Counts for the two prior concentrations are shared. The integrated likelihood of each candidate, its posterior weight, and its future predictive law are functions of these counts. Thus two histories with the same count collection have identical model action values at the same physical state. The clock supplies the current residue for every candidate, and each hypothetical observation increments the appropriate cell of every period's count table. The same statement need not hold for an arbitrary alternative sequence law in Corollary~\ref{cor:budgeted_planning}.

Let $n_{h,j}(s)$ be the deterministic number of visits to residue $j$ in the first $s$ dates, and put
\begin{align}
 B_s=\prod_{h=1}^{H_{\max}}\prod_{j=1}^{h}
       \binom{n_{h,j}(s)+d-1}{d-1},\qquad
 M=(d-1)\frac{H_{\max}(H_{\max}+1)}2.
 \label{eq:count_state_bound}
\end{align}
For each residue, its count vector is a composition of $n_{h,j}(s)$ into $d$ nonnegative parts. Multiplying these numbers over residues bounds the possible count collections, even though collections for overlapping candidate periods are not independent and some combinations are unreachable. There are at most $(A+1)^m B_s$ joint inventory and count states at date $s$. Backward induction, or memoized recursion that merges identical keys, therefore requires at most
\begin{align}
 (A+1)^m\sum_{s=0}^{T-1}B_s
 \leq T(A+1)^m(T+d)^M
 \label{eq:count_state_complexity}
\end{align}
nonterminal state backups. A backup examines each of the $A+1$ orders under each of the $d$ demand outcomes. The count tables give their predictive probabilities. With rational priors and costs, each \mbox{operation can use exact rational arithmetic}.

Equation~\eqref{eq:count_state_complexity} is a count of backups, not a bound treating arbitrary-precision arithmetic as free. This backup count is polynomial in $T$ when the inventory and period-class parameters are fixed. The count can be prohibitive when they grow. In particular, $m=3$, $A=600$, and $H_{\max}=10$ give $M=99{,}000$. Count merging can make small full-horizon instances feasible while leaving the large benchmark out of reach. It introduces no truncation penalty: when the recursion terminates at the experiment's actual horizon, the resulting checked policy is covered by the full-horizon theorem. The fast two-period calculation in Appendix~\ref{app:two_step_computation} and this full-horizon \mbox{calculation must therefore be reported separately.}

\subsection{Why physical lifetime matters}\label{app:lifetime_mechanism}
A simple example shows why exogeneity alone does not give a horizon-uniform inventory-value span. Take zero demand, holding cost $h>0$, nonnegative ordering costs, no active disposal, and zero terminal value. In a non-perishable system, ordering zero is optimal, and one additional initial unit gives
\begingroup
\begin{align}
 V_L^{\infty}(1)-V_L^{\infty}(0)=-hL,\label{eq:no_lifetime_example}
\end{align}
\endgroup
where $V_L^{\infty}(x)$ is the optimal value starting with $x$ nonperishable units and $L$ periods remaining. Even this zero-demand example rules out a bound independent of $L$ over the whole demand class.

For the same example with lifetime $m$ and expiration cost $e\geq0$, let $\mathbf e_m$ be the stock vector with a single unit in the youngest cohort. With expiration at the start of each period, its optimal value satisfies
\begingroup
\begin{align}
 V_L^m(\mathbf e_m)-V_L^m(\mathbf0)
 =-h\min\{L,m-1\}-e\mathbf1\{L\geq m\}.\label{eq:lifetime_example}
\end{align}
\endgroup
The unit incurs holding cost for at most $m-1$ periods and expires at the start of the $m$th. All new orders have nonpositive value, proving both identities, including $L=0$ and $m=1$.

In the general inventory bound, expiration limits how long initial stock can remain, and common orders bound the additional sales it can generate. Earlier demand observations still affect forecasts after that stock leaves the system. Appendix~\ref{app:common_cancellation} removes their common forecast residual by evaluating both policies at empty stock after the same history $Z_{\leq t}=(Z_1,\ldots,Z_t)$. Stock conservation also makes the refined span $\mathcal S_\sharp$ independent of the fixed fee $K$, which still enters the regret bound through the reward range $\mathcal R$ (Appendix~\ref{app:refined_span}).

\subsection{Relation to inventory learning and exogenous-MDPs}\label{app:theory_comparison}
For nondiscarding lost-sales inventory, \citet{gong2024bandits} establish $\widetilde O(\sqrt T)$ regret when the cycle length is known (Assumption~3). Remark~2 also treats unknown length under a known upper bound by adapting Meta-HQL. Our planner averages forecasts across candidate periods under the same type of upper bound. The additional inventory argument uses expiration to bound the value of initial stock by age, even when no single demand realization can empty every feasible stock.

\citet{chen2023learningorder} treat censored demand and uncertain supply with positive lead time. Their coupling evaluates constant-order policies near steady state, and their dynamic-optimum comparison additionally uses the near-optimality of constant ordering at sufficiently long lead times. Here, full demand feedback and known transitions permit a pathwise common-order comparison. The resulting bound concerns finite-horizon optimal values over all feasible policies, rather than steady-state values within a constant-order family. The common empty-stock baseline then removes the exogenous-history term in the prediction-to-control comparison. Our result assumes access to a planning oracle under the information model specified above.

Table~\ref{tab:theory_comparison} positions the guarantee against \citet{wan2026exogenous}. Their observed-input rate is $\widetilde O(L\sqrt{qN})$ over $N$ episodes of length $L$, with effective dimension $q$. Our $T$ denotes a single continuing horizon and $H$ a demand period. The rates should therefore not be compared by matching symbol \mbox{names or suppressing the inventory constants.}

\begin{table}[htbp]
\centering\small
\caption{Assumptions and regret guarantees for models with exogenous inputs and for perishable inventory with cyclic demand.}
\label{tab:theory_comparison}
\begin{tabular}{p{0.20\linewidth}p{0.34\linewidth}p{0.34\linewidth}}
\toprule
Aspect & Exo-MDP analysis & Present inventory result\\
\midrule
Horizon & Repeated finite episodes & One continuing trajectory\\
External inputs & Principally i.i.d., observed or latent & Observed independent cyclic demands with unknown period in a known finite class\\
Structure & Known reward and transition maps & Known perishable dynamics and costs\\
Error transfer & Episode-dependent analysis & Horizon-independent inventory value span and cancellation of shared demand history\\
Computation & Exact optimization of the estimated episodic model & Full-horizon Bellman values or valid gap bounds, with scalability unresolved\\
\bottomrule
\end{tabular}
\end{table}

\subsection{A direct-scoring consequence of the value bound}\label{app:direct_bridge}
This consequence concerns the implemented top-$B$ AC policy in the lost-sales setting of Section~\ref{sec:thm}. Condition on the pre-action history, true phase, and predictor randomness. Write $f_t(a)=\widehat\mu_t(a)$ for its finite profit score and $\mu_t(a)$ for the true conditional expected immediate profit at its current inventory. Define
\begingroup
\begin{align}
 \delta_t(a)&=f_t(a)-\mu_t(a), &
 \Gamma_t&=\max_a\delta_t(a)-\min_a\delta_t(a), &
 \lambda_t&=\tau_t(s_t+\epsilon).
\end{align}
\endgroup
AC draws an order from the retained set with probabilities $p_t(a)$ in Eq.~\eqref{eq:p_t}. This set contains a score maximizer, and its size bounds the sampling entropy by $\log B$. Define
\begingroup
\begin{align}
 L_t&=\max_a\mu_t(a)-\sum_a p_t(a)\mu_t(a),\nonumber\\
 C_t^\star(a)&=\mathbb E[V_{t+1}^\star(\mathbf v_t)\mid\text{history},a], &
 \Omega_t&=\max_a C_t^\star(a)-\min_a C_t^\star(a).
\end{align}
\endgroup
Here $V^\star$ uses the true laws and phase and the same zero terminal value as the dynamic oracle. Phase is used only to define the analytical target, not given to AC. In particular, $\Gamma_t$ includes any error due to its lack of phase information.\looseness=-1\relax
\begingroup
\begin{proposition}[Direct-scoring decomposition]\label{prop:direct_bridge}
For $T\geq N_0$, where $N_0$ is the number of warm-up decisions,
\begin{align}
 J_T(\pi^\star)-J_T(\pi^{\mathrm{AC}})
 \leq N_0(\mathcal R+\mathcal S)
 +\sum_{t=N_0+1}^T\mathbb E\!\left[
 \Gamma_t+\lambda_t\log B+\Omega_t\right],
 \qquad 0\leq\Omega_t\leq\mathcal S.
 \label{eq:direct_bridge}
\end{align}
For a greedy rule, the sampling term is zero. For $T<N_0$, use $T(\mathcal R+\mathcal S)$.
\end{proposition}
\endgroup
\begingroup
\begin{proof}
On the retained set, $p_t(a)\propto\exp(f_t(a)/\lambda_t)$. Writing $\mathsf H(p_t)$ for the Shannon entropy of the sampling distribution gives
$\max_a f_t(a)-\sum_a p_t(a)f_t(a)\leq\lambda_t\mathsf H(p_t)\leq\lambda_t\log B$.
For $a^\mu\in\arg\max_a\mu_t(a)$,
\begin{align}
 L_t&=f_t(a^\mu)-\sum_a p_t(a)f_t(a)
       +\sum_a p_t(a)\delta_t(a)-\delta_t(a^\mu)
 \leq\lambda_t\log B+\Gamma_t.
\end{align}
The optimal action value is $Q_t^\star(a)=\mu_t(a)+C_t^\star(a)$. Hence
$\max_a Q_t^\star(a)-\sum_a p_t(a)Q_t^\star(a)\leq L_t+\Omega_t$.
At a common next demand, different orders lead to feasible age states with the same future demand history. Lemma~\ref{lem:optimal_span} bounds their optimal adjusted-value difference by $\mathcal S$. The action-independent reward adjustment changes neither this difference nor a Bellman action gap, so averaging over the common demand gives $\Omega_t\leq\mathcal S$. Telescoping optimal values along AC's actual trajectory yields the sum of its expected Bellman gaps. Each warm-up gap is at most $\mathcal R+\mathcal S$, proving the result.\looseness=-1\relax
\end{proof}
\endgroup
The inventory value bound controls the continuation term on the states AC visits. The proposition leaves $\Gamma_t$ as an error in profit scores on those states, and fixed-query measurements give no uniform bound on that error. Theorem~\ref{thm:end_to_end} instead controls the error in a demand model and checks the proposed order against its full-horizon action values.
\subsection{A conditional rate for direct action scoring}\label{app:conditional_ac}
The value bound can separate the loss of an imperfect scorer from the loss of an exact myopic decision. Use the conditional history and lost-sales assumptions of Appendix~\ref{app:direct_bridge}. At each post-initialization query, suppose $\mu_t$ has a unique maximizing action $a_t^\mu$, with immediate-action gap $\Delta_t\geq\delta>0$. Define
\begingroup
\begin{align}
 \Delta_t&=\min_{a\ne a_t^\mu}\{\mu_t(a_t^\mu)-\mu_t(a)\}, &
 \mathcal M_t&=\max_a Q_t^\star(a)-Q_t^\star(a_t^\mu).
\end{align}
\endgroup
Here $\mathcal M_t$ is the Bellman loss of the exact myopic action at AC's visited state, evaluated under the true laws. It need not vanish when profit prediction is exact. A singleton action set has zero Bellman loss and can be omitted from the sums.

\begingroup
\begin{corollary}[Gap-refined direct-scoring bound]\label{cor:conditional_ac}
For direct AC and $T\geq N_0$,
\begingroup
\begin{align}
 J_T(\pi^\star)-J_T(\pi^{\mathrm{AC}})
 \leq N_0(\mathcal R+\mathcal S)+\sum_{t=N_0+1}^{T}\mathbb E \mathcal M_t
 +\left(1+\frac{\mathcal S}{\delta}\right)
 \sum_{t=N_0+1}^{T}\mathbb E[\Gamma_t+\lambda_t\log B].
 \label{eq:conditional_ac}
\end{align}
\endgroup
Thus dynamic regret is sublinear if the expected sums of $\mathcal M_t$, $\Gamma_t$, and the sampling upper bound $\lambda_t\log B$ each grow sublinearly.
\end{corollary}
\begin{proof}
Write $L_t=\mu_t(a_t^\mu)-\sum_a p_t(a)\mu_t(a)$. The gap gives
$1-p_t(a_t^\mu)\leq L_t/\Delta_t$. Since the continuation range is at most $\mathcal S$,
\begin{align}
 \max_a Q_t^\star(a)-\sum_a p_t(a)Q_t^\star(a)
 &=\mathcal M_t+L_t+C_t^\star(a_t^\mu)-\sum_a p_t(a)C_t^\star(a)\nonumber\\
 &\leq \mathcal M_t+(1+\mathcal S/\Delta_t)L_t.
\end{align}
Substitute $L_t\leq\Gamma_t+\lambda_t\log B$ and telescope as in Proposition~\ref{prop:direct_bridge}, including its warm-up bound.
\end{proof}
\endgroup

For the default sampler, $B=10$, $\tau_t\geq 0.1$, and $\epsilon=10^{-6}$ (Eq.~\eqref{eq:temperature}). Since the score standard deviation $s_t$ is nonnegative, the effective temperature $\lambda_t=\tau_t(s_t+\epsilon)$ is at least $10^{-7}$. After the $N_0$ warm-up orders the cumulative entropy bound on sampling loss therefore satisfies
\begingroup
\[
 \sum_{t=N_0+1}^{T}\mathbb E[\lambda_t\log B]\;\geq\;(T-N_0)\,10^{-7}\log 10.
\]
\endgroup
Consequently, Eq.~\eqref{eq:conditional_ac} cannot certify sublinear regret for this sampler. The inequality constrains an upper bound used in the proof and leaves the growth of actual regret undetermined. Greedy selection incurs zero sampling loss, and a sampler with a sufficiently decaying effective temperature can also meet the sampling condition. Both routes still require the stated margin and control~of~the~other~two~terms.
 
For example, suppose $\mathbb E\Gamma_t\leq C_1t^{1/2-\alpha}\sqrt{\log(|\mathcal A|t)}+C_2t^{-\beta}$ and $\mathbb E\lambda_t\leq C_3/t$ for constants $C_1,C_2,C_3\geq0$, $1/2<\alpha\leq1$, and $0<\beta<1$. The score and sampling terms then contribute
\begingroup
\begin{align}
 O\!\left((1+\mathcal S/\delta)
 [T^{3/2-\alpha}\sqrt{\log(|\mathcal A|T)}+T^{1-\beta}+\log T]\right).
\end{align}
\endgroup
Finite shelf life makes the amplification factor $1+\mathcal S/\delta$ independent of the remaining horizon. The experiments leave the uniform margin, the asymptotic score-error rate, and the cumulative myopic-loss condition unverified. With tied immediate optima, Proposition~\ref{prop:direct_bridge} still applies.

\paragraph{Why the myopic term is necessary.}
Consider FIFO lost sales with lifetime 2, orders $0,1,2$, deterministic cyclic demand $(1,1,0)$, revenue 10, setup cost 3, holding cost 1, shortage penalty 15, and zero unit-order and expiration costs. Starting empty, immediate greedy orders $(1,1,0)$ earn 14 per cycle, while dynamic orders $(2,0,0)$ earn 16. The first order sacrifices one unit of immediate profit to avoid the next setup cost. For $T=3k$ and zero terminal value, the optimal policy earns $16k$ and the myopic policy earns $14k$. Thus the myopic policy has regret $2k$ even with exact immediate scores.
\subsection{A checkable sufficient condition for direct AC}\label{app:ac_certificate}
Corollary~\ref{cor:conditional_ac} retains the Bellman loss of an exact myopic action. The following alternative avoids this unknown optimal-value term. It is a sufficient certificate for the unchanged AC policy, not a claim that the checkpoint passes it. Work under the lost-sales assumptions of Appendix~\ref{app:direct_bridge}, conditional on the pre-order history and true phase. Before the final day, define the probability that two orders leave different inventories by
\begingroup
\begin{align}
 \rho_t(a,b)&=\Pr\{F(\mathbf v_{t-1},a,Z_t)\ne F(\mathbf v_{t-1},b,Z_t)\mid\text{history}\},
\end{align}
\endgroup
where $F$ is the known inventory transition. For distinct orders, put $I_t=\sum_{j=2}^m v_{t-1,j}$, the stock surviving the current expiration step. Before the terminal decision, conservation of total stock gives the explicit formula $\rho_t(a,b)=\Pr\{Z_t<I_t+\max(a,b)\mid\text{history}\}$: the remaining totals $(I_t+a-Z_t)^+$ and $(I_t+b-Z_t)^+$ coincide only when both are zero. This reasoning applies to both issuance rules. On the final day, set $\rho_T(a,b)=0$ for every pair because the continuation value is zero. Let $\eta_t\geq\Gamma_t$ bound the score-error span, and let $\bar\rho_t(a,b)\geq\rho_t(a,b)$. For a singleton action set put $\mathcal B_t(a)=0$. Otherwise define
\begingroup
\begin{align}
 \mathcal B_t(a)=\left[\max_{b\ne a}\{f_t(b)-f_t(a)+\eta_t+\mathcal S\bar\rho_t(a,b)\}\right]_+.
\end{align}
\begin{proposition}[Actionwise certificate]\label{prop:ac_certificate}
For each current action $a$, its true Bellman loss is at most $\mathcal B_t(a)$. Consequently,
\begingroup
\begin{align}
 J_T(\pi^\star)-J_T(\pi^{\mathrm{AC}})
 \leq N_0(\mathcal R+\mathcal S)
 +\sum_{t=N_0+1}^{T}\mathbb E\sum_a p_t(a)\min\{\mathcal B_t(a),\mathcal R+\mathcal S\}.
\end{align}
\endgroup
\end{proposition}
\begin{proof}
Couple the two actions using the same demand. Their future demand histories agree. When their next inventory states agree, their optimal continuation values agree. Otherwise Lemma~\ref{lem:optimal_span} bounds the absolute difference by $\mathcal S$. Thus $|C_t^\star(b)-C_t^\star(a)|\leq\mathcal S\rho_t(a,b)$. Moreover,
$\mu_t(b)-\mu_t(a)\leq f_t(b)-f_t(a)+\Gamma_t$.
Add these inequalities and maximize over $b$, retaining zero for $b=a$. The uniform Bellman-gap bound is $\mathcal R+\mathcal S$. Average over AC's actual sampling distribution and telescope as in Proposition~\ref{prop:direct_bridge}.\looseness=-1\relax
\end{proof}
\endgroup
In particular, a greedy action is dynamically optimal at a query if its score margin over every competitor exceeds $\eta_t+\mathcal S\bar\rho_t(a,b)$. For the sampled AC, every action with positive sampling mass must be included in the certificate. If the cumulative bound is at most $T\varepsilon$, its expected mean profit is within $\varepsilon$ of the dynamic optimum. If it is $o(T)$, dynamic regret is sublinear. These are explicit sufficient conditions involving scores, one-step rewards, and inventory \mbox{transitions, without requiring a full-horizon optimal value.}

\paragraph{Obtaining valid local inputs.}
In a known-law simulator, evaluate a fixed query on $n$ fresh independent draws from its true conditional demand law. Use the bounded adjusted reward $W(a,Z)\in[0,\mathcal R]$ from Section~\ref{sec:thm}. Its action-independent shift preserves score-error span. Let $\widehat\mu_t^W(a)$ be the sample mean of the adjusted reward and $\widehat\rho_t(a,b)$ the fraction of draws that leave different next inventories (set it to zero on the final day). For $M=|\mathcal A|>1$ feasible orders and failure probability $0<\alpha_t<1$, Hoeffding bounds give
\begingroup
\begingroup
\begin{align}
 \beta_{W,t}&=\mathcal R\sqrt{\frac{\log(4M/\alpha_t)}{2n}}, &
 \beta_{\rho,t}&=\sqrt{\frac{\log(2M/\alpha_t)}{2n}},\nonumber\\
 \eta_t&=\operatorname{span}_a\{f_t(a)-\widehat\mu_t^W(a)\}+2\beta_{W,t}, &
 \bar\rho_t(a,b)&=\min\{1,\widehat\rho_t(a,b)+\beta_{\rho,t}\}.
\end{align}
\endgroup
\endgroup
There are at most $M$ distinct tail thresholds $I_t+\max(a,b)$, so the tail bound does not require independent simulation for every action pair. The $n$ demand draws within a query must be independent. The same draws can be reused across actions. Conditional on the query, these inputs are jointly valid with probability at least $1-\alpha_t$. With these randomized inputs, add $(\mathcal R+\mathcal S)\sum_t\alpha_t$ to the expected regret bound. This is an offline evaluation certificate: the oracle demand draws and phase are not inputs to AC. Fixed sales sequences alone do not provide such true-law draws, and the existing score-cache inequalities do not establish that this full certificate is small.

\paragraph{Why no unconditional rate is claimed.}
The positive temperature floor in the main perishable implementation can itself prevent universal sublinear regret. Take lifetime 1, zero demand, unit ordering cost 1, all other costs zero, and actions $0,\ldots,9$. Perfect scores are $f(a)=-a$, and ordering zero is dynamically optimal. Under top-10 sampling with a fixed standardized temperature $\tau_{\min}>0$, the score standard deviation is $s=\sqrt{99/12}$. Define $q=\exp\{-1/[\tau_{\min}(s+10^{-6})]\}$. Each decision has expected regret
\begingroup
\begingroup
\begin{align}
 \ell(\tau_{\min})=\frac{\sum_{a=0}^{9}a q^a}{\sum_{a=0}^{9}q^a}>0.
\end{align}
\endgroup
\endgroup
After the floor becomes active, regret grows as $\ell(\tau_{\min})T+O(1)$. At $\tau_{\min}=0.1$, the coefficient is approximately 0.0317. The construction gives a worst-case example for the sampling rule. The eight benchmark regimes do not establish an asymptotic rate for the checkpoint. Separately, the setup-cost example in Appendix~\ref{app:conditional_ac} shows why exact greedy immediate scores \mbox{need not be dynamically optimal either.}
\par
\section{Inventory Dynamics and Experimental Protocols}\label{appendix:sec:system_details}
\subsection{Event sequence and accounting}
At the end of each day, the simulator records the amounts remaining in the $m$ age groups from oldest to youngest. At the start of day $t$, the oldest group expires ($e_t=v_{t-1,1}$) and order $a_t$ arrives. The stock available for sale, $\mathbf w_t$, and the total demand to serve, $d_t^{\mathrm{req}}$, are given below, where $D_t$ is new demand and $b_{t-1}$ is the backlog carried into the day (zero under lost sales).
\begingroup
\begin{align}
 \mathbf w_t=(v_{t-1,2},\ldots,v_{t-1,m},a_t),\qquad
 d_t^{\mathrm{req}}=D_t+b_{t-1}. \label{eq:dynamics}
\end{align}
\endgroup
The retailer fills this demand from the oldest stock first under FIFO and from the youngest first under LIFO. If $z_{t,i}$ units are sold from age group $i$, its remaining stock $v_{t,i}$, total sales $y_t$ and unmet demand $u_t$ satisfy
\begin{align}
 v_{t,i}=w_{t,i}-z_{t,i},\qquad
 y_t=\sum_i z_{t,i},\qquad
 u_t=d_t^{\mathrm{req}}-y_t.
\end{align}
Unmet demand becomes the next backlog ($b_t=u_t$) under backlogging and is lost under lost sales ($b_t=0$). Every unit left after sales incurs a holding cost that day, including units due to expire the next morning. The resulting costs, revenue and profit are
\begingroup
\begin{align}
 c_t^o=K\mathbf1\{a_t>0\}+ca_t,\quad
 c_t^h=h\sum_i v_{t,i},\quad c_t^u=pu_t,\quad c_t^e=e\,e_t,\nonumber\\
 C_t=c_t^o+c_t^h+c_t^u+c_t^e,\qquad R_t=ry_t,\qquad P_t=R_t-C_t.
\end{align}
\endgroup
The initial state is empty, and no terminal salvage value is added. Charging expiration at the end of the period would assign the expense to a different order. Each context row uses the profit $P_t$ \mbox{recorded under the event sequence above.}

\subsection{Feature layout and policy configuration}\label{app:implementation}
Table~\ref{tab:implementation} specifies the default policy. Each context row pairs the previous observation and the executed order with its realized profit. At the start of the fifth period, the observations from periods one through four produce the rows $(\mathbf h_1,a_2,P_2)$, $(\mathbf h_2,a_3,P_3)$, and $(\mathbf h_3,a_4,P_4)$.

\begin{table}[htbp]
\centering\small
\caption{Default settings for the predictor and the ordering policy.}
\label{tab:implementation}
\begin{tabular}{ll}
\toprule
Setting & Value / convention\\
\midrule
Order review interval & One period\\
Warm-up decisions & Four, rounded $\operatorname{Unif}[200,400]$ orders\\
Top-$B$ size & 10\\
Policy temperature & $\max\{0.1,2/(1+0.1j)\}$, $j$ starts at zero\\
Standardization stabilizer & $10^{-6}$\\
TabPFN ensemble count & One estimator\\
TabPFN internal softmax temperature & 0.5 (distinct from policy temperature)\\
Pretraining-limit override & Enabled\\
Default context & All completed transition rows, one-period feature lookback\\
Short-lifetime feature vector & Eq.~\eqref{eq:features} (15 query columns for $m=3$)\\
Long-lifetime branch ($m>5$) & Total stock in place of age vector, without expiration fields\\
\bottomrule
\end{tabular}
\end{table}

For $m>5$, the stored observation is $(a_t,c_t^o,\|\mathbf v_t\|_1,c_t^h,b_t,c_t^u,y_t,C_t,R_t,P_t)$, giving 11 columns once the candidate order is included. At $m=3$, the age-removal experiment drops the three age-specific stock quantities (columns 2 to 4, indexed from zero) from both the history and the query. The remaining features can still carry indirect information about age. Under lost sales the backlog entry is always zero, while the shortage charge $c_t^u$ reveals $c_t^u/p$ units of unmet demand.

The controlled scripts disable persistent policy caching and start every run with an empty history. The eight-regime benchmark averages profit over all 10,000 periods, including initialization.

\subsection{Classical and phase-specific references}
Base-stock policies order toward a target inventory position. The $(s,S)$ policies order toward $S$ when the position falls below $s$. The position includes carried backlog when applicable. Cyclic policies use a separate target or threshold pair for each supplied phase. In the benchmark, parameters are selected using the realized demand sequence, so these policies are hindsight references. A large mean profit for such a policy neither proves its global optimality in the perishable model nor bounds the value of all feasible policies. Finite lifetime, age-dependent issuance, and bounded orders prevent importing non-perishable structural optimality claims without a separate argument.

\subsection{Costs, demand, and horizons}\label{appendix:appendix_env}
Table~\ref{appendix:cost_parameters} lists the cost parameters for the benchmark. Each setting uses ten runs of $T=10{,}000$ days, with a shelf life of $m=3$ days, a demand period of $H=10$ days and order quantities in $\mathcal A=\{0,1,\ldots,600\}$. Appendix~\ref{app:new_protocol} describes the controlled evaluations.

\begin{table}[htbp]
\centering\small
\caption{Simulation costs and sales revenue in a common monetary unit.}
\label{appendix:cost_parameters}
\begin{tabular}{lcl}
\toprule
Parameter & Symbol & Value\\
\midrule
Unit sale price & $r$ & 10\\
Setup cost & $K$ & 0 or 20\\
Unit ordering cost & $c$ & 3\\
Unit holding cost & $h$ & 1\\
Penalty per unit of unmet demand & $p$ & 15 (LS), 3 (BL)\\
Unit expiration cost & $e$ & 4\\
\bottomrule
\end{tabular}
\end{table}

\begin{table}[htbp]
\centering\small
\caption{Demand distributions in cycle order. Continuous draws are clipped at zero and rounded to the nearest integer, with no upper cap.}
\label{appendix: parameters cycle demand}
\begin{tabular}{rll}
\toprule
Phase & Family & Parameters\\
\midrule
1 & Gaussian & Mean 125, standard deviation 15\\
2 & Uniform & Lower 20, upper 50\\
3 & Scaled Beta & Shape parameters 8 and 2, scale 180\\
4 & Gamma & Shape 2, scale 20\\
5 & Lognormal & Log-mean 5.0, log-standard deviation 0.3\\
6 & Poisson & Rate 50\\
7 & Exponential & Scale 140\\
8 & Negative binomial & 20 successes, success probability 0.4\\
9 & Weibull & Shape 2, scale 170\\
10 & Pareto & Shape 3, minimum 30\\
\bottomrule
\end{tabular}
\end{table}

Several demand laws have unbounded support. The exact lost-sales reduction in Appendix~\ref{app:bounded_reduction} removes the policy-independent demand-tail term without capping observed demand. The theorem covers lost sales. For paired comparisons, we compute one difference per independent run and use a Student-$t$ interval. Appendix~\ref{app:full_benchmark} gives the marginal intervals for the eight-regime benchmark.

\begin{algorithm}[t]
\caption{Decision-TabPFN with completed-transition feedback}
\label{alg:decision_tabpfn}
\begin{algorithmic}[1]
\REQUIRE Frozen regressor $q_\theta$, action set $\mathcal A$, horizon $T$, warm-up $N_0$, top-$B$ size, temperature parameters
\STATE Initialize $\mathcal D\gets\emptyset$ and $j\gets0$
\FOR{$t=1$ to $T$}
\IF{$t\leq N_0$}
\STATE Draw a warm-up order $a_t$ from the specified initialization distribution
\ELSE
\STATE Batch-score $\{\operatorname{Cat}(\mathbf h_{t-1},a):a\in\mathcal A\}$ using $q_\theta(\cdot\mid\mathcal D)$
\STATE Retain the top-$B$ scores and compute $p_t$ by Eqs.~\eqref{eq:p_t} and~\eqref{eq:temperature}
\STATE Draw $a_t\sim p_t$ and increment $j$
\ENDIF
\STATE Execute $a_t$ and observe completed-period feedback $\mathbf h_t$
\IF{$t\geq2$}
\STATE $\mathcal D\gets\mathcal D\cup\{(\operatorname{Cat}(\mathbf h_{t-1},a_t),P_t)\}$
\ENDIF
\ENDFOR
\end{algorithmic}
\end{algorithm}

\subsection{Broader impacts}\label{appendix:impacts}
Improved ordering can reduce waste and shortages, but a profit objective reflects the specified cost coefficients rather than all social costs of availability and disposal. The present experiments do not establish deployment safety, robustness to supply disruptions, or benefits for a specific retail or healthcare operation. Those uses require domain-specific validation and appropriate operational constraints.\looseness=-1\relax
\begingroup
\section{Evaluation Protocol}\label{app:new_protocol}
In each of the eight benchmark settings, the policies face the same ten independent demand paths, each lasting 10,000 days. We compare their daily mean profits within each run and use the ten paired differences to estimate the mean difference and its pointwise 95\% Student-$t$ interval. We apply the Holm adjustment to two-sided $p$-values within each family of tests. On observed sales traces, the unit of pairing is the store.

For a product with a three-day shelf life, the completed operating record has 14 entries. AC appends the candidate quantity to the preceding record to form a 15-entry state and action query. The history pairs each executed order and its preceding operating record with the realized profit on that day. Sales alone can understate demand after a stockout. A forecaster can recover new demand after the day ends by adding unmet demand to sales and subtracting outstanding backlog carried into that day. In symbols, $D_t=y_t+c_t^u/p-b_{t-1}$, where $y_t$ is sales, $c_t^u$ the shortage charge, $p>0$ its unit rate, and $b_{t-1}=0$ under lost sales. Forecasts and scores use only \mbox{information available before the current demand arrives.}

\paragraph{Forecasting for a safety-stock rule.}
The frozen TabPFN predicts mean demand. The safety-stock rule multiplies the standard deviation of up to 200 past forecast errors by a fixed coefficient $k$. The buffer is zero until ten errors are available. The policy adds outstanding backlog to the forecast and buffer, deducts all inventory that survives morning expiration, rounds the result and clips the order to the feasible range from 0 to 600 units.

\paragraph{Common inventory queries.}
On each 10,000-day trajectory we select 100 inventory states from ten prespecified time windows. For each state we evaluate all 601 orders using 2,048 common demand draws from the true distribution for that day. The policy does not receive this distribution. Loss is the difference between the highest estimated one-day profit and the estimated profit of the selected order. We average across queries within each source and run before comparing predictors.

\paragraph{Exact dynamic comparisons.}
The finite-state experiments vary shelf life (two or three days), issuance (FIFO or LIFO), and the fixed fee (0 or 20) under lost sales. The feasible orders are the integers from 0 to 8. Demand alternates between the following probability vectors on the support $\{0,1,\ldots,6\}$, given by
\[
 (0.20,0.40,0.25,0.10,0.05,0,0),\qquad
 (0,0,0.05,0.10,0.25,0.30,0.30).
\]
Backward induction computes an optimal order at every residual inventory vector for each of the 10,000 days, with zero terminal value. The one-day oracle maximizes expected immediate profit under the same demand law. Both oracles know the phase and act from the first day. AC receives no phase labels and starts with four random orders. Each policy faces the same ten demand paths \mbox{and generates its own inventory trajectory.}
\par\endgroup
\begingroup
\section{Safety Stock and Exact Policy Comparisons}\label{app:new_results}
\subsection{How much safety stock should a forecaster add?}\label{app:new_validation}
In ten 1,000-day simulations with lost sales, FIFO and no fixed fee, AC and safety-stock FO earned 376.7 and 365.1 per day over the final 900 days, respectively ($p=0.64$). Both used the same frozen TabPFN.

Table~\ref{tab:new_validation} compares prespecified safety-stock multipliers on ten 10,000-day validation paths per setting. All runs credited the full saleable inventory. Under lost sales and FIFO, the highest mean profit among the six multipliers occurred at $k=1.4$. Under backlogging and LIFO, FO earned 17.30 more per day than AC at $k=0.2$, while AC earned 72.85 more at $k=1.0$. Both paired differences remained significant after Holm adjustment across the two multipliers ($p<0.001$). Under lost sales and LIFO, the separate AC validation mean was \inlineCI{340.48}{15.41} using a 95\% interval.

\begin{table}[htbp]
\centering\small
\setlength{\tabcolsep}{4pt}
\caption{Mean daily profit on ten paired 10,000-day validation paths per setting. The margin after $\pm$ gives the pointwise 95\% $t$ interval half-width across paths. Dashes indicate unevaluated multipliers.}
\label{tab:new_validation}
\begin{tabular}{lrr}
\toprule
Configuration & LS/FIFO, $K=0$ & BL/LIFO, $K=20$\\
\midrule
AC & \meanCI{380.43}{23.42} & \meanCI{515.32}{4.32}\\
$k=0.2$ & \meanCI{316.04}{4.06} & \meanCI{532.62}{1.98}\\
$k=0.4$ & \meanCI{364.92}{3.34} & \textendash{}\\
$k=0.6$ & \meanCI{394.42}{2.64} & \textendash{}\\
$k=1.0$ & \meanCI{424.35}{2.36} & \meanCI{442.47}{2.15}\\
$k=1.4$ & \meanCI{434.07}{2.53} & \textendash{}\\
$k=2.0$ & \meanCI{424.57}{3.98} & \textendash{}\\
\bottomrule\end{tabular}
\end{table}
\subsection{How query inventories affect predictor comparisons}\label{app:new_probe}
With the full history as context, TabPFN selected orders with lower expected one-day loss than XGBoost in all three regimes at states visited by AC. The comparison depended on which policy generated the evaluation states. In backlogging/LIFO, seven greedy XGBoost runs placed no orders after initialization and accumulated large backlogs. When we instead weighted AC and forecast-generated histories equally and excluded the XGBoost histories, the mean difference in loss (XGBoost minus TabPFN) was 1.27, with a paired interval spanning zero.

\par\endgroup
\begingroup
\section{Full-history ordering comparison}\label{app:additional_controls}
Table~\ref{tab:full_history_orders} uses three evaluation settings and ten independent demand paths in each. All three policies start with the same four orders on each path. At each subsequent decision the learner uses every completed transition up to that day. AC predicts the profit of each feasible order from the preceding operating record and order quantity. FO uses that record to predict next-day demand, recovered from the subsequent sales and shortage charges. It evaluates the same 601 orders at 129 equally weighted forecast quantiles, with their probabilities centered in equal-width intervals, and accounts for all saleable stock. This rule uses no safety-stock multiplier. We first average the realized profit over all days on each path, then pair policy returns by demand path. The confidence intervals use the ten resulting differences.
\par\endgroup
\begingroup
\setlength{\textfloatsep}{8pt plus 2pt minus 2pt}
\setlength{\floatsep}{6pt plus 2pt minus 2pt}
\setlength{\intextsep}{6pt plus 2pt minus 2pt}
\begingroup
\section{Planning Horizon and Demand Priors}
\subsection{Checking full-horizon decisions on small instances}\label{app:planning_execution}
For the full-horizon check, orders were limited to zero or one unit. We tested products with a two-day shelf life over 31 days and products with a three-day shelf life over 15 days. For each shelf life we varied the issue order (FIFO or LIFO) and fixed fee (0 or 20) under lost sales. Both planners used the same demand posterior and exact Bellman values through the final day. One planner used TabPFN to propose an order for checking, while the other ranked orders by expected one-day profit. All 3,040 checks after initialization passed. The two planners chose identical orders throughout 79 of the 80 paired runs. In the remaining pair they differed on one day, with a value difference within the prescribed tolerance.
\par\endgroup
\begingroup
\subsection{Two-day planning with an estimated demand distribution}\label{app:mixed_planning_protocol}
We evaluated a two-day planner in four lost-sales settings with three-day shelf life, FIFO or LIFO issuance, and a fixed fee of zero or 20. Each setting had 601 feasible orders and ten paired 10,000-day demand paths. At the start of each two-day block the planner sets terminal value to zero and updates its demand posterior along each possible branch. It certifies the selected order to a tolerance of $1/t$ on operating day $t$. This certifies the block decision under the fitted demand model. Equation~\eqref{eq:block_extension} accounts separately for the value of inventory carried beyond the block.

The demand learner starts with equal weights on cycle lengths from one to ten days. For each candidate length it maintains separate demand counts at each cycle position. Each day's observed demand updates the weight of every candidate according to its forecast probability for that observation. The one-day controller uses the resulting mixture to evaluate expected profit over 601 orders. AC receives neither the day index nor the period bound. At each cycle position the sparse Dirichlet prior divides one pseudo-observation equally among 1,801 possible capped demand values. We also tested one pseudo-observation per value and an equal mixture of the two prior models for the demand sequence.
In the eight benchmark settings, the two controllers in Table~\ref{tab:planning_steps} start with the same four benchmark orders on each demand path. They recover each day's demand from sales and shortage costs after ordering. The pooled estimate assigns total prior weight equal to one observation across the 1,801 capped demand values. The periodic model uses the same prior separately at each position within a candidate cycle. After $n$ days it admits candidate lengths $h$ satisfying $h^2\leq n$. Eligible lengths start with equal prior weights, which are updated using the likelihood of the full observed sequence. The controller averages their next-day demand distributions and applies the same one-day profit formula. It receives neither a phase label nor an upper bound on the cycle length. We applied Holm correction separately to each controller's eight paired comparisons with AC.
\par\endgroup
\begingroup
\subsection{Which part of the planner affects profit?}\label{app:mixed_planning_results}
With the mixture prior, the two-day planner earned less than AC in all four lost-sales settings. Using TabPFN to rank proposals yielded no detectable gain over ranking by expected one-day profit with the same prior and planning horizon.

The two-day planning experiment gave its learners the day index and a ten-day period bound. With the same sparse prior, increasing lookahead from one day to two changed daily profit by 6.66 (FIFO) and $-6.30$ (LIFO) without a fixed fee, and by 9.39 and $-6.36$ with a fee of 20. The two-day planner assigned zero value to stock left after day two.
Table~\ref{tab:planning_steps} reports both one-day comparisons without a supplied period bound. Only the controller that models recurrence uses the order in which past demands arrived.
\par\endgroup
\endgroup
\section{Eight-regime inventory benchmark}\label{app:full_benchmark}
The conventional and cyclic stock policies select targets in hindsight within their policy families. For the endpoint intervals in Table~\ref{tab:benchmark_main}, we multiply the sample standard deviation of the ten run means by $1.96/\sqrt{10}$.

\textbf{Forecasting baselines in Table~\ref{tab:benchmark_main}.} Thompson sampling (TS) and XGBoost (XGB) forecast sales under lost sales and sales plus the change in backlog under backlogging. Their inputs include the ten most recent observations of this target, rolling means and standard deviations over 5, 10 and 20 days, stock by age, the previous order and recent shortage and spoilage indicators. TS draws the coefficients of a linear demand model from a Gaussian distribution centered on its current ridge estimate. It starts with mean zero, ridge penalty 10 and sampling scale 1, and updates after each labeled observation. XGB refits on its accumulated examples every 50 labeled observations with 100 trees, depth 6, learning rate 0.08, and row and feature subsampling fractions of 0.8. This sales forecaster differs from the XGBoost profit scorer in Table~\ref{tab:query_source}.

After initialization, both forecasting baselines add a buffer of one forecast-error standard deviation, estimated from up to 200 previous errors once ten are available. For daily ordering, they add outstanding backlog and subtract the stock credited by their ordering rule. Under FIFO they credit stock surviving morning expiration, whereas under LIFO they credit only the youngest cohort. They round the resulting quantity and clip it to the feasible range of 0 to 600. This inventory adjustment belongs to the TS and XGB baselines in Table~\ref{tab:benchmark_main}. The TabPFN forecast rules evaluated separately credit all saleable stock.

\textbf{Meta-HQL.} The perishable benchmark sets the controller's cycle length to ten days. It maintains a table of action values for each candidate cycle offset, initializes the target thresholds at 600 and updates them at the end of ten-day learning episodes using simulator demand. At deployment the policy compares total on-hand stock with the target for that cycle position and places a nonnegative order. The simulator, which retains the full age vector, settles the order under the same holding, shortage and expiration costs used for the other policies.

\paragraph{Paired profit comparisons.}\label{app:original_paired}
Within each regime the six policies face the same ten demand paths. We compare their 10,000-day mean daily profits with two-sided paired $t$ tests and apply Holm correction across all 40 comparisons with Decision-TabPFN. It earns more than Thompson sampling, XGBoost forecasting and the noncyclic stock rule in all eight settings (adjusted $p<0.05$ throughout). Against Meta-HQL the four lost-sales gains pass correction, while the four backlog differences remain inconclusive (adjusted $p=0.0516$ each). The corresponding cyclic stock rule earns more in all eight settings.

\textbf{Rossmann cost accounting in Figure~\ref{fig:meta_hql_origin}.} In the nonperishable implementation, Meta-HQL floors the selected stock target at opening inventory. Decision-TabPFN uses its selected target as the stock available before demand. Its daily cost is the absolute difference between this target and demand, and any positive remainder becomes the next opening inventory. If the target falls below opening inventory, that day's calculation uses the lower target without a separate disposal charge. The reported cost curves do not identify how often this occurred or how much it affected the observed difference.

\subsection{Which parts of the operating record matter?}\label{app:policy_inputs}
The default policy uses the full history and samples from the ten highest-scoring orders. Table~\ref{tab:policy_inputs} varies one component at a time. In both settings, the mean profit at a limit of 5,000 recent records was within five units per day of the unrestricted policy.
\begin{table}[htbp]\centering\small
\setlength{\tabcolsep}{2.5pt}\setlength{\doublerulesep}{1.2pt}
\renewcommand{\arraystretch}{1.15}
\caption{Mean daily profit over all 10,000 days, averaged across ten runs. Both panels use the default AC result from Table~\ref{tab:benchmark_main} as their reference. The margin after $\pm$ gives the approximate 95\% interval half-width across runs. Red and blue mark the two highest means per row.}\label{tab:policy_inputs}
\resizebox{\linewidth}{!}{%
\begin{tabular}{lc|cccc|ccc}
\hline\hline
\multirow{2}{*}{Setting} & \multirow{2}{*}{\shortstack{Default AC\\$B=10$}} & \multicolumn{4}{c|}{Orders retained for sampling} & \multicolumn{3}{c}{Features retained} \\
\cline{3-9}
 & & 1 & 20 & 50 & All & No costs & Only profit, order & No inventory \\
\hline\hline
LS/FIFO, $K=0$ & {\color{red!80!black}\meanCI{395.29}{9.76}} & \meanCI{386.20}{21.94} & {\color{blue!75!black}\meanCI{391.61}{17.21}} & \meanCI{377.40}{16.06} & \meanCI{390.45}{6.86} & \meanCI{380.73}{15.96} & \meanCI{291.75}{30.65} & \meanCI{368.26}{21.80} \\
\hline
BL/LIFO, $K=20$ & {\color{red!80!black}\meanCI{515.74}{2.12}} & \meanCI{508.67}{12.25} & \meanCI{492.72}{47.99} & {\color{blue!75!black}\meanCI{511.20}{3.81}} & \meanCI{497.43}{4.30} & \meanCI{505.40}{7.49} & \meanCI{347.76}{38.43} & \meanCI{462.11}{86.69} \\
\hline\hline
\multirow{2}{*}{Setting} & \multirow{2}{*}{\shortstack{Default AC\\$B=10$}} & \multicolumn{7}{c}{Maximum number of recent records} \\
\cline{3-9}
 & & 100 & 500 & 1,000 & 2,000 & 3,000 & 4,000 & 5,000 \\
\hline\hline
LS/FIFO, $K=0$ & {\color{red!80!black}\meanCI{395.29}{9.76}} & \meanCI{125.14}{170.06} & \meanCI{212.59}{151.84} & \meanCI{381.01}{9.91} & \meanCI{385.57}{10.14} & \meanCI{385.96}{9.59} & \meanCI{390.12}{8.45} & {\color{blue!75!black}\meanCI{391.23}{9.44}} \\
\hline
BL/LIFO, $K=20$ & {\color{red!80!black}\meanCI{515.74}{2.12}} & \meanCI{376.91}{5.84} & \meanCI{484.38}{2.36} & \meanCI{488.83}{21.87} & \meanCI{507.18}{3.34} & \meanCI{511.25}{2.60} & \meanCI{511.54}{2.15} & {\color{blue!75!black}\meanCI{513.85}{2.95}} \\
\hline\hline
\end{tabular}%
}
\end{table}

\paragraph{Replacing the profit predictor.} Table~\ref{tab:backbone_online} compares two predictors inside the same ordering policy. Both predict the coming day’s profit for each candidate and use the same top-ten sampling rule. As each policy places its own orders, its inventory and the observations available on later days can differ. The XGBoost comparator in Table~\ref{tab:benchmark_main} translates a forecast into an order, using sales under lost sales and recovered demand under backlogging.

\begin{table}[htbp]\centering\small
\caption{Mean daily profit over ten 10,000-day runs when only the profit predictor changes. The margin after $\pm$ gives the approximate 95\% confidence interval half-width across runs.}\label{tab:backbone_online}
\begin{tabular}{llrrrr}\toprule
Fixed fee & Profit predictor & LS/FIFO & LS/LIFO & BL/FIFO & BL/LIFO\\\midrule
0 & TabPFN & \meanCI{395.29}{9.76} & \meanCI{342.87}{13.40} & \meanCI{554.26}{4.02} & \meanCI{529.35}{6.21}\\
 & XGBoost & \meanCI{367.65}{10.69} & \meanCI{273.13}{35.02} & \meanCI{516.93}{6.87} & \meanCI{461.82}{13.27}\\
\midrule
20 & TabPFN & \meanCI{373.80}{12.85} & \meanCI{316.82}{6.80} & \meanCI{539.79}{3.09} & \meanCI{515.74}{2.12}\\
 & XGBoost & \meanCI{338.05}{17.33} & \meanCI{256.60}{21.66} & \meanCI{488.86}{16.02} & \meanCI{445.51}{9.45}\\
\bottomrule\end{tabular}
\end{table}

\begin{figure}[!htbp]
\centering
\includegraphics[width=0.87\linewidth]{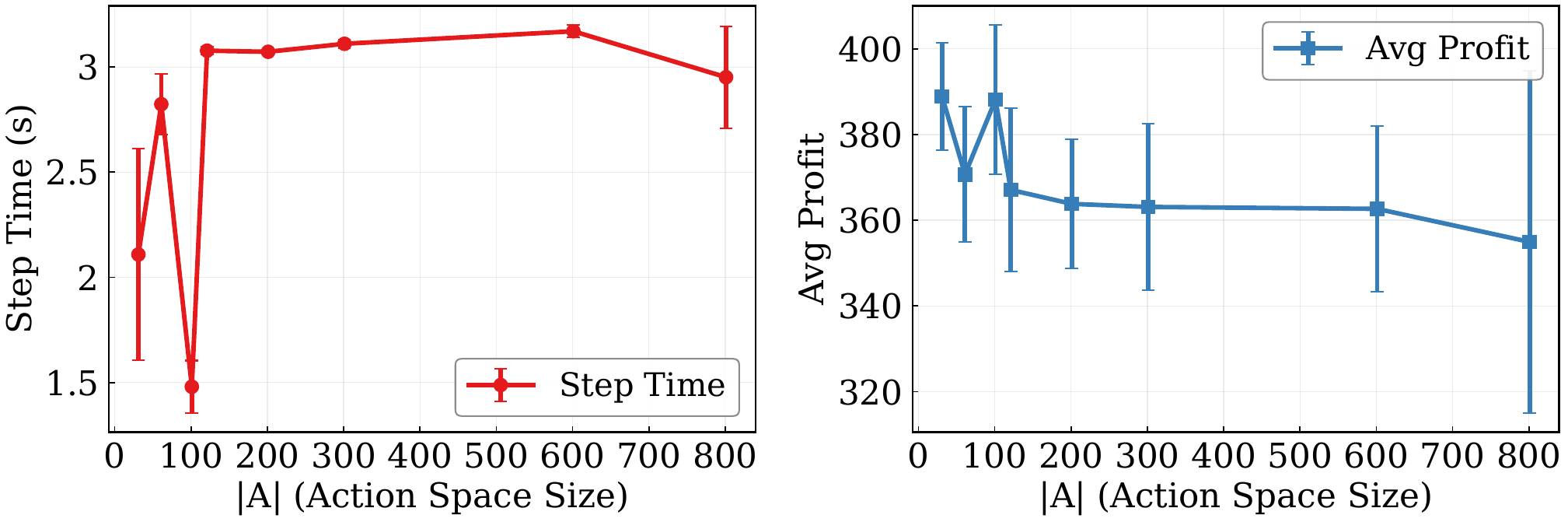}
\caption{Inference time per decision (seconds) and mean daily profit by number of candidate orders. Error bars show standard deviations across runs.}
\label{fig:legacy_scalability}
\end{figure}
\subsection{Spoilage trajectories}
\begin{figure}[!htbp]
\centering
    \hspace{1.5em}%
    \begin{subfigure}{0.23\textwidth}\centering\scriptsize{Lost Sales, FIFO}\end{subfigure}\hfill
    \begin{subfigure}{0.23\textwidth}\centering\scriptsize{Lost Sales, LIFO}\end{subfigure}\hfill
    \begin{subfigure}{0.23\textwidth}\centering\scriptsize{Backlog, FIFO}\end{subfigure}\hfill
    \begin{subfigure}{0.23\textwidth}\centering\scriptsize{Backlog, LIFO}\end{subfigure}
    \\[2pt]
    \rowlabel{\qquad $K=0$}%
    \begin{subfigure}[b]{0.23\textwidth}\centering
        \includegraphics[width=\textwidth]{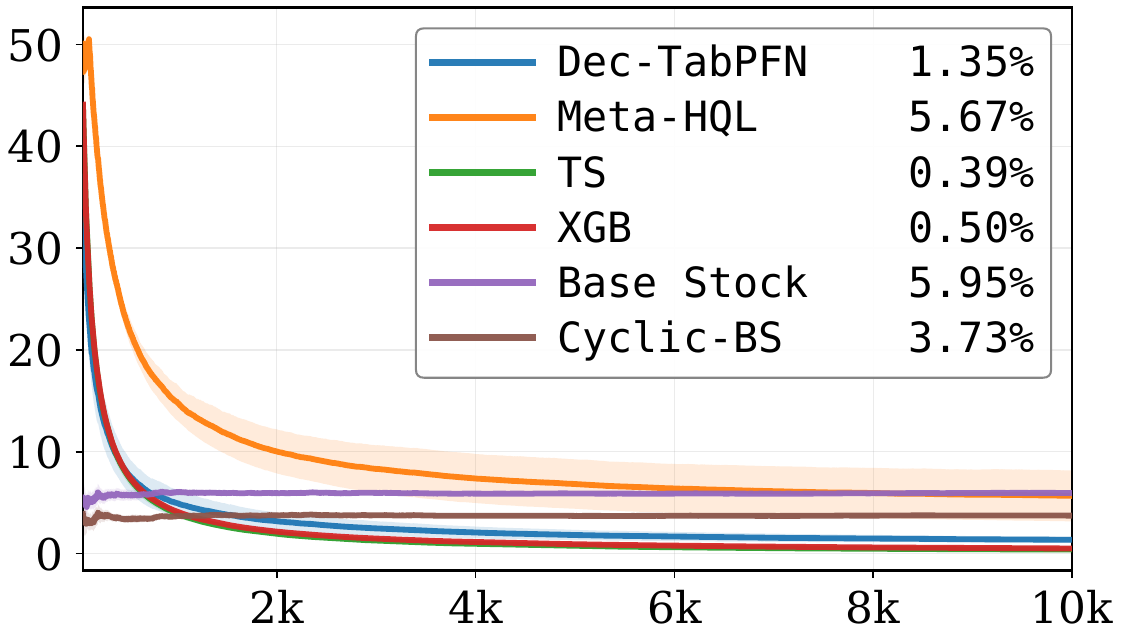}
    \end{subfigure}\hfill
    \begin{subfigure}[b]{0.23\textwidth}\centering
        \includegraphics[width=\textwidth]{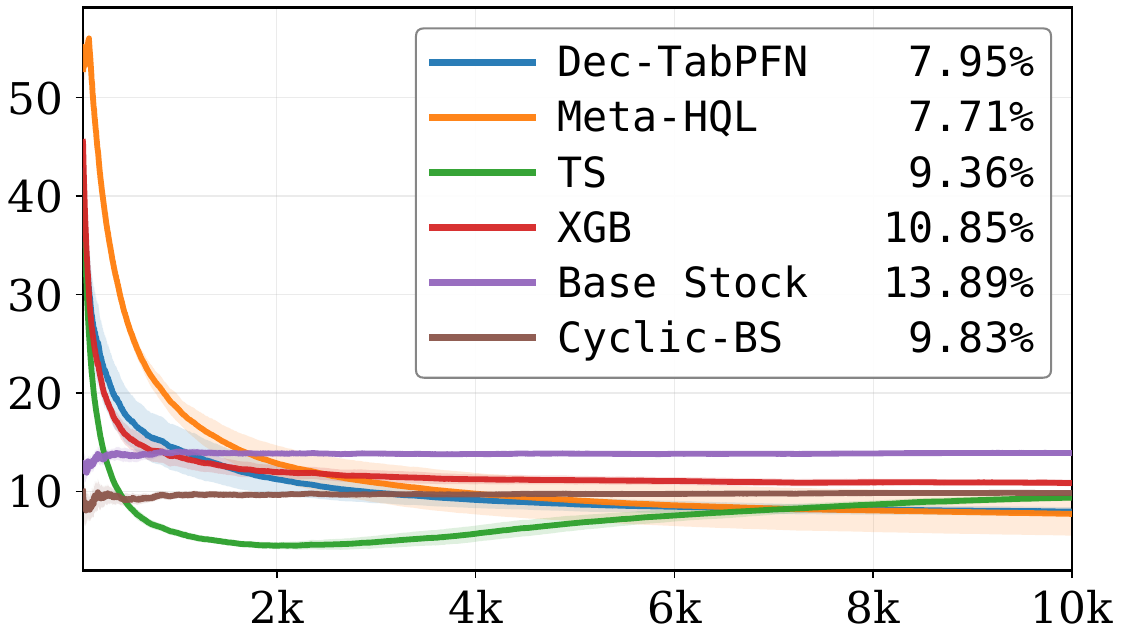}
    \end{subfigure}\hfill
    \begin{subfigure}[b]{0.23\textwidth}\centering
        \includegraphics[width=\textwidth]{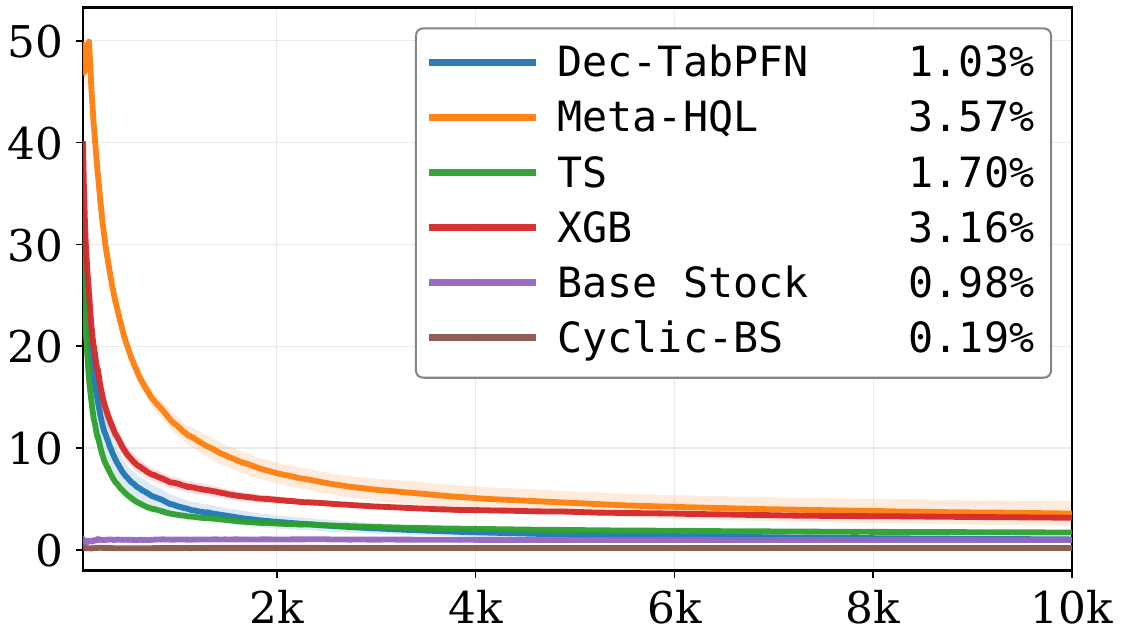}
    \end{subfigure}\hfill
    \begin{subfigure}[b]{0.23\textwidth}\centering
        \includegraphics[width=\textwidth]{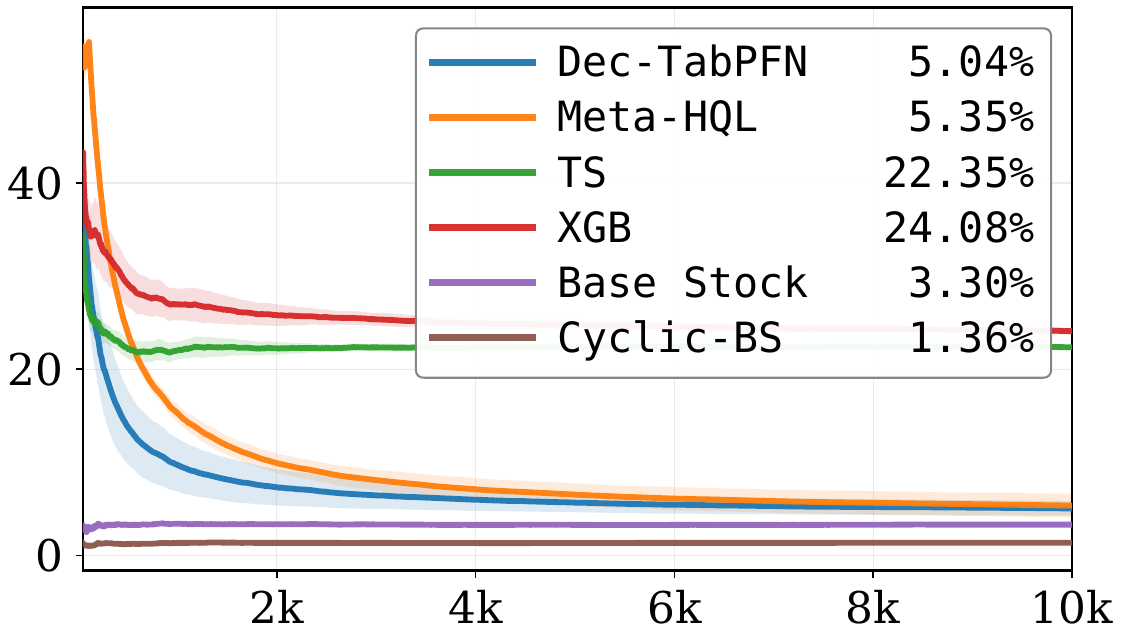}
    \end{subfigure}
    \\[2pt]
    \rowlabel{\qquad\quad $K=20$}%
    \begin{subfigure}[b]{0.23\textwidth}\centering
        \includegraphics[width=\textwidth]{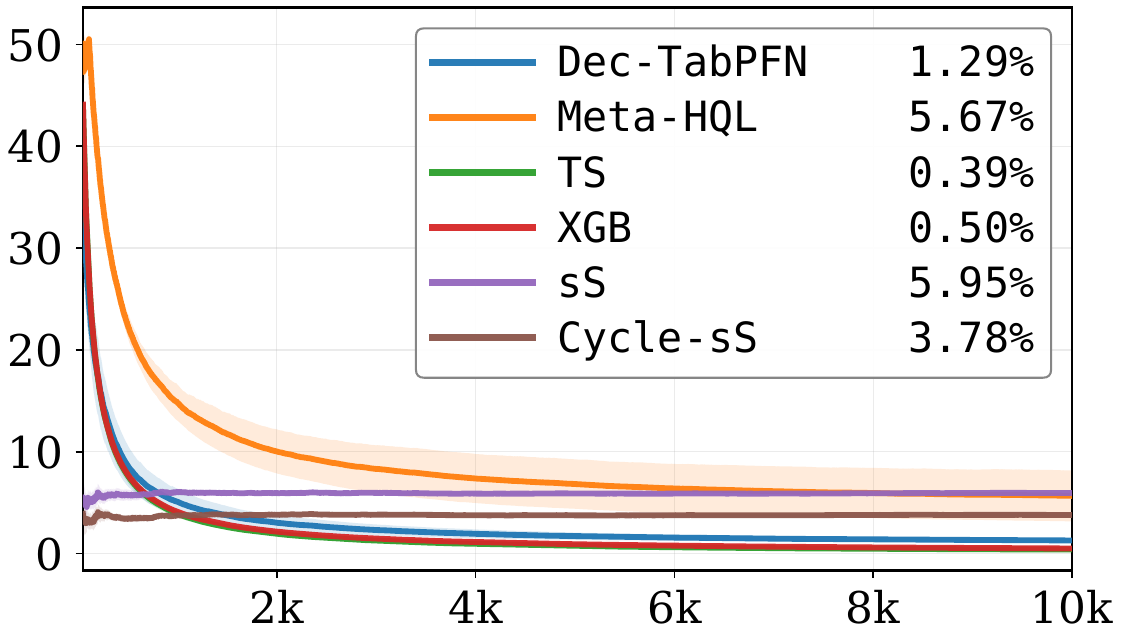}
    \end{subfigure}\hfill
    \begin{subfigure}[b]{0.23\textwidth}\centering
        \includegraphics[width=\textwidth]{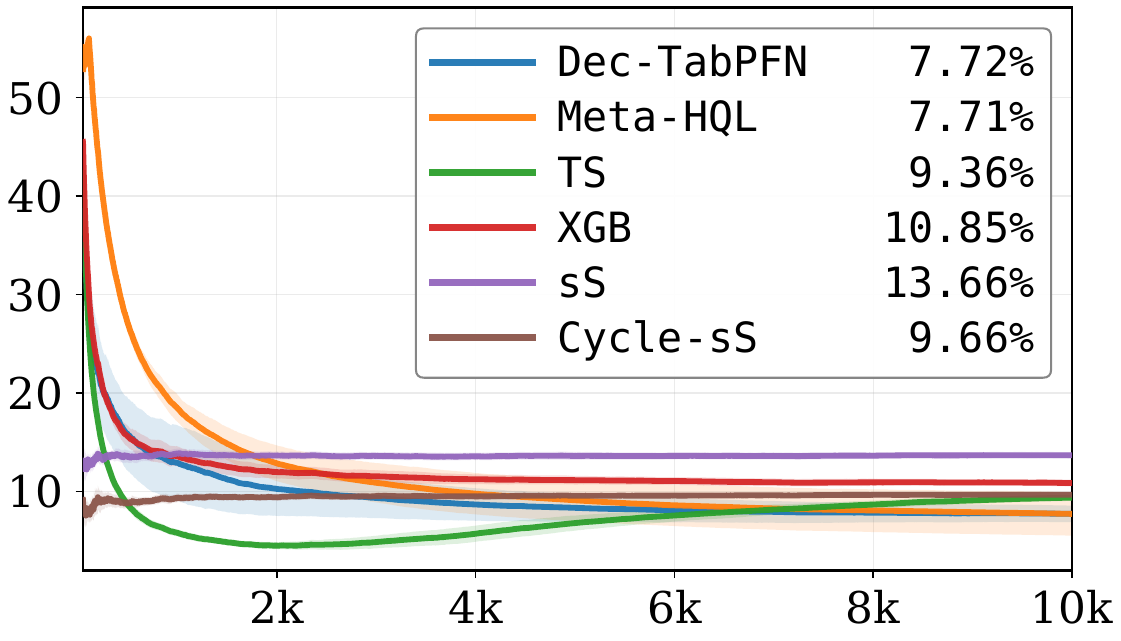}
    \end{subfigure}\hfill
    \begin{subfigure}[b]{0.23\textwidth}\centering
        \includegraphics[width=\textwidth]{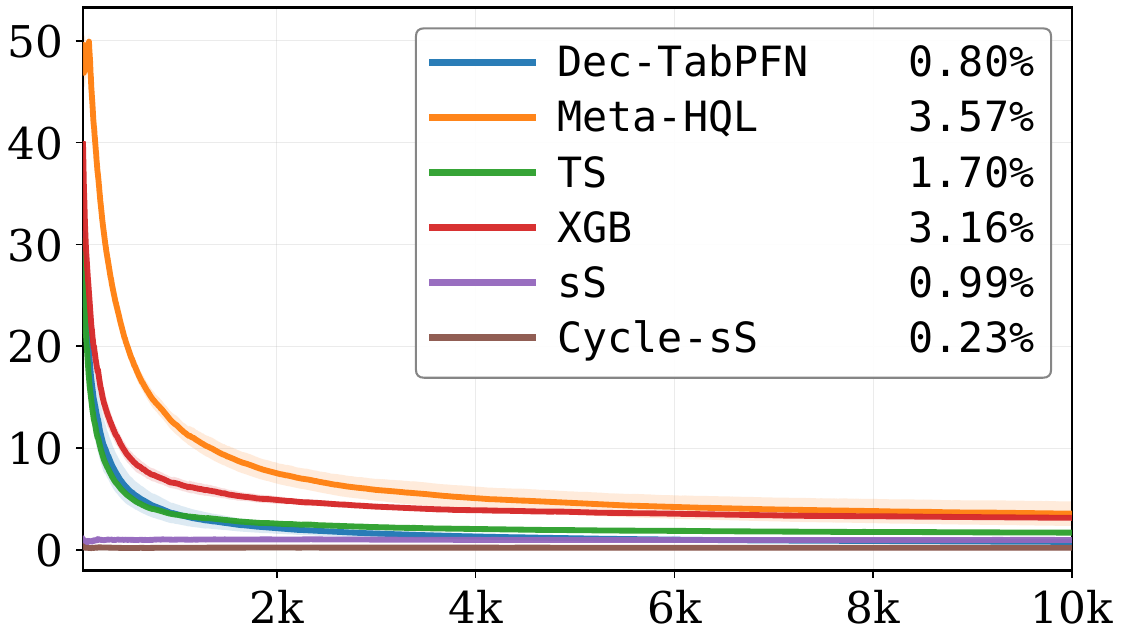}
    \end{subfigure}\hfill
    \begin{subfigure}[b]{0.23\textwidth}\centering
        \includegraphics[width=\textwidth]{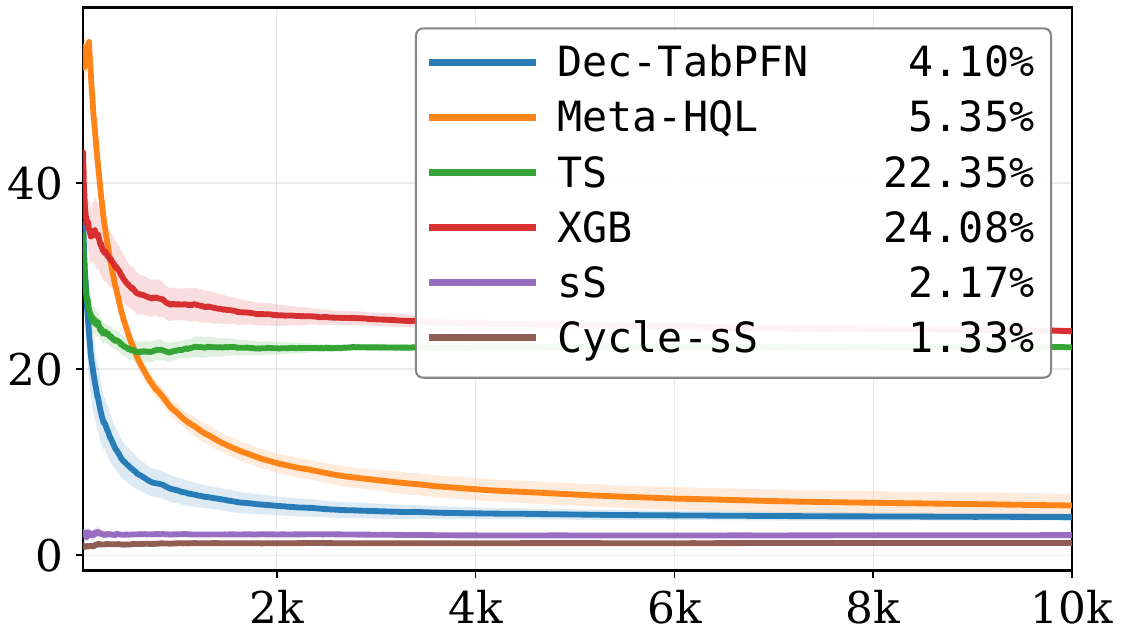}
    \end{subfigure}
    \vskip -0.05in
    \begin{subfigure}{0.238\textwidth}
        \centering
        \quad \scriptsize{\qquad Period}
    \end{subfigure}
    \begin{subfigure}{0.238\textwidth}
        \centering
        \quad \scriptsize{\qquad Period}
    \end{subfigure}
    \begin{subfigure}{0.238\textwidth}
        \centering
        \setlength{\parindent}{0.5em}
        \quad \scriptsize{\qquad Period}
    \end{subfigure}
    \begin{subfigure}{0.238\textwidth}
        \centering
        \setlength{\parindent}{1em}
        \quad \scriptsize{\quad Period}
    \end{subfigure}
    \vskip -0.05in
    \caption{Cumulative expired units as a percentage of all units ordered to date in the eight settings of Figure~\ref{fig:trajectories_main}. Legends report the mean spoilage percentage across ten runs at day 10,000.}
    \label{fig:legacy_spoilage_all}
\end{figure}
\subsection{Cycle-position diagnostics}\label{app:phase_removal}
\begin{figure}[!htbp]
\centering
\includegraphics[width=\linewidth,height=0.61\textheight,keepaspectratio]{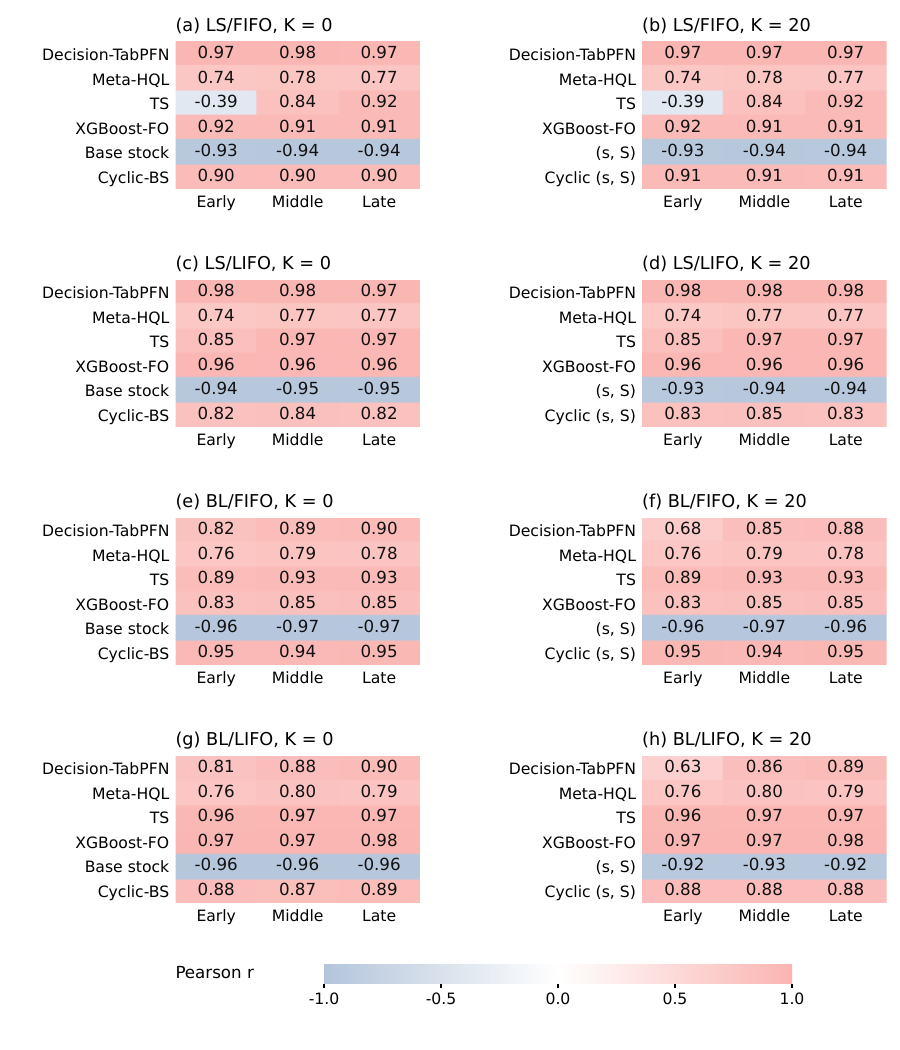}
\caption{Pearson correlation between mean order size and mean demand at the ten cycle positions. Each panel shows six policies over three successive windows on a common color scale. Columns distinguish fixed fees of 0 and 20, and rows distinguish the four shortage and issuance settings.}
\label{fig:cycle_heatmaps}
\end{figure}

Figure~\ref{fig:cycle_heatmaps} compares mean orders and mean demand at the ten positions of the hidden cycle. We compute one correlation per policy and regime in each of three consecutive windows of 3,333, 3,333 and 3,334 days. These correlations describe ordering patterns. The model \mbox{receives no labels for cycle position.}

In a separate lost-sales/FIFO test with three-day shelf life and no fixed fee, we revisited 60 states from each of ten 3,400-day AC runs, six per cycle position. At each state we scored 31 orders from 0 to 600 in steps of 20. Only the evaluator used cycle positions to identify records for removal and to draw 2,000 common demands for evaluating orders.

With full context, the chosen order earned 131.34 less in expected one-day profit than the best order on the grid. Removing all records from the same cycle position raised this mean loss to 167.57, a 27.6\% increase. Removing equally many random records raised it to 136.52, a 3.9\% increase. We averaged across states within seeds and then across seeds. Removing records from the same position caused the larger loss in all ten seeds.
\begingroup
\section{Early Orders}\label{app:evidence_bridge}
\subsection{Early orders on the 10,000-day trajectories}\label{app:startup}
On the same ten demand paths in each setting, we averaged daily profit over the first 100, 1,000 and 10,000 days, including initialization. Over the first 100 days, AC incurred an average loss in five of the eight settings, and the conventional policy (base stock without a fixed fee, $(s,S)$ with a fee) earned more than AC in all eight. By day 10,000, AC's average daily profit over the full trajectory exceeded that of the conventional policy in every setting.
\par\endgroup
\par
\section{Perishable Inventory on Rossmann Sales Traces}\label{app:rossmann_perishable}
For each store, we converted 942 consecutive days of recorded sales, including closures, to units of demand by dividing revenue by 20 and rounding down. We simulated inventory with a three-day shelf life. Both configurations used frozen TabPFN v2 without calendar inputs, with AC inference on a GPU and FO inference on a CPU. Per-run checkpoint hashes were unavailable for AC. AC scored candidate orders by predicted profit. FO used all completed operating records to forecast mean demand, added a safety allowance and any backlog, and deducted all units still saleable that morning.

On five stores with lost sales, FIFO and no fixed fee, we selected AC from 24 order-sampling and initialization configurations and FO from five buffer multipliers, $\{0,0.5,1,1.5,2\}$. The selected FO buffer was 1.5 times the historical forecast-error standard deviation. We applied both configurations unchanged to the same sales histories at ten other stores in each regime. Profit includes all 942 days, including the four startup days.

FO earned more at nine of the ten stores under lost sales and FIFO. AC earned more at all ten under backlogging and LIFO with a fixed fee of 20. The paired intervals in Table~\ref{tab:rossmann_perishable} describe variation across stores when the policies transfer with fixed configurations.
\par
\begingroup
\section{The Future Value of Orders on AC's Inventory Trajectories}\label{app:dynamic_ac_diagnostic}
We revisit every order placed by direct action scoring (AC) in the eight small lost-sales instances of Table~\ref{tab:toy_main}. Each of ten independent runs per instance covers 10,000 days, including four random initialization orders. At the inventory AC actually held before each order, we evaluate all order quantities from 0 to 8 by backward induction through the final day, with zero terminal value. Only this evaluation uses the true demand law and its cycle phase.

For a candidate order $a$ on day $t$, let $\mu_t(a)$ be its expected profit that day and $C_t^\star(a)$ the expected profit from the following day onward if all later orders are optimal. Their sum is the optimal action value $Q_t^\star(a)$. Write $a_t$ for AC's executed order and $a_t^\mu$ for the smallest order maximizing $\mu_t$. The immediate profit forgone by AC is $\ell_t(a_t)=\mu_t(a_t^\mu)-\mu_t(a_t)$. After initialization, averaging this quantity over AC's order probabilities at the same query gives $L_t$ in Appendix~\ref{app:direct_bridge}, which reflects both the scores and the sampling rule.

As in Appendix~\ref{app:conditional_ac}, $\mathcal M_t=\max_a Q_t^\star(a)-Q_t^\star(a_t^\mu)$ measures what choosing the best order for today costs when all later orders are optimal. The corresponding loss for AC's executed order satisfies
\[
 \max_a Q_t^\star(a)-Q_t^\star(a_t)
 = \ell_t(a_t)+\mathcal M_t
   +\bigl[C_t^\star(a_t^\mu)-C_t^\star(a_t)\bigr].
\]
The bracketed difference is negative whenever AC leaves more valuable stock for later days than the order that maximizes today's profit.\looseness=-1\relax

\begin{table}[htbp]\centering\small
\caption{Mean daily profit forgone at inventories visited by AC. The continuation column gives the signed difference in future value. The margin after $\pm$ gives the pointwise 95\% $t$ interval half-width across ten runs.}\label{tab:dynamic_ac_diagnostic}
\setlength{\tabcolsep}{3pt}
\begin{tabular}{rlrrrrr}\toprule
Shelf life & Issuance & Fixed fee & Immediate loss & Myopic loss & Continuation & AC loss\\
(days) & & & $\ell_t(a_t)$ & $\mathcal M_t$ & difference & (full horizon)\\\midrule
2 & FIFO & 0 & \meanCI{2.168}{0.160} & \meanCI{0.990}{0.025} & \meanCI{-0.402}{0.200} & \meanCI{2.756}{0.174}\\
2 & FIFO & 20 & \meanCI{1.891}{0.299} & \meanCI{0.706}{0.087} & \meanCI{-0.417}{0.357} & \meanCI{2.181}{0.304}\\
2 & LIFO & 0 & \meanCI{2.293}{0.273} & \meanCI{0.231}{0.020} & \meanCI{0.137}{0.109} & \meanCI{2.661}{0.317}\\
2 & LIFO & 20 & \meanCI{1.798}{0.419} & \meanCI{1.714}{0.059} & \meanCI{-0.501}{0.440} & \meanCI{3.011}{0.649}\\
3 & FIFO & 0 & \meanCI{1.819}{0.296} & \meanCI{0.976}{0.033} & \meanCI{-0.816}{0.253} & \meanCI{1.979}{0.460}\\
3 & FIFO & 20 & \meanCI{1.866}{0.362} & \meanCI{3.752}{0.136} & \meanCI{-0.707}{0.671} & \meanCI{4.911}{0.947}\\
3 & LIFO & 0 & \meanCI{2.232}{0.423} & \meanCI{0.430}{0.024} & \meanCI{-0.373}{0.143} & \meanCI{2.289}{0.466}\\
3 & LIFO & 20 & \meanCI{2.145}{0.305} & \meanCI{2.965}{0.261} & \meanCI{-0.377}{0.252} & \meanCI{4.733}{0.497}\\
\bottomrule\end{tabular}
\end{table}

With a three-day shelf life and a fixed ordering fee of 20, the mean dynamic loss of the myopic order exceeds the mean immediate loss of AC under both FIFO and LIFO. The other six instances have the opposite mean ordering. The decomposition holds at all 800,000 recorded decisions to numerical precision. These losses compare orders at the same state. Table~\ref{tab:toy_main} reports profits realized by each policy along its own trajectory. These measurements at a fixed horizon leave open how the actual regret of AC grows with the horizon.
\par\endgroup
\begingroup
\section{Ordering up to the median demand forecast}\label{app:median_fo}
The retailer sets its stock target to the median forecast from the frozen TabPFN (Table~\ref{tab:median_fo}). Given all consecutive demand pairs observed through yesterday, the model uses yesterday's demand to predict today's demand. The retailer rounds the median, adds any outstanding backlog and subtracts all unexpired stock available for sale. It orders the resulting shortfall, up to 600 units, without adding safety stock or using a demand calendar. Before model forecasts begin on day four, the target is zero on day one and the median of observed demand on days two and three. Giving FO the same four initial orders as AC preserved the direction and Holm-adjusted significance of all eight paired profit differences.

\begin{table}[!htb]\centering\small
\caption{Mean daily profit from using the predicted demand median as the stock target, over ten 10,000-day runs per setting. The margin after $\pm$ gives the pointwise 95\% $t$ interval half-width across run means.}\label{tab:median_fo}
\begin{tabular}{crrrr}\toprule
& \multicolumn{2}{c}{Lost sales} & \multicolumn{2}{c}{Backlogging}\\
\cmidrule(lr){2-3}\cmidrule(lr){4-5}
Fixed fee & FIFO & LIFO & FIFO & LIFO\\\midrule
0 & \meanCI{135.95}{14.18} & \meanCI{126.88}{14.01} & \meanCI{556.03}{2.26} & \meanCI{547.74}{2.16}\\
20 & \meanCI{116.90}{14.18} & \meanCI{107.67}{14.00} & \meanCI{536.99}{2.29} & \meanCI{528.53}{2.18}\\
\bottomrule\end{tabular}
\end{table}
\par\endgroup
\begingroup
\section{Online return labels with a growing history}\label{app:fixed_log_rtg}
On day $t$, consider an earlier order executed on day $i<t$, with realized daily profits $P_i,\ldots,P_{t-1}$ available before the new order. The immediate label is $P_i$. The return label sums the same profits through yesterday with a fixed daily discount of 0.95, giving $\sum_{j=i}^{t-1}0.95^{j-i}P_j$. Each new observation updates earlier return labels. The most recent order has only one realized profit. The frozen predictor uses all completed state--order records and the same top-ten sampling rule for both labels. In each setting we compare daily profits on ten paired 10,000-day demand paths. The four initial orders are shared, after which each policy generates its own inventory trajectory. We used the existing immediate-profit AC runs and ran the online return policy separately on NVIDIA H20 GPUs.
AC earned higher mean daily profit than the online return-to-go policy in all eight settings. Five of the eight paired differences remained significant after Holm correction.

\begin{table}[!htbp]\centering\small
\caption{Mean daily profit on ten paired 10,000-day paths per setting. The margin after $\pm$ gives the pointwise 95\% paired $t$ interval half-width for AC minus online RTG. The last column gives the Holm-adjusted $p$-value across the eight settings.}\label{tab:online_return}
\begin{tabular}{llrrrrr}\toprule
Shortage & Issuance & Fee & AC & Online RTG & AC$-$RTG & $p$\\
\midrule
Lost sales & FIFO & 0 & 395.29 & 315.35 & \meanCI{79.94}{77.05} & 0.0870\\
Lost sales & LIFO & 0 & 342.87 & 227.35 & \meanCI{115.52}{30.13} & $<0.001$\\
Backlogging & FIFO & 0 & 554.26 & 452.09 & \meanCI{102.16}{73.59} & 0.0477\\
Backlogging & LIFO & 0 & 529.35 & 355.78 & \meanCI{173.57}{139.56} & 0.0608\\
Lost sales & FIFO & 20 & 373.80 & 311.70 & \meanCI{62.10}{66.14} & 0.0870\\
Lost sales & LIFO & 20 & 316.82 & 197.40 & \meanCI{119.42}{39.02} & $<0.001$\\
Backlogging & FIFO & 20 & 539.79 & 441.91 & \meanCI{97.88}{22.96} & $<0.001$\\
Backlogging & LIFO & 20 & 515.74 & 389.85 & \meanCI{125.89}{77.40} & 0.0254\\
\bottomrule
\end{tabular}
\end{table}
\par\endgroup
\end{document}